\documentclass[twoside,11pt]{article}

\usepackage{blindtext}
\usepackage{comment}
\usepackage{caption,subcaption}

\usepackage{amsthm}
 \usepackage[abbrvbib, preprint]{jmlr2e}

\usepackage{amsmath, amssymb, amsfonts}
\usepackage{algorithm}
\usepackage{algpseudocode}
\usepackage{multirow}
\usepackage{booktabs}
\usepackage{xcolor,color}
\usepackage{tikz,calc}

\newcommand{\bigtimes}{%
  \mathop{\scalebox{1.8}{$\displaystyle\times$}}\displaylimits
}

\newtheorem{assumption}{Assumption}

\usepackage{lastpage}

\ShortHeadings{Factorized Multivariate Conformal Prediction}{Factorized Multivariate Conformal Prediction}
\firstpageno{1}

\begin{document}

\title{Learning Output Partitions for Interpretable and Efficient Multivariate Conformal Prediction}

\author{\name Nabil Alami \email nabil.alami@mbzuai.ac.ae \\
       \addr Computing \& Mathematical Sciences Division\\
       MBZUAI, Abu Dhabi, UAE
       \AND
       \name Rafael Izbicki \email rizbicki@ufscar.br \\
       \addr Department of Statistics\\
       Federal University of São Carlos\\
       São Paulo, Brazil
       \AND
\name Souhaib Ben Taieb\email souhaib.bentaieb@mbzuai.ac.ae \\\addr Computing \& Mathematical Sciences Division\\
       MBZUAI, Abu Dhabi, UAE
       }

\editor{My editor}

\maketitle

\begin{abstract}
Multivariate conformal prediction faces a trade-off between flexible, volume-efficient prediction regions and geometrically simple regions that can be inspected directly. We introduce Factorized Multivariate Conformal Prediction (FMCP), a modular framework constructing prediction sets as Cartesian products of lower-dimensional regions. FMCP involves three steps: partitioning output coordinates, choosing groupwise nonconformity scores, and jointly calibrating the regions to achieve finite-sample joint coverage. We study the interplay between these components, including their impact on groupwise balance, and show how FMCP unifies existing multi-output conformal prediction methods. Particular attention is devoted to the output-partition, the main novel component of our framework. Under an elliptical distributional assumption, we establish that the volume-minimizing pairwise output-partition maximizes the sum of conditional mutual information across output pairs. Guided by these findings, we propose two FMCP implementations: one relying on ellipticity and another that is distribution-free. We establish finite-sample coverage guarantees in the oracle setting, coverage bounds with estimated parameters under Gaussianity, and finite-sample guarantees for optimal partition recovery. Experiments on heteroscedastic simulations and real-world regression datasets demonstrate substantial reductions in prediction-set volume compared with hyperrectangular baselines, while retaining an interpretable Cartesian-product structure with directly visualizable low-dimensional components and the flexibility to tailor prediction sets to application-specific requirements.
\end{abstract}

\begin{keywords}
 Conformal Prediction, Multi-Output Regression, Elliptical Distribution, Interpretability, Uncertainty Quantification.
\end{keywords}

\section{Introduction}\label{sec-intro}
\begin{figure}[t]
    \centering
    \includegraphics[width=0.99\linewidth]{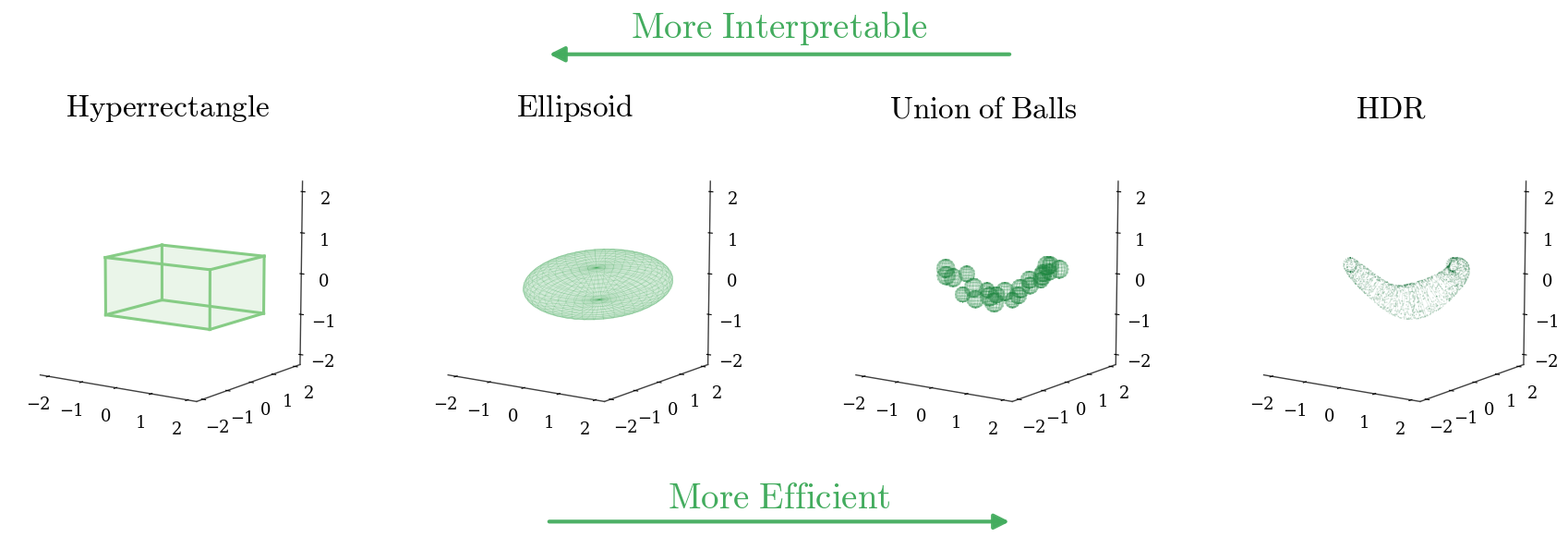}
    \caption{Schematic comparison of multi-output conformal prediction sets. Geometrically
simple prediction sets are easier to inspect, whereas more
flexible regions can better adapt to the output distribution,
potentially reducing volume.}
    \label{intro_fig}
\end{figure}

Conformal Prediction (CP) provides a powerful, model-agnostic framework for constructing prediction sets with guaranteed finite-sample marginal coverage \citep{vovk2005algorithmic,shafer2008tutorial}. Although substantial research has
focused on univariate prediction problems  \citep{vovk2005algorithmic,lei2018distribution,angelopoulos2023conformal}, multi-output CP has recently received more  attention \citep{Dheur2025-unified, braun2026minimum}. 

Multi-output CP methods typically aim to construct \textit{efficient} prediction sets, i.e., that achieve finite-sample coverage with minimal volume. However, highly efficient sets are often computationally costly and difficult to interpret, whereas sets with simple geometries such as axis-aligned hyperrectangles are interpretable but can be inefficient. While the existing literature primarily focuses on coverage guarantees and statistical efficiency, our work places \textit{interpretability} at the center of the prediction-set construction. We define interpretability as the ability to visualize the multivariate prediction set, or its relevant projections, independently of the output dimension.

Existing multi-output conformal prediction methods can be broadly divided into two classes. The first constructs flexible prediction regions for the full output vector, often relying on conditional density estimation or generative models \citep{izbicki2020cd,Dheur2025-unified,wang2022probabilistic}, as shown on the right of Figure \ref{intro_fig}. While potentially efficient, these methods can be computationally demanding and produce regions that are difficult to interpret or visualize in high dimensions, even when they have simple geometries, such as ellipsoids or other convex shapes \citep{tumu2024multi,messoudi2022ellipsoidal,ellipse3}.

The second class constructs hyperrectangular prediction sets (left of Figure \ref{intro_fig}) by combining coordinate-wise prediction intervals \citep{neeven2018conformal,MCP_zhou2024conformalized,alami2026generalized,2025maxrank}. These sets are easily interpretable, as each interval can be inspected individually, but their axis-aligned geometry limits their ability to capture dependencies between outputs, potentially resulting in larger prediction volumes.

In this work, we propose a unifying framework for constructing interpretable multi-output CP sets, as Cartesian products of lower-dimensional regions. This design allows us to capture some of the dependencies between outputs while preserving much of the simplicity of hyperrectangular methods, thereby striking a balance between the two classes of approaches discussed above. 
 By grouping outputs appropriately, our goal is to exploit this structure to construct smaller prediction sets while retaining an interpretable product representation.

\paragraph{Contributions.} We summarize our contributions as follows. $(i)$ We introduce a general framework for constructing  interpretable multi-output prediction sets of Cartesian-product form with finite-sample coverage. The framework proceeds in three steps. First, we select an output-partition (i.e., a grouping of the output coordinates). Second, we define appropriate groupwise nonconformity scores. Third, we calibrate the resulting groupwise regions so that their Cartesian product attains finite-sample \emph{joint coverage}. We also  study the notion of \emph{asymptotic balance}, aimed at equalizing miscoverage rates across output groups, see Definition \ref{def:asymptotic_balance}. $(ii)$ We provide general theoretical properties of our framework and study the impact of the output-partition on the volume of the FMCP prediction set. Under an elliptical distributional assumption, we establish a mutual-information-based criterion which selects the pairwise output-partition that minimizes prediction-set volume. $(iii)$ We propose two implementations of FMCP. The first is based on our theoretical findings. The second is distribution-free and learns a data-dependent partition which minimizes the expected volume, using a leave-one-out procedure. $(iv)$ Finally, we evaluate the proposed method on simulated and real-world multivariate regression benchmarks and demonstrate how our framework is particularly appealing for efficient, interpretable multivariate uncertainty quantification in practical applications. 

\section{Background on Multi-output CP} 
\textbf{Setup and Notation.}  Fix two integers $d,M\ge 2$. We consider a multi-output regression problem where we want to predict a $d$-dimensional output vector $y\in\mathcal{Y}\subset\mathbb{R}^d$ based on a feature vector $x\in\mathcal{X}\subset\mathbb{R}^M$. We write $Y=(Y^1,\ldots,Y^d)$ and $X=(X^1,\ldots,X^M)$,
using superscripts to index coordinates and subscripts
to index observations. The Cartesian product of arbitrary sets $A_1,\dots,A_m$ will be denoted by $\bigtimes_{j=1}^m A_j$. We assume there exists a  joint distribution \(P_{X,Y}(dx,dy)=P_X(dx)P_{Y\mid X=x}(dy)\) over $\mathcal{X}\times\mathcal{Y}$ and
we have access to a dataset of i.i.d. samples $\mathcal{D} = \{(X_i, Y_i)\}_{i\in\mathcal{I}}$ where $(X_i, Y_i) \stackrel{\text{i.i.d.}}{\sim} P_{X,Y}$.  Throughout,  we assume that $Y\mid X=x$ admits a continuous density (with respect to Lebesgue measure) for
every $x\in\mathcal X$.  $|\cdot|$ denotes the cardinality of a set and $\operatorname{Vol}(\cdot)$ denotes the Lebesgue measure. Consider any miscoverage level $\alpha\in(0,1)$. For a new feature point $X_{n+1}$ with unobserved $Y_{n+1}$, where $(X_{n+1},Y_{n+1})\sim P_{X,Y}$, the goal of CP is to construct a prediction set $\mathcal{C}_\alpha(X_{n+1})$  such that it contains $Y_{n+1}$ with probability at least $1-\alpha$ (e.g., $90\%$). 

\paragraph{Split-Conformal Prediction.}
\label{sec:split-cp} The most common approach for CP is known as Split-Conformal Prediction (SCP) \citep{vovk2005algorithmic,lei2018distribution,Fontana_2023,angelopoulos2023conformal}.  
In SCP, we split the data into two disjoint sets, a training set and a calibration set: $\mathcal{D}=\mathcal{D}_{\text{train}}\sqcup\mathcal{D}_{\text{cal}}$, so that the training set is independent of the calibration set. A predictive model is trained on $\mathcal{D}_{\text{train}}$ to obtain a base predictor $\hat h$. We denote 
$\mathcal{D}_{\text{cal}}:=\{(X_i, Y_i)\}_{i=1}^n$. 

A key ingredient in the SCP procedure is the choice of the \textit{nonconformity score function:} 
$$s: \mathcal{X} \times \mathcal{Y} \to \mathbb{R}, \quad (x, y) \mapsto s(x, y;\hat h)$$
 where lower values of $s(x,y;\hat h)$ indicate a better fit between the feature vector $x$ and the output $y$ (e.g., $s(x,y;\hat h)=\| y-\hat h(x)\|_2)$. Usually in multi-output CP, the nonconformity score is chosen according to the nature of the base predictor $\hat h$\footnote{For example, if $\hat{h}$ is a point predictor, one could employ the absolute residuals as the score, while if $\hat{h}$ instead estimates a covariance matrix, alternative matrix-based norms are more appropriate.}. We then compute the calibration scores $s_i := s(X_i,Y_i;\hat h)$ for $i=1,\dots,n$, from which we calculate the empirical quantile $\hat q_\alpha:=\text{Quantile}_{1-\alpha}(\{s_i\}_{i=1}^n)$, defined  as the $\left\lceil (1-\alpha)(n+1) \right\rceil$-th smallest value among 
    $\{s_1,\dots,s_n\}$ (and  \(+\infty\) if \(n+1<\frac{1}{\alpha}\)). The SCP prediction set for $X_{n+1}$ is defined as
\begin{equation}
    \label{split-CP-set}
\mathcal{C}_\alpha(X_{n+1};\hat h;s) \;=\; \bigl\{y \in \mathcal{Y} : s(X_{n+1},y;\hat h) \le \hat q_\alpha \bigr\},
\end{equation}
\begin{theorem}\citep{papadopoulos2002inductive}
\label{theorem:split-CPgaurantee}
    Under exchangeability of $\{(X_i,Y_i)\}_{i=1}^{n+1}$, the SCP 
set \eqref{split-CP-set} satisfies the marginal
finite-sample coverage guarantee: \begin{equation}
\label{Split-CP_coverage}
    \mathbb{P}(Y_{n+1} \in \mathcal{C}_\alpha(X_{n+1};\hat h;s)) \;\ge\; 1-\alpha.
\end{equation}\end{theorem}

\subsection{ Nonconformity Scores for Multivariate Regression}
\label{subsec:NCS}
 Theorem \ref{theorem:split-CPgaurantee} highlights a central strength of CP: under exchangeability, finite-sample coverage holds irrespective of the chosen nonconformity score\footnote{As long as the nonconformity score function, which depends on $\hat{h}$ and the training set, is independent of the calibration set. Otherwise, the calibration scores lose exchangeability.}. More importantly, the nonconformity score controls the geometry of the resulting prediction set. 
 
 For instance,  
  when $\hat h$ estimates a conditional density or is a generative model, \citet{Dheur2025-unified} discuss several nonconformity scores used in multi-output regression yielding prediction sets  in the form of density superlevel sets \citep{sadinle2019least}, highest-density regions \citep{izbicki2022cd}, unions of balls centered at generated samples \citep{wang2022probabilistic}, among other flexible geometries.

Alternatively, when $\hat{h}$ is a point predictor, one can compute the multivariate residuals $y-\hat h(x)\in\mathbb{R}^d$, which form the basis of nonconformity scores yielding hyperrectangular prediction sets \citep{neeven2018conformal,hyperrectangle_budget2025,2025maxrank}  (e.g., using $s(x,y;\hat h):=\|y-\hat h(x)\|_{\infty}$), or ellipsoids \citep{messoudi2022ellipsoidal,ellipse3} via the squared Mahalanobis distance
\begin{equation}\label{eq:Maha}
s_{\mathrm{Maha}}(x,y;\hat h) =(y-\hat h(x))^\top\hat{\Sigma}^{-1}(y-\hat h(x)),
\end{equation}
where $\hat{\Sigma}$ is the estimated covariance of the multivariate residual vector $y-\hat h(x)$. More generally, given a point predictor $\hat h$ and a norm $\|\cdot\|$ on $\mathbb{R}^d$, one can consider the nonconformity score function $s(x,y)=\|y-\hat h(x)\|$, yielding a prediction set which is a ball in the chosen norm.

\subsection{Related Work}
Our FMCP framework connects to existing multi-output CP methods through both the construction of prediction sets with different geometries and the calibration strategies used to ensure their finite-sample coverage.

\textit{Flexible sets.} Many multi-output CP methods in this category produce flexible regions by estimating  the conditional density of the data \citep{izbicki2020cd,sadinle2019least} or by relying on generative models \citep{feldman2023calibrated,wang2022probabilistic,plassier2024probabilistic}. Other recent optimal-transport-based methods \citep{thurin2025optimal,klein2025multivariate} have also been employed for multi-output CP, but they come at the cost of being computationally intensive. \citet{Dheur2025-unified} provide a comprehensive overview of these methods, which can produce complex sets lacking an explicit analytical form and for which computing volume requires Monte Carlo estimation. This lack of structural simplicity often renders them less interpretable and difficult to apply in practical settings.
Another line of work focuses on prediction sets with fixed geometry, such as ellipsoids \citep{ellipse1,messoudi2022ellipsoidal,ellipse3} while others optimize the volume of the prediction set belonging to a family of convex shapes \citep{tumu2024multi,braun2026minimum}.
Although their mathematical representation is simple and their prediction set volumes are easily computable, they cannot be visualized when the dimension exceeds 3, and are thus not interpretable.

\textit{Hyperrectangular sets.} These methods construct prediction sets as Cartesian products of intervals for the individual output coordinates, which makes them  interpretable and attractive in practice. Early work by \citet{neeven2018conformal} introduced this idea in the context of weather forecasting. More recent contributions aim to improve efficiency, either by formulating an explicit optimization problem \citep{hyperrectangle_budget2025} or by assigning suitable weights to the scores \citep{hyperectangle_CP}. Under strong assumptions, \citet{hyperectangle_CP} further show that their method achieves asymptotic balance, see Definition \ref{def:asymptotic_balance}. Other approaches for constructing hyperrectangles were also  proposed by \citet{fan2025interpretablemultivariateconformalprediction,MCP_zhou2024conformalized}, although these works do not consider balance, while \citet{messoudi2021copula,2025maxrank} instead exploit dependence across the output coordinates to improve efficiency. In contrast, \citet{alami2026generalized} adopt a different approach by constructing hyperrectangular prediction sets from multivariate nonconformity scores, introducing a ``rectangularization'' framework that aims to unify existing hyperrectangular conformal prediction methods.  Overall, a variety of approaches have been proposed to construct hyperrectangular regions in multi-output CP and improve their efficiency, although these methods generally remain less efficient than more flexible alternatives.

\textit{Joint calibration and score aggregation.} In FMCP, we adapt existing calibration strategies, notably those used for hyperrectangular prediction sets and multiple testing, to ensure finite-sample joint coverage.
Some of these strategies aim to control the probability that at least one coordinate output  is not covered, connecting our framework to multiple hypothesis testing \citep{sedgwick2012,2025maxrank} and conformal set aggregation \citep{yang2024selectionaggregationconformalprediction}. Bonferroni achieves this through miscoverage-budget allocation, an approach also considered for hyperrectangular prediction sets and conformal set aggregation \citep{hyperrectangle_budget2025,xu2026aggregating}.
Alternatively, several works aggregate multiple nonconformity scores into a single score to construct valid prediction sets \citep{luo2025weightedaggregationconformityscores,rivera2025conformalpredictionensemblesimproving,alami2026symmetric}.
Our Max-Aggregation strategy follows this principle but considers scores defined on disjoint output groups, which allows to build Cartesian-product prediction sets.

\section{Factorized Multivariate Conformal Prediction }
\label{sec:FCP general methodo}
We introduce a framework for multi-output CP, which we refer to as \textbf{FMCP} (Factorized Multivariate Conformal Prediction), for constructing interpretable prediction sets as Cartesian products of low-dimensional regions. 
We first present the FMCP construction, then establish its theoretical guarantees and examine how its main components interact.

\subsection{Setup and Notation}
\label{PICP_methodology}

\paragraph{Output-partition.} Let $\Pi(d)$ be the set of all partitions of $[d]=\{1, \dots, d\}$. A partition $\mathcal{G} \in \Pi(d)$ can be written as $\mathcal{G} = \{G_1, \dots, G_m\}$, where for all $i,j\in[m]$ with $i \not=j$, we have $G_i\neq \emptyset,G_j\cap G_i=\emptyset$ and $\bigcup_{i=1}^m G_i = [d]$. We denote by $y^{G_j}=(y^i)_{i\in G_j}$ the sub-vector of the output in the $j$-th group. 

Our goal is to construct prediction sets of the form:
\begin{align}
\label{PICP_prediction_set}
\mathcal{C}^{\mathrm{FMCP}}_\alpha(x;\mathcal{G})&=\left\{
y\in\mathbb R^d:
y^{G_j}\in\mathcal C_\alpha^j(x),
\quad j=1,\ldots,m
\right\}\\&:= \mathcal{C}_\alpha^1(x)\times\dots\times\mathcal{C}_\alpha^m(x),  
\end{align}
where the subsets $\mathcal{C}_\alpha^j, j=1,\dots,m$ are low-dimensional regions each covering a subset of the outputs. We refer to them as \textit{sub-prediction sets}.\\

We structure our FMCP framework into three main steps:

 \begin{enumerate}
     \item 
First,  we  fix an \textit{output-partition} $\mathcal{G}\in\Pi(d)$,  $\mathcal{G}:=\{G_1,\ldots,G_m\}$ composed of $m\in [d]$ groups of size $d_1,\dots,d_m$. We thus have $\sum_{j=1}^m d_j=d$. The role of $\mathcal{G}$ is to \textit{determine the structure} of the resulting prediction set, as for each sub-prediction set we have $\mathcal{C}^j_\alpha(x)\subseteq \mathbb R^{d_j}, \forall j\in[m]$.  The novelty of this formulation lies in the fact that we can choose the cardinalities of the groups as we want: $$|G_j|=d_j, \text{ for any } d_1,\dots,d_m\ge 1, \text{ s.t } \sum_{j=1}^m d_j=d.$$

For example, if $d$ is even,   $\mathcal{G}:=\{\{1,2\},\dots\{d-1,d\}\}$ is a pairwise output-partition. Note that when $m=1$, then the output-partition is $\mathcal{G}=\{\{1,\dots,d\}\}$, and \eqref{PICP_prediction_set} reduces to a single $d$-dimensional prediction set $\mathcal{C}_\alpha(x)\subseteq\mathbb{R}^d$. When $m=d$, then $\mathcal{G}=\{\{1\},\dots\{d\}\}$ and the prediction set becomes a Cartesian product of $d$ univariate sets $\mathcal{C}_\alpha^j(x)\subseteq \mathbb{R}$.

We assume that the predictive model $\hat h$ can be decomposed  into group-specific \textit{sub-predictive models}, denoted by $\hat h=\big(\hat h_1,\ldots,\hat h_m\big)$, where $\hat h_j$ is the base predictor associated with the outputs indexed by group $G_j$. 

\item Second, we  define $m$ nonconformity score functions, each acting on a different group of the output:
\[
    s^j : \mathcal{X} \times \mathbb{R}^{|G_j|} \longrightarrow  \mathbb{R},
    \quad
   \bigl(x, y^{G_j}\bigr)\longrightarrow s^j(x,y^{G_j};\hat h_j;\mathcal{G})
\]
for $j=1,\dots,m$. We write $s^j(x,y^{G_j};\hat h_j;\mathcal{G})$ to emphasize the dependence on both the output-partition $\mathcal{G}$ and the sub-predictive model $\hat h_j$. We refer to $s^1,\dots,s^m$ as \emph{nonconformity sub-scores}. Thus, one could consider any multivariate nonconformity-scores \citep{Dheur2025-unified} as sub-scores. 


While one could apply the  SCP procedure from Section~\ref{sec:split-cp} separately to the nonconformity sub-scores $s^1,\dots,s^m$, thereby obtaining $m$ sub-prediction sets $\mathcal{C}^1_\alpha(x),\dots,\mathcal{C}^m_\alpha(x)$, each satisfying the finite-sample coverage guarantee \eqref{Split-CP_coverage}, this separate calibration does not imply coverage of the product set $\mathcal{C}^1_\alpha(x)\times\dots\times\mathcal{C}^m_\alpha(x)$. More precisely, it does not guarantee that for a new exchangeable test point  $(X_{n+1},Y_{n+1})$, we have \textit{joint finite-sample coverage}:
\begin{equation}
    \label{joint_coverage}
\mathbb{P}\bigl(Y_{n+1}\in\mathcal{C}_\alpha^\text{FMCP}(X_{n+1})\bigl)=\mathbb{P}\bigl(Y_{n+1}^{G_1}\in\mathcal{C}_\alpha^1(X_{n+1}),\dots,Y_{n+1}^{G_m}\in\mathcal{C}_\alpha^m(X_{n+1})\bigr)
\ge 1-\alpha. 
\end{equation}

\item In order to achieve finite-sample joint coverage \eqref{joint_coverage}, let us write our FMCP prediction set as follows:
\begin{equation}
    \label{eq:pred_set_s_le_q_j}
\mathcal{C}^{\text{FMCP}}_\alpha(x)
=
\bigtimes_{j=1}^m \mathcal{C}_\alpha^j(x)
=
\bigtimes_{j=1}^m \left\{
y^{G_j}\in\mathbb{R}^{|G_j|} :
s^j(x,y^{G_j};\hat h_j;\mathcal{G}) \le \hat q^j_\alpha
\right\},
\end{equation}

where $\hat q_\alpha^j$ is a threshold associated with group $G_j$. 

The final step of the FMCP method is to control the thresholds $\hat q_\alpha^1,\dots,\hat q^m_\alpha$ jointly, through a \textit{Joint Calibration Strategy} (JCS).
 \end{enumerate}
Existing JCS methods are typically formulated for settings with $d$ individual tests \citep{sedgwick2012,vovk2013transductive,2025maxrank}, i.e., the case where $m=d$. We extend these approaches to our setting by applying them to the groups $G_1,\dots,G_m$. Denoting the calibration sub-score of the $j$-th group for the $i$-th calibration point as $s^j_i:=$ $s^j(X_i,Y_i^{G_j};\hat h_j;\mathcal{G})$, we focus on three particular JCSs that are common in CP:

\begin{enumerate}
    \item \textbf{Bonferroni Calibration.}
    The thresholds in \eqref{eq:pred_set_s_le_q_j} are $\hat q^j_\alpha:=\text{Quantile}_{1-\alpha_j}(\{s^j_i\}_{i=1}^n)$, where $\alpha_1,\dots,\alpha_m \ge 0$ and $\sum_{j=1}^m \alpha_j \le \alpha$. Unless otherwise stated, we use equal miscoverage allocation,
i.e., $\alpha_j=\alpha/m$ for all $j\in[m]$.

    \item \textbf{Max-Aggregation.}
    We compute the same threshold for all sub-prediction sets, by aggregating the nonconformity sub-scores through their maximum: $\hat q^j_\alpha=\hat{Q}_\alpha, \forall j\in[m]$ where  $\hat Q_\alpha:=\text{Quantile}_{1-\alpha}(\{\max _js^j_i\}_{i=1}^n)$. 

    \item \textbf{Max-Rank.} We take $\hat q^j_\alpha:=s^j_{(R_{\max})}$ where 
  $R_{\max}:=1+\text{Quantile}_{1-\alpha}(\{\max _j\text{Rank}(s^j_i)\}_{i=1}^n)$,  where $s^j_{(r)}$ denotes the $r$-th order statistic of the $j$-th sub-score sample, and Rank($s^j_i$) denotes the rank of the $s^j_i$ in the set $\{s^j_1,\dots,s^j_n\}, \; j=1,\dots,m$ \citep{2025maxrank,schlembach2026corrected}.
   
\end{enumerate}

For arbitrary nonconformity sub-scores, we denote the FMCP prediction sets $\mathcal{C}_\alpha^\text{B-FMCP}$, $\mathcal{C}_\alpha^\text{M-FMCP}$ and $\mathcal{C}_\alpha^\text{MR-FMCP}$ to illustrate how sub-prediction sets are calibrated, either through Bonferroni, Max-Aggregation, or Max-Rank JCS, respectively. 
To simplify notations, we  drop the dependence on the predictive model $\hat h$.

\begin{figure}
    \centering
    \includegraphics[width=0.99\linewidth]{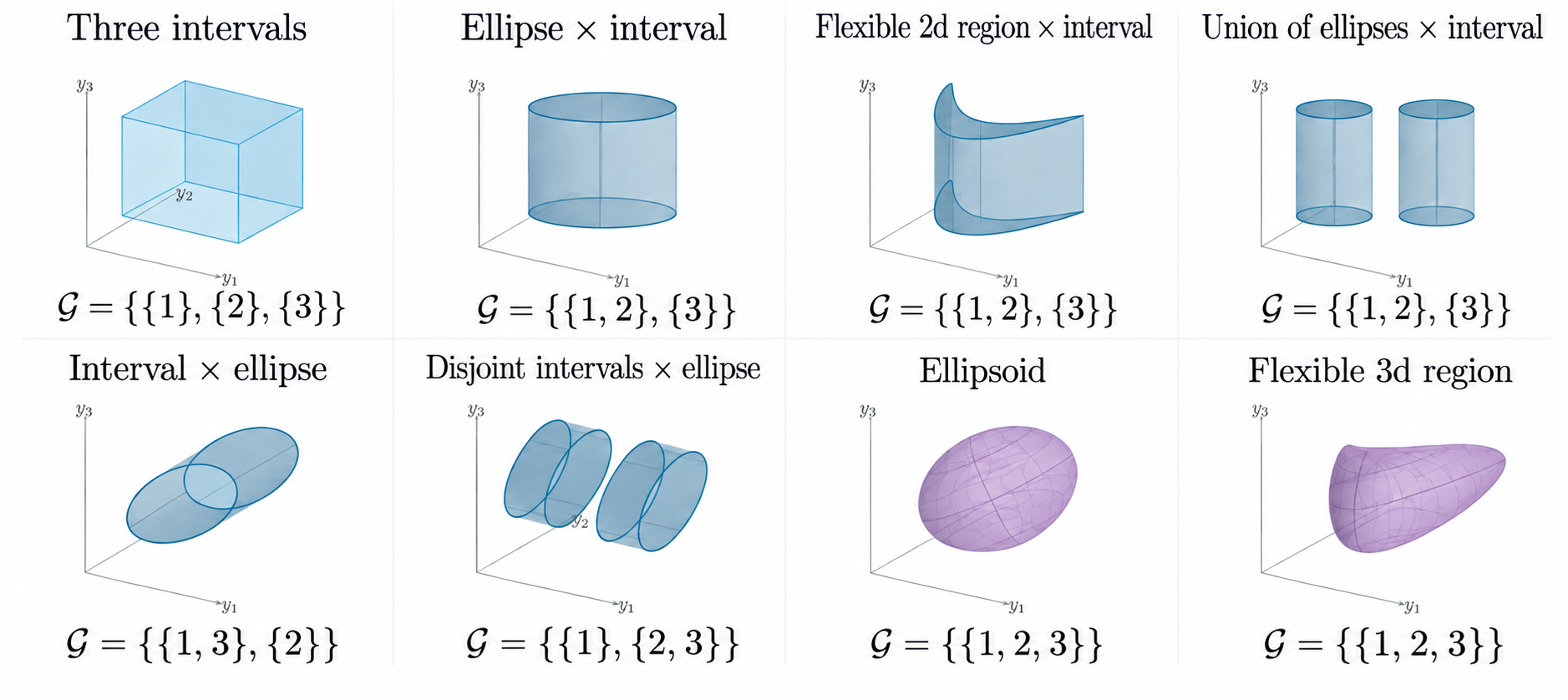}
    \caption{Illustration of prediction sets in FMCP using different output-partitions and nonconformity scores. The resulting sets range from
hyperrectangles to products of ellipses or disconnected
regions.}
\label{fig:fmcp_predsets}
\end{figure}

Our FMCP framework  allows different prediction geometries to be combined with different JCSs, thus benefiting from greater flexibility compared to the standard SCP framework of Section~\ref{sec:split-cp}, as we illustrate in Figure \ref{fig:fmcp_predsets}. In fact, it encapsulates various instances of multi-output CP methods, as illustrated in Table~\ref{tab:PICP_special_cases}. 
\begin{table}[t]

\centering
\small
\begin{tabular}{cccc}

\toprule
$m$ & Sub-scores & JCS & CP method of \\
\midrule
$1$
& Mahalanobis 
& Max-Aggregation
& \citep{messoudi2022ellipsoidal,ellipse3} \\

$1$
& Sampling-based scores 
& Max-Aggregation
& \citep{wang2022probabilistic,Dheur2025-unified} \\
$1$ & HPD score/DR-CP score 
& Max-Aggregation
&\citep{izbicki2022cd,sadinle2019least} \\

$d$
& CQR \citep{CQR}
& Max-Aggregation
& \citep{MCP_zhou2024conformalized} \\

$d$
& Absolute residuals
& Bonferroni
& \citep{vovk2013transductive} \\

$d$
& Absolute residuals
& Max-Rank
& \citep{2025maxrank} \\
\bottomrule
\end{tabular}
\caption{Existing CP methods recovered as special cases for particular choices of $m$, sub-scores, and JCS, of our FMCP framework.}
\label{tab:PICP_special_cases}
\end{table}





\paragraph{Asymptotic Balance.}
\label{sec:eff+balance}
In addition to coverage and efficiency, we also examine \textit{balance} for the sub-prediction sets. This criterion arises naturally within the FMCP framework, since the prediction set is factorized over output groups, allowing us to assess whether miscoverage is evenly distributed across the sub-prediction sets through the groupwise probabilities \(\mathbb{P}({Y_{n+1}^{G_j}\notin\mathcal{C}^j_\alpha(X_{n+1}))}\).

 A product region
may satisfy nominal joint coverage while concentrating miscoverage in a subset of factors.
Groupwise balance is therefore a reliability or stability criterion for decomposable prediction
regions.  For example, if the target joint coverage is 80\% for a bivariate output ($d=2$), one could construct a valid hyperrectangular prediction set  that achieves 89\% coverage in the first dimension and 81\% in the second. While such a solution satisfies the joint coverage requirement, it may be undesirable in practice.

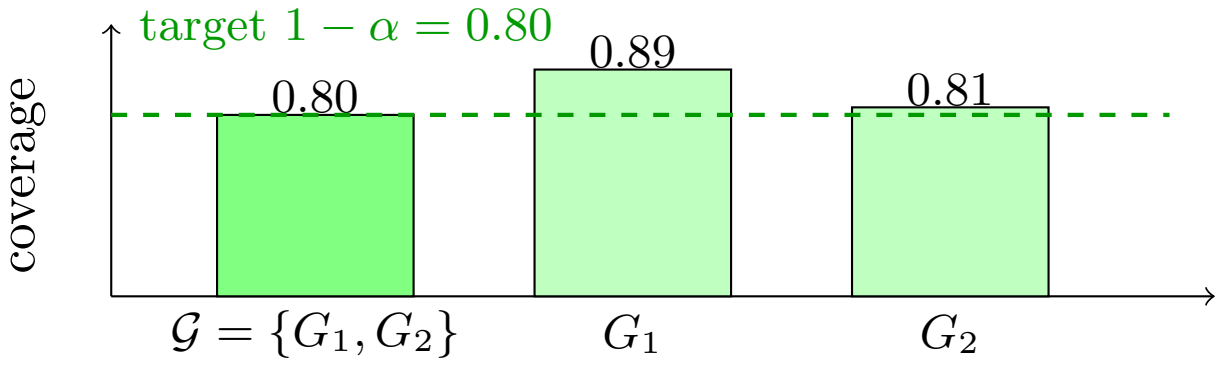
\begin{figure}
\centering
\begin{tikzpicture}[scale=1.0, every node/.style={font=\small}]

  \draw[->] (0,0) -- (0,1.8);
  \node[rotate=90] at (-0.55,0.8) {coverage};

  \draw[->] (0,0) -- (7.3,0);

  \fill[green!50!white] (0.7,0) rectangle (2.0,1.20);
  \draw (0.7,0) rectangle (2.0,1.20);
  \node at (1.35,-0.25) {\footnotesize \footnotesize $\mathcal{G}=\{G_1,G_2\}$};
  \node at (1.35,1.32) {\footnotesize 0.80};

  \fill[green!25!white] (2.8,0) rectangle (4.1,1.50);
  \draw (2.8,0) rectangle (4.1,1.50);
  \node at (3.45,-0.25) {\footnotesize $G_1$};
  \node at (3.45,1.62) {\footnotesize 0.89};

  \fill[green!25!white] (4.9,0) rectangle (6.2,1.25);
  \draw (4.9,0) rectangle (6.2,1.25);
  \node at (5.55,-0.25) {\footnotesize $G_2$};
  \node at (5.55,1.37) {\footnotesize 0.81};

  \draw[green!60!black, dashed, thick]
       (0,1.20) -- (7.0,1.20);

  \node[
    green!60!black,
    anchor=south west
  ] at (0.05,1.5)
  {\footnotesize target $1-\alpha=0.80$};

  \node at (3.5,-0.65)
  {};

\end{tikzpicture}

\caption{Illustration of groupwise imbalance. Having joint coverage does not imply balanced groupwise coverage.}
\label{fig:groupwise_imbalance}
\end{figure}

To quantify this, 
\citet{hyperectangle_CP} introduce   \textit{asymptotic balance}, for hyperrectangular prediction sets. We extend this definition to our FMCP framework, which we call  asymptotic groupwise balance (\textbf{AGB}):
\begin{definition} \label{def:asymptotic_balance}
Fix an output-partition $\mathcal{G}=\{G_1,\dots,G_m\}$. For a new test point $(X_{n+1},Y_{n+1})$ exchangeable with $\mathcal{D}_{\mathrm{cal}}$, consider a Cartesian product of sub-prediction sets $\mathcal{C}_\alpha(X_{n+1};\mathcal{G}):=\bigtimes_{j=1}^m \mathcal{C}_\alpha^j(X_{n+1})$. Let $\alpha_{n,j} := P(Y^{G_j}_{n+1} \notin \mathcal{C}_\alpha^j(X_{n+1})), \, \forall j = 1, \dots, m$. Then $\mathcal{
C
}_\alpha(X_{n+1};\mathcal{G})$ is said to achieve asymptotic balance if
\[
\max_{i} \{ | \alpha_{n,i} - \frac{1}{m} \sum_{j=1}^{m} \alpha_{n,j} | \} \xrightarrow[n\to \infty]{} 0
\]
\end{definition}

\citet{hyperectangle_CP} prove that their method,  based on Max-Aggregation JCS, achieves asymptotic balance under a strong assumption\footnote{The authors assume the sub-scores share the same conditional distribution after being shifted and scaled.}. We further generalize to conditional asymptotic balance: 
\begin{definition}
\label{def:cond_balance}
Consider a map  $\pi:\mathcal{X}\to \Pi(d)$. For a new test point $(X_{n+1},Y_{n+1})$ exchangeable with $\mathcal{D}_{\mathrm{cal}}$,
consider a Cartesian product of sub-prediction sets $\mathcal{C}_\alpha(X_{n+1},\mathcal{G}):=\bigtimes_{j=1}^m \mathcal{C}_\alpha^j(X_{n+1})$ using an output-partition $\mathcal{G}$, and denote \\
$\alpha^\mathcal{G}_{n,j} := P(Y^{G_j}_{n+1} \notin \mathcal{C}_\alpha^j(X_{n+1})|\pi(X_{n+1})=\mathcal{G}), \, \forall j = 1, \dots, m$. Then $\mathcal{
C
}_\alpha(X_{n+1};\mathcal{G})$ is said to achieve  conditional asymptotic groupwise balance if
\[
\max_{i} \{ | \alpha^\mathcal{G}_{n,i} - \frac{1}{m} \sum_{j=1}^{m} \alpha_{n,j}^\mathcal{G} | \} \xrightarrow[n\to \infty]{} 0 \qquad \forall\mathcal{G}\in\Pi(d) \text{ s.t } \mathbb P(\pi(X_{n+1})=\mathcal{G})>0.
\]
\end{definition}


\subsection{Statistical Properties of FMCP }
\label{subsec:FCMP_properties}
We now establish some statistical properties of our FMCP framework, and clarify the relationship between finite-sample coverage, the JCSs, asymptotic balance and other types of guarantees.

\paragraph{Finite-Sample Coverage.}
The finite-sample coverage guarantee of the FMCP framework is not automatic for arbitrary, data-dependent choices of the partition $\mathcal{G}$. For instance, if $\mathcal{G}$ is selected after observing the new test feature $X_{n+1}$, then the test sub-score
$s^j(X_{n+1},Y^{G_j}_{n+1}; \pi(X_{n+1}))$
need not be exchangeable with the calibration sub-scores
$s^j(X_i,Y_i^{G_j}; \pi(X_{n+1}))$, which may invalidate the usual split conformal argument. For this reason, we will refer to an output-partition $\mathcal{G}$ as \textit{data-independent} if it is independent of the calibration set $\mathcal{D}_{\mathrm{cal}}$ and the test point $(X_{n+1},Y_{n+1})$. 

\begin{proposition}\label{prop:FCP_cov}
Consider a data-independent  output-partition $\mathcal{G}$. Under exchangeability of $\mathcal{D}_{\mathrm{cal}} \cup \{(X_{n+1},Y_{n+1})\}$,  $\mathcal{C}_\alpha^\mathrm{B-FMCP}(X_{n+1})$, $\mathcal{C}_\alpha^\mathrm{M-FMCP}(X_{n+1})$ and $\mathcal{C}_\alpha^\mathrm{MR-FMCP}(X_{n+1})$ satisfy the finite-sample coverage guarantee \eqref{Split-CP_coverage}.
\end{proposition}

\paragraph{Balance.} All JCSs considered make the FMCP set achieve the marginal finite-sample coverage guarantee as shown in Proposition~\ref{prop:FCP_cov}.  However, they exhibit distinct properties due to their differing quantile choices in \eqref{eq:pred_set_s_le_q_j}. For instance, \citet{2025maxrank} prove that Max-Rank JCS yields quantiles smaller than Bonferroni in specific cases. In the next proposition, we show that the JCSs have a direct impact on AGB.

\begin{proposition}
\label{prop:maxrank_assymptoticbalance} Let $\mathcal G=\{G_1,\dots,G_m\}$ be a data-independent partition of $[d]$. Assume that, conditional on the fitted model and output-partition, the calibration and test score vectors are i.i.d., with continuous groupwise marginals. Then both $\mathcal{C}_\alpha^\mathrm{B-FMCP}(X_{n+1})$ and $\mathcal{C}_\alpha^\mathrm{MR-FMCP}(X_{n+1})$ are asymptotically groupwise balanced.
    \end{proposition}
Proposition~\ref{prop:maxrank_assymptoticbalance} motivates the use of Bonferroni and Max-Rank JCS when AGB is a priority, whereas Max-Aggregation may allocate miscoverage unevenly across the groups. 

\paragraph{Conditional guarantees.} The choice of the JCS also affects whether we can achieve conditional guarantees in FMCP. For example, we can achieve (asymptotic) conditional coverage via suitably designed nonconformity scores \citep{izbicki2022cd, Dheur2025-unified}. In this setting, Bonferroni calibration provides a useful guarantee that other JCSs generally lack, which is asymptotic conditional coverage.


\begin{proposition}\label{prop:BFCP_joint_cond}Fix a data-independent output-partition $\mathcal{G}=\{G_1,\ldots,G_m\}$. Suppose that for each group $G_j$, the nonconformity sub-score $s^j$ induces a sub-prediction set with asymptotic conditional coverage, i.e., for $P_X$-almost every $x$:
$$ \lim_{n \to \infty} \sup \mathbb{P}\left(Y_{n+1}^{G_j} \notin \mathcal{C}_\alpha^j(x) \;\middle|\; X_{n+1} = x\right) \le \alpha/m,$$ 
  then  the prediction set  $\mathcal{C}_\alpha^{\mathrm{B\text{-}FMCP}}(X_{n+1})$ satisfies:
  $$\lim_{n \to \infty}\inf  \mathbb{P}\left(Y_{n+1} \in \bigtimes_{j=1}^m\mathcal{C}_\alpha^j(x)\big|X_{n+1}=x\right)\ge 1-\alpha.$$\end{proposition}

\begin{remark}
Without additional distributional assumptions, exact conditional coverage is known to be impossible in general \citep{foygel2021limits}. Nevertheless, several nonconformity scores in the literature can recover this guarantee asymptotically \citep{izbicki2022cd,Dheur2025-unified}. \end{remark}

Additionally, in our FMCP framework where the output-partition can be seen as a hyperparameter, we can also achieve \textit{conditional-partition coverage}, which is similar to Mondrian-type calibration \citep{vovk2003mondrian,cabezas2025regression}. 

For that, consider a discrete rule $x\mapsto \pi(x)\in\Pi(d)$. For example, one may set \(\pi(x)=\mathcal G'\) for \(x\in A\) and \(\pi(x)=\mathcal G''\) for \(x\in A^c\). In this case we can get a guarantee of the form $$\mathbb{P}\!\left\{Y_{n+1}\in \mathcal{C}^{\mathrm{FMCP}}_\alpha(X_{n+1}) \,\middle|\, \pi(X_{n+1})=G\right\} \ge 1-\alpha.$$

We discuss in Appendix \ref{app:mondrian_alg} how we can use this approach to learn a data-dependent output-partition while keeping finite-sample coverage. \\

To summarize, the above properties  highlight the flexibility of our FMCP framework, which delivers distinct guarantees and structural properties depending on the chosen combination of output-partition, nonconformity sub-scores and JCSs.

\section{On Volume Minimization in FMCP}

\label{sec:volume_minimization_fmcp}

The general goal of our FMCP framework is to build interpretable Cartesian product sets with small volume. In our setting, two ingredients impact the volume: the sub-scores and the output-partition\footnote{While the JCS also affects volume, we mainly focus on the Bonferroni JCS.}. Consequently, we aim to study how these components interact and ask: 
\begin{center}
   \itshape For a fixed output-partition, which nonconformity score minimizes the volume of the FMCP prediction set?  And for fixed nonconformity sub-scores, what is the volume-minimizing output-partition?
\end{center}


\begin{figure}[h]
    \centering
    \includegraphics[width=0.8\linewidth]{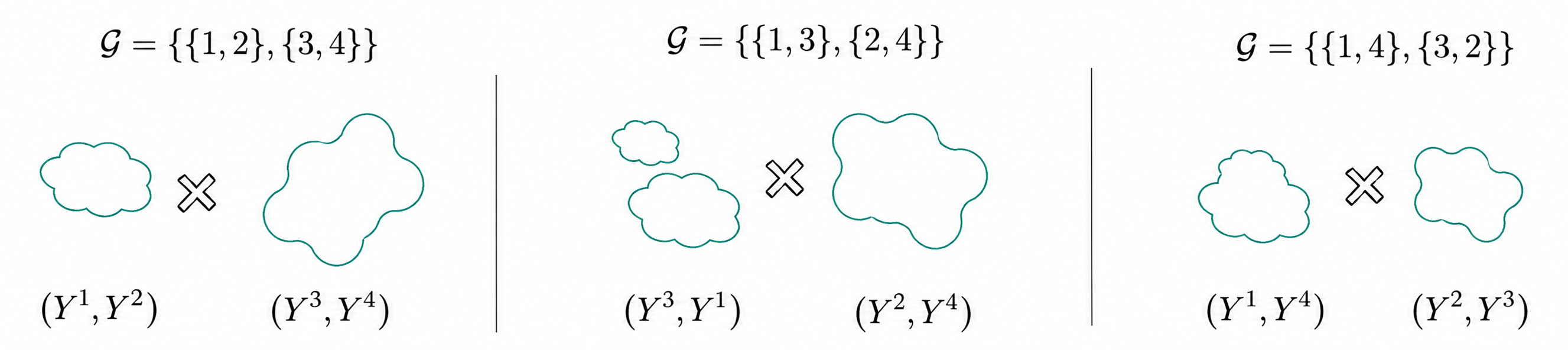}
    \caption{Illustration of how the choice of output-partition affects prediction-set
volume even for fixed groupwise nonconformity scores.
Different groupings of the same output coordinates can
produce Cartesian-product regions with different volumes.} 
    \label{fig:fmcp_vol_min}
\end{figure}

Consider $\alpha\in(0,1)$ and fix a data-independent output-partition \(\mathcal G=\{G_1,\ldots,G_m\}\). We first investigate which nonconformity sub-scores lead to the smallest prediction sets in two settings: (a) under groupwise conditional coverage constraints and (b) under a joint conditional coverage constraint, inspired by existing  optimality results.

All the results throughout this section are presented at the oracle level, where we denote by $\mathcal{C}_\alpha^{\star\mathrm{B\text{-}FMCP}}, \mathcal{C}_\alpha^{\star\mathrm{M\text{-}FMCP}}, \mathcal{C}_\alpha^{\star\mathrm{MR\text{-}FMCP}}$ the oracle  FMCP prediction sets built with the population quantiles corresponding to Bonferroni, Max-aggregation and Max-Rank JCS, respectively.

\subsection{Density-based sub-scores for volume minimization}

We prove in this section that using density-based sub-scores minimizes prediction-set volume for a \textit{fixed output-partition} under two types of conditional coverage constraint. For that, fix $\alpha_1,\dots,\alpha_m\in(0,1)$ such that $\sum_{j=1}^m \alpha_j \le \alpha.$ Consider the following classes of measurable sets: 

\begin{equation*}
\mathfrak A(x) =\left\{
\bigtimes_{j=1}^m A_j(x); \;A_j(x)\subseteq \mathbb{R}^{|G_j|},\;
\mathbb P\left(Y^{G_j}\in A_j(x)\mid X=x\right)
\ge 1-\alpha_j,\ \forall j\in[m]
\right\},\end{equation*}
\begin{equation*}
\mathfrak B(x) =\left\{
\bigtimes_{j=1}^m A_j(x); \;A_j(x)\subseteq \mathbb{R}^{|G_j|},\;
\mathbb P\left(Y\in \bigtimes_{j=1}^mA_j(x)\mid X=x\right)
\ge 1-\alpha\right\},\end{equation*}

We then show that the highest predictive density (HPD) score of \citet{izbicki2022cd} (originally introduced in the univariate setting) is the key ingredient allowing to minimize volumes for these two respective sets. In the oracle case, where the conditional density \(p(\cdot\mid x)\) of \(Y\mid X=x\) is known, we define the $j$-th HPD sub-score as
\begin{equation}
\label{HPD_sub_score}s_{\rm HPD}^j(x,y^{G_j};\mathcal{G})
:=
\mathbb P\left(
p_j(Y^{G_j}\mid x)\ge p_j(y^{G_j}\mid x)
\mid X=x
\right),\end{equation} 
where $p_j(\cdot\mid x)$ is the conditional density
 of $Y^{G_j}\mid X=x$. Thus, smaller HPD scores correspond to points with higher conditional density.  Assuming no-plateau on the conditional density, \citet{izbicki2022cd} show the HPD score yields the smallest set with conditional coverage. 
We now formalize the optimality results in the context of our FMCP framework.

\begin{proposition}
\label{prop:bonf_hpd_minvol}

Assume that, for each $j$ and almost every $x$,
$p_j(\cdot\mid x)$ exists and is positive, and has no
positive-probability density plateaus. 
Then, for almost every $x$, the oracle B-FMCP prediction set
\begin{equation}
\label{oracle_HPD_BFMCP_set}
\mathcal C_\alpha^{\star\rm B\text{-}FMCP}(x)
=
\bigtimes_{j=1}^m
\left\{
y^{G_j}:s_{\rm HPD}^j(x,y^{G_j};\mathcal{G})
\le 1-\alpha_j
\right\}
\end{equation}
solves the optimization problem:
\[
 \min_{A\in\mathfrak A(x)} \operatorname{Vol}(A).
\]
Additionally, if we assume $Y^{G_1},\dots,Y^{G_m}$ to be conditionally independent given $X=x$, then there exists $\alpha_1^\star(x),\dots,\alpha^\star_m(x)\in[0,\alpha]$ such that the  prediction set \begin{equation}
\label{oracle_HPD_FMCP_set}
\mathcal C_\alpha^{\star \mathrm{FMCP}}(x)
=
\bigtimes_{j=1}^m
\left\{
y^{G_j}:s_{\rm HPD}^j(x,y^{G_j};\mathcal{G})
\le 1-\alpha_j^\star(x)
\right\}
\end{equation}
 solves the optimization problem:
\[\min_{A\in\mathfrak B(x)} \operatorname{Vol}(A).
\]
\end{proposition}




\subsection{Volume-minimizing output-partition for Mahalanobis scores }
\label{sec:gaussian}





We now study which output-partition minimizes volume for a \textit{fixed nonconformity score}. Specifically, we establish an explicit mutual-information (MI) based criterion for selecting the \textit{pairwise} output-partition that minimizes the prediction set volume with Mahalanobis sub-scores. Focusing on pairwise partitions is motivated by two main considerations: $(i)$ interpretability, because two-dimensional sets remain visually interpretable while capturing bivariate dependencies; and $(ii)$  it allows the use of measures such as MI, which are naturally defined for pairs of variables. 

\subsubsection{The output-partition space}

Before introducing the main results, we refine the space of admissible output-partitions and provide more structure. Searching over the entire space $\Pi(d)$ quickly becomes computationally expensive as $d$ increases and may be unnecessary when a specific prediction-set geometry is desired. For instance, one may wish to construct a Cartesian product of two-dimensional prediction regions, as illustrated in Figure~\ref{fig:fmcp_vol_min}. This motivates restricting the search to partitions with prescribed group sizes, which we formalize below.

\begin{definition}
For any dimension of the output $d\ge 2$ and $m\in\{1,\dots,d\}$, fix $d_1,\dots,d_m\ge1$ satisfying $\sum_{j=1}^md_j=d$. We consider the set of partitions
$$ \mathfrak{J}_d(d_1,\dots,d_m):=\left\{\mathcal{G}\in\Pi (d);\mathcal{G}=\{G_1,\dots,G_m\}, |G_j|=d_j\, \forall j\in[m]\right\}.$$    
\end{definition}
Thus, \(\mathfrak{J}_d(d_1,\ldots,d_m)\) contains all partitions of the \(d\) output coordinates into \(m\) groups with cardinalities \(d_1,\ldots,d_m\).
In particular, if \(d\) is even, then
\(\mathfrak J_d(2,\ldots,2)\) denotes the class of pairwise output
partitions. To illustrate:
\[
\mathfrak J_4(2,2)=\big\{\{\{1,2\},\{3,4\}\},\{\{1,3\},\{2,4\}\},\{\{1,4\},\{2,3\}\}\big\}.
\]

For any $\mathcal G=\{G_1,\ldots,G_m\}\in\mathfrak J_d(d_1,\ldots,d_m)$, denote by $\mu_{G_j}(x)\in\mathbb R^{d_j}$ and $\Sigma_{G_j}(x)\in\mathbb S^{d_j}_{++}$ the (oracle) conditional mean and covariance of $Y^{G_j}$ given $X=x$. In particular, for a pairwise output-partition $\mathcal P\in\mathfrak J_d(2,\ldots,2)$, we write each pair as $P_j=\{a_j,b_j\}$, so that $Y^{P_j}=(Y^{a_j},Y^{b_j})$.\\

\subsubsection{Mutual information-based output-partition selection}
Since providing a distribution-free result on how the sub-scores and JCSs interact to affect the prediction set volume is challenging, we assume an elliptical distribution for the data \citep{kelker1970distribution,fang2018symmetric}. This family can be viewed as a convenient extension of the multivariate normal distribution.

\begin{assumption}\label{ass:elliptical}
 
There exist measurable functions
$\mu:\mathcal X\to\mathbb R^d$ and
$\Sigma:\mathcal X\to\mathbb S_{++}^d$
such that, for every $x\in\mathcal X$,
\[
Y\mid X=x\sim
EC_d(\mu(x),\Sigma(x);g),
\]
where $\mathbb S_{++}^d$ denotes the space of
symmetric positive-definite matrices.
We assume that the elliptical generator $g$
is fixed across $x$, strictly decreasing, and normalized such that
$\mu(x)=\mathbb E[Y\mid X=x]$ and
$\Sigma(x)=\operatorname{Cov}(Y\mid X=x)$.
\end{assumption} 

 Under this assumption, the density has ellipsoidal level sets, which motivates the use of the (oracle) squared Mahalanobis distance for each nonconformity sub-score. For any $d_1,\dots,d_m$ summing to $d$, and for any $\mathcal{G}:=\{G_1,\dots,G_m\}\in \mathfrak J_d(d_1,\dots,d_m)$, the Mahalanobis sub-score for the $j$-$th$ group is defined as: 
\[
s^j_{\mathrm{Maha}}(x,y^{G_j};\mathcal{G})
:=
\bigl(y^{G_j}-\mu_{G_j}(x)\bigr)^\top \Sigma_{G_j}(x)^{-1}\bigl(y^{G_j}-\mu_{G_j}(x)\bigr).
\]
In fact, the Mahalanobis score is equivalent to the HPD score \eqref{HPD_sub_score} in the following sense:

\begin{lemma}
\label{lem:hpd_maha_equiv}
Suppose Assumption~\ref{ass:elliptical} holds and fix a data-independent partition
\(\mathcal G=\{G_1,\ldots,G_m\}\). Then, for each group \(G_j\), 
\[
s_{\rm HPD}^j(x_1,y_1^{G_j};\mathcal G)
<
s_{\rm HPD}^j(x_2,y_2^{G_j};\mathcal G)
\iff
s^j_{\mathrm{Maha}}(x_1,y_1^{G_j};\mathcal G)
<
s^j_{\mathrm{Maha}}(x_2,y_2^{G_j};\mathcal G)
\]
\end{lemma}

The result follows from the fact that, under Assumption  \ref{ass:elliptical}, the elliptical density generator is strictly decreasing, making the HPD score a strictly increasing transformation of the Mahalanobis score through its common CDF, which is independent of $x$.


\paragraph{Setup.} For any pairwise output-partition $\mathcal{P}\in \mathfrak J_d(2,\ldots,2) $, we consider the FMCP prediction set built with the associated  nonconformity sub-scores $s^j_{\mathrm{Maha}},j=1,\dots,m$: \[
\mathcal{C}_\alpha^{\mathrm{FMCP}}(x;\mathcal{P})=\bigtimes_{j=1}^m
\left\{y^{P_j}\in\mathbb{R}^2:\ s^j_{\text{Maha}}(x,y^{P_j};\mathcal{P})\le \hat q_\alpha^j\right\}.
\]
and $\hat q_\alpha^j$ is the empirical quantile selected through one of the JCSs. 
 Geometrically, $\mathcal{C}_\alpha^{\mathrm{FMCP}}$ is a Cartesian product of ellipses. We also define the oracle FMCP set obtained by
replacing the empirical quantiles with their population counterparts: 
\[
\mathcal{C}_\alpha^{\star\mathrm{FMCP}}(x;\mathcal{P})=\bigtimes_{j=1}^m
\left\{y^{P_j}\in\mathbb{R}^2:\ s^j_{\text{Maha}}(x,y^{P_j};\mathcal{P})\le  q_\alpha^{\star,j}\right\}.
\]



\begin{definition}
For two output coordinates $Y^a$ and $Y^b$,
the mutual information conditional on $X=x$ is
defined as
\[
\operatorname{MI}(Y^a;Y^b|X=x)
=
\int_{\mathbb R^2}
p_{a,b}(u,v\mid x)
\log
\frac{p_{a,b}(u,v\mid x)}
{p_a(u\mid x)p_b(v\mid x)}
\,du\,dv,
\]
whenever the integral is well-defined.
\end{definition}

 Conditional mutual information (CMI) measures how much knowing one of the variables reduces uncertainty about the other. It is equal to zero if the pair is conditionally independent given $X=x.$ If $(Y^a,Y^b)\mid X=x$ follows a bivariate Gaussian distribution
with conditional correlation coefficient $\rho_{a,b}(x)\in(-1,1)$, then $
\mathrm{MI}(Y^a;Y^b\mid X=x)
=-\frac{1}{2}\log\left(1-\rho_{a,b}(x)^2\right)$. We explain in more detail how the CMI is computed in the elliptical case in Lemma \ref{app:MI_elliptical} of Appendix \ref{app:volum_minimization}.\\

For any pairwise output-partition $\mathcal{P}\in\mathfrak J_d(2,...,2)$, assuming $d$ is even, we denote $$\mathrm{TMI}(\mathcal P\mid X=x):=\frac{1}{m}\sum_{j=1}^m \mathrm{MI}(Y^{a_j};Y^{b_j}|X=x)$$ the mean CMI over the output pairs of  $\mathcal{P}$.   When this quantity is estimated using a covariance estimate $\widehat \Sigma$, we will denote it $\widehat{\text{TMI}}$. Throughout, we assume that the relevant pairwise CMI values are finite.
We now present our main theorems:


\begin{theorem}
\label{theorem: gaussian Bonf-FCP partition MI}
     Assume $d$ is even and $m=d/2$. Under Assumption \ref{ass:elliptical},   for a new feature $X=x$,  we have the following: 
     \begin{equation}
      \label{equation:argming=argmaxP}\arg\min_{\mathcal{P}\in\mathfrak J_d(2,\dots,2)}\mathrm{Vol}\bigl(\mathcal{C}^\mathrm{\star B-FMCP}_\alpha({x;\mathcal{P}})\bigr) =\arg \max_{\mathcal{P}\in\mathfrak J_d(2,\dots,2)} \mathrm{TMI}(\mathcal{P}|X=x)   
     \end{equation} 
\end{theorem}

By Theorem~\ref{theorem: gaussian Bonf-FCP partition MI} we connect the geometric constraint of volume minimization of the FMCP set with Bonferroni JCS and a statistical dependence criterion based on CMI. In words, the theorem states that the output-partition minimizing the volume of the (oracle) prediction set maximizes the mean CMI over the pairs. We denote the TMI-maximizing pairwise output-partition by 
\begin{equation}
    \mathcal{P}^\star(x)\in\arg \max_{\mathcal{P}\in\mathfrak J_d(2,\dots,2)} \mathrm{TMI}(\mathcal{P}|X=x)   \qquad \forall x\in\mathcal{X}.
\end{equation}

Note that the volume-minimizing partition $\mathcal{P}^\star(x)$ depends on the test input $X_{n+1}=x$, unlike the data-independent setting considered in Section~\ref{subsec:FCMP_properties}. Interestingly, our theorem provides an explicit criterion for determining how to group the outputs to minimize the prediction-set volume \textit{at each test input}.  This provides a principled interpretation: to maximize efficiency, one should group together outputs exhibiting the strongest conditional dependence, as measured by their aggregate CMI\footnote{Geometrically, for two conditionally independent outputs with equal conditional variances, the Gaussian prediction region is circular, whereas strong correlation produces a narrow ellipse with substantially smaller volume.}.  We further illustrate this interpretation in the following corollary:

\begin{corollary}
\label{corr:conditional_indep}
    Under Assumption \ref{ass:elliptical}, assume there exists a pairwise output-partition $\mathcal{P}_{\text{ind}}:=\{P_1,\dots,P_m\}$ which makes the pairs $Y^{P_1},\dots,Y^{P_m}$ conditionally independent given $X=x$. Then $\mathcal{P}_{\text{ind}}$ minimizes the volume of the prediction set $\mathcal{C}^\mathrm{\star B-FMCP}_\alpha({x;\mathcal{P}}),\; \mathcal{P}\in\mathfrak{J}_d(2,\dots,2)$.
\end{corollary}

To illustrate this concept,  consider $Y\mid X=x\sim\mathcal N(\mu(x),\Sigma(x))$
with $d=4$ and conditional covariance matrix
\[
\Sigma(x)=
\begin{pmatrix}
1 & \rho_{12}(x) & 0 & 0\\
\rho_{12}(x) & 1 & 0 & 0\\
0 & 0 & 1 & \rho_{34}(x)\\
0 & 0 & \rho_{34}(x) & 1
\end{pmatrix},
\]
where $|\rho_{12}(x)|,|\rho_{34}(x)|<1$.

\begin{figure}[h]
    \centering
    \includegraphics[width=1\linewidth]{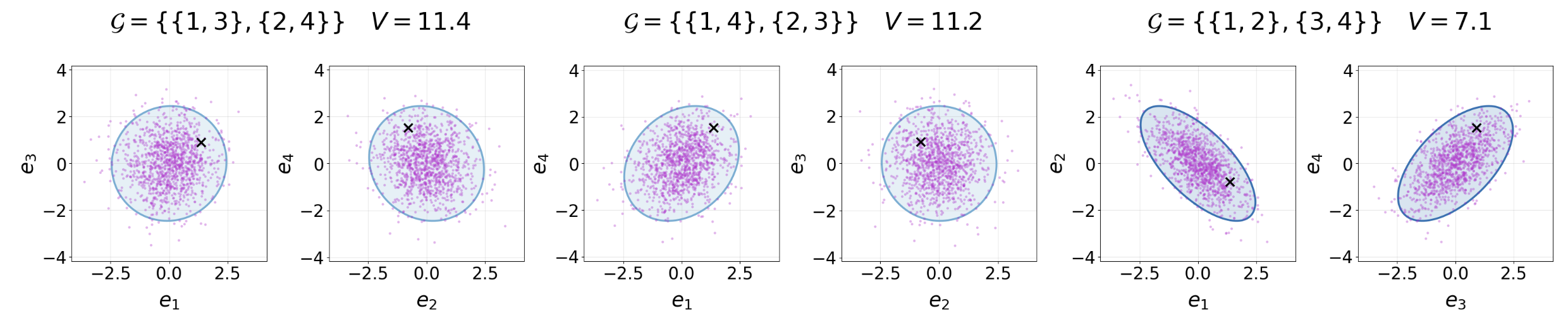}
    \caption{Sub-prediction set plots (DGP with $\Sigma_1$) in standardized output coordinates for one test point $x_0$ for all  pairwise output-partitions. 
The partition
$\{\{1,2\},\{3,4\}\}$ achieves volume $7.1$, compared
with $11.4$ and $11.2$ for the other two pairings. The purple points are generated samples from the conditional distribution $\tilde{Y}_i\sim P_{Y|X=x0}$.}
    \label{fig:heteros_sub_pred_plots}
\end{figure}

The partition
$\mathcal P_{\mathrm{ind}}=\{\{1,2\},\{3,4\}\}$
makes the two output groups conditionally independent.
Hence, by Theorem~\ref{theorem: gaussian Bonf-FCP partition MI},
it minimizes the oracle B-FMCP prediction-set volume, i.e.,
\[
\operatorname{Vol}\bigl(
\mathcal C_\alpha^{\star\mathrm{B-FMCP}}
(x;\mathcal P_{\mathrm{ind}})
\bigr)
\le
\operatorname{Vol}\bigl(
\mathcal C_\alpha^{\star\mathrm{B-FMCP}}
(x;\mathcal P)
\bigr),
\quad
\forall\mathcal P\in\mathfrak J_4(2,2).
\]
 This is intuitive  as considering any other output-partition can only reduce the TMI because of the conditional independence:
$\mathrm{MI}(Y^k;Y^\ell \mid X=x)
=0, \; \forall k\in\{1,2\}, \ell \in\{3,4\}.$  We further illustrate in Figure~\ref{fig:heteros_sub_pred_plots} how the choice of output-partition affects prediction-set volume, using an example from the simulated experiments of Section~\ref{sec:simu_experiments}.

\begin{remark}
   In Appendix~\ref{CMI_vol_extension_wilks}, we extend
Theorem~\ref{theorem: gaussian Bonf-FCP partition MI}
and Corollary~\ref{corr:conditional_indep} to arbitrary fixed
group sizes $(d_1,\ldots,d_m)$, characterizing the
volume-minimizing partition through the conditional
Wilks' Lambda statistic instead of conditional mutual information.
\end{remark}

Our result also establishes an interesting connection with probabilistic graphical models, where MI has been used to characterize dependence structures and identify groups of strongly dependent variables \citep{graphs_bacu,graphs_liu}. The output coordinates $(Y^1,\dots,Y^d)$ can be viewed as nodes of a weighted graph, with each edge $(i,j)$ assigned a weight given by the conditional mutual information MI$(Y^i;Y^j\mid X=x)$.\\

We now establish a similar result for the other JCS. To do so, we specialize Assumption \ref{ass:elliptical} to the Gaussian case, as Max-Aggregation and Max-Rank depend on the maximum of \(m\) random variables, which is more challenging to study.
\begin{assumption}
\label{ass:gaussian}
    Conditionally on $X=x$, the output $Y$ follows a multivariate Gaussian distribution of mean \(\mu(x)\in\mathbb{R}^d\) and covariance  \(\Sigma(x)\in\mathbb{S}_{++}^d\):
$Y\mid X=x \sim \mathcal{N}\bigl(\mu(x),\Sigma(x)\bigr).$
\end{assumption}

\begin{theorem}
\label{thm:mi_criterion_maxrank_max}
Suppose $d$ is even and $m=d/2$ and that Assumption \ref{ass:gaussian} holds. Denote $c_{\alpha,d}:= \log\left(\frac{\log(2\alpha/d)}{\log(\alpha)}\right)$. Then, for a test input $X=x$, and for any two pairwise output-partitions $\mathcal P$ and $\mathcal P'$, if
\[
\mathrm{TMI}(\mathcal P\mid X=x)
>
\mathrm{TMI}(\mathcal P'\mid X=x)+c_{\alpha,d},
\]

then, the oracle FMCP set induced by $\mathcal{P}$ is smaller than the one induced by $\mathcal{P}'$:
$$\operatorname{Vol}\!\bigl(\mathcal{C}^\mathrm{\star M-FMCP}_\alpha({x;\mathcal{P}})\bigr)
<\operatorname{Vol}\!\bigl(\mathcal{C}^\mathrm{\star M-FMCP}_\alpha({x;\mathcal{P}'})\bigr),$$
$$\operatorname{Vol}\!\bigl(\mathcal{C}^\mathrm{\star MR-FMCP}_\alpha({x;\mathcal{P}})\bigr)
<\operatorname{Vol}\!\bigl(\mathcal{C}^\mathrm{\star MR-FMCP}_\alpha({x;\mathcal{P}'})\bigr)$$ 

\end{theorem}

 This further confirms the intuition of Theorem \ref{theorem: gaussian Bonf-FCP partition MI} that improving efficiency revolves around choosing the pairs which maximize the mean CMI. 

\subsection{Is it worth learning an input-dependent partition?}
\label{subsec:discussion X->G(X)}
Before presenting the implementations of FMCP, we discuss when learning a volume-minimizing output partition is beneficial and whether it needs to depend on the test input.

Our theoretical results suggest that selecting an appropriate output-partition can lead to substantial efficiency gains. Indeed, under Assumption \ref{ass:elliptical}, one can show that the relative volume reduction of the oracle B-FMCP set obtained by selecting the volume-minimizing partition \(\mathcal P^\star(x)\), compared with any other \(\mathcal P\in\mathfrak J_d(2,\dots,2)\), is exactly
\[
r(m,x):=1-\exp\left(-m\delta_{\mathrm{TMI}}(x)\right),
\]
where $\delta_{\mathrm{TMI}}(x)
=
\mathrm{TMI}(\mathcal P^\star(x)|X=x)
-
\mathrm{TMI}(\mathcal P|X=x)\geq 0.$
Thus, the efficiency gain depends on the difference in CMI between the partitions and can be substantial when this difference is large. For instance, when \(d=4\), \(m=2\), and \(\delta_{\mathrm{TMI}}(x)=0.2\), the relative volume reduction is approximately \(33\%\). Moreover,  for a fixed TMI gap, \(r\) increases with the number of pairs \(m\) (and thus the efficiency gain becomes more significant as the dimension $d$ of the output increases).

On the other hand, this raises an important question: does achieving these efficiency gains necessarily require learning \textit{an input-dependent} partition? Interestingly, this is not always the case. This is because the behavior of $x\to\mathcal{P}^\star(x)$ is governed by how the conditional dependence structure among the outputs varies with \(x\). For example, in the homoscedastic case \(\Sigma(x)=\Sigma\), the TMI-maximizing partition is constant across inputs. More generally, this can also occur under heteroscedasticity, provided that changes in the conditional covariance structure do not alter the ranking of candidate partitions. Our simulated experiments in Section~\ref{sec:simu_experiments}  illustrate this distinction: depending on the conditional covariance structure, $\mathcal{P}^\star$ can remain nearly constant across test inputs or vary substantially. Although this interpretation is established in our elliptical setting, it provides useful insights into when input-dependent partition selection may be beneficial in practice.

To illustrate, suppose that for test inputs $\{X_{n+\ell}\}_{\ell=1}^{100}$, we have $\mathcal{P}^\star(X_{n+\ell})=\mathcal{P}_0, \; \ell\in\{1,\dots,90\}$ and $\mathcal{P}^\star(X_{n+\ell})=\mathcal{P}_1, \; \ell\in\{91,\dots,100\}$, so $\mathcal{P}_0$ minimizes prediction-set volume for 90\% of the test points. In this case, we may choose $\mathcal{P}_0$ and fix it across all test points, as this may incur only a modest efficiency loss.  We also believe that a similar phenomenon arises in many real-world datasets, where a single partition $\mathcal{P}_{\min}\in\mathfrak J_d(2,\dots,2)$ can minimize the prediction-set volume for a large majority of inputs, although this need not hold universally. Importantly, in the distribution-free setting, learning a single partition considerably simplifies the construction of prediction sets with finite-sample coverage. This precisely motivates our implementation in Algorithm \ref{alg:volume_minimizing_FMCP}, which learns the partition minimizing the empirical average prediction-set volume.

\section{Implementations of the FMCP Framework}

We propose two implementations of FMCP for learning output-partitions.
The first, presented in Algorithm~\ref{alg:MI_FCMP}, relies on the
elliptical distributional assumption (Assumption~\ref{ass:elliptical}),
while the second, presented in Algorithm~\ref{alg:volume_minimizing_FMCP},
is fully distribution-free.

\subsection{Mutual-Information-Based Selection of Pairwise Output-Partitions}

Building on the results of Section~\ref{sec:gaussian}, particularly the volume-minimization criterion established in Theorem~\ref{theorem: gaussian Bonf-FCP partition MI}, we propose Algorithm~\ref{alg:MI_FCMP}, which selects the output-partition for each test input according to Equation~\eqref{equation:argming=argmaxP}.

\begin{algorithm}
\caption{MI-Based Pairwise Partition Selection for FMCP}
\label{alg:MI_FCMP}
\begin{algorithmic}[1]
\Require $\mathcal{D}_{\mathrm{train}}$,  $\mathcal{D}_{\mathrm{cal}}=\{(X_i,Y_i)\}_{i=1}^{n}$, $d$ must be even, test input $x_0$, $\alpha\in(0,1)$

\State Estimate conditional mean and covariance $\hat h:x\in\mathcal{X}\to(\hat \mu(x),\hat \Sigma(x))$ on $\mathcal D_{\rm train}$
\State Select $\widehat{\mathcal{P}}^\star(x_0)\in\arg\max_{\mathcal{P}\in \mathfrak J_d(2,\dots,2)}\widehat{\mathrm{TMI}}(\mathcal{P}|X_{n+1}=x_0)$ computed using the estimated $ \hat \Sigma(x_0)$. Denote $\widehat{\mathcal{P}}^\star(x_0)=\{P_1^\star,\dots, P_m^\star\}$.
\For{$j=1,\ldots,m$}
    \State Compute $M_{ij}=s_{\rm Maha}^j(X_i,Y_i^{ P_j^\star};\widehat {\mathcal P}^\star(x_0))$, for $i=1,\ldots,n$ using $\hat h$
    \State Set $\widehat q_\alpha^j={\rm Quantile}_{1-\alpha/m}(\{M_{ij}\}_{i=1}^n)$
\EndFor
\State \Return $\mathcal C_\alpha^{\rm B\text{-}FMCP}(x_0;\widehat{\mathcal{P}}^\star(x_0))=\bigtimes_{j=1}^m\{y^{P_j^\star}:s_{\rm Maha}^j(x_0,y^{ P_j^\star};\widehat{\mathcal P}^\star(x_0))\le \widehat q_\alpha^j\}$
\end{algorithmic}
\end{algorithm}

\begin{remark}
    Note that if $x\to \widehat{\mathcal P}^\star(x)$ is constant, i.e. $\widehat{\mathcal P}^\star(x)=\mathcal{P}_0\in\Pi(d), \forall x\in\mathcal{X}$ and $\mathcal{P}_0=\mathcal{P}_0(\mathcal{D}_\mathrm{train})$, then it is data-independent and finite-sample coverage holds. The dependence of $\hat{\mathcal P}$ on the test input $X_{n+1}=x$ is what invalidates the usual exchangeability argument.
\end{remark}
\begin{remark}[Computational efficiency]
Maximizing the TMI over
$\mathfrak J_d(2,\ldots,2)$ is equivalent to a maximum-weight
perfect matching problem, where edge weights correspond to
pairwise conditional mutual information. Rather than enumerating
all $(d-1)!!$ possible partitions, an optimal partition can be
found using a weighted blossom algorithm with $O(d^3)$ time
complexity. Although this is not the
main focus of this work, this observation provides a scalable
alternative for pairwise output-partition selection.
\end{remark}

 Note that Algorithm \ref{alg:MI_FCMP} estimates the mean and covariance to compute the estimated TMI in step 2, and builds the usual FMCP set $\mathcal C_\alpha^{\rm B\text{-}FMCP}$ in step 7 with the empirical quantiles rather than the population quantiles, as in practice we do not know the distribution of the data. We examine the primary theoretical properties of our algorithm under an elliptical data distribution, differentiating between the use of oracle values ($\mu, \Sigma$) and their empirical estimates.
 

\begin{proposition}
\label{prop:Algo1_coverage}
     Under Assumption \ref{ass:elliptical}, using the oracle $x\to(\mu(x),\Sigma(x))$, and assuming $\mathcal{D}_{\mathrm{cal}}\cup \{(X_{n+1},Y_{n+1})\}$ are i.i.d., the prediction set $\mathcal{C}^\mathrm{ B-FMCP}_\alpha({X_{n+1};\mathcal{P^\star}})$ of Algorithm \ref{alg:MI_FCMP} satisfies the finite-sample coverage guarantee \eqref{Split-CP_coverage}. Additionally, it is  asymptotically conditionally balanced.
\end{proposition}

Although the output-partition is test-dependent, as $\mathcal{P}^\star$ depends on $X_{n+1}$, Proposition~\ref{prop:Algo1_coverage} shows that we still maintain the conformal validity under
Assumption~\ref{ass:elliptical}. This is actually due to the fact that the Mahalanobis scores, when computed using the true mean and covariance, are whitened and remain exchangeable as we explain in Appendix \ref{app:volum_minimization}.\\

We next consider the more practical setting where only estimates
$(\hat{\mu},\hat{\Sigma})$ obtained from the training data are
available. In this case, the scores $M_{ij}$ in
Algorithm~\ref{alg:MI_FCMP} need not be exchangeable,
as they depend on
$\hat{\mathcal P}^\star$.
 Nevertheless, building upon the finite-sample coverage guarantee of Proposition~\ref{prop:Algo1_coverage}, we expect the  coverage to remain close to the nominal level if $\hat \mu, \hat \Sigma$ are accurate estimates of the oracle values. 



\begin{theorem}
    Assume $d=2m$ and denote \(p=|\mathcal D_{\mathrm{train}}|\). Assume the calibration set \(\mathcal{D_{\text{cal}}}=\{(X_i,Y_i)\}_{i=1}^n\), and test observation \((X_{n+1},Y_{n+1})\) are i.i.d. and satisfy \(Y_i\mid X_i=x\sim\mathcal N(\mu(x),\Sigma(x))\) under Assumption \ref{ass:gaussian}. 
Suppose that an estimation procedure yields deterministic sequences \(a_p,b_p\ge0\) converging to zero,  such that
$$
\mathbb P\!\left(
\max_{1\le i\le n+1}
\left\|
\Sigma(X_i)^{-1/2}
\bigl(\widehat\mu(X_i)-\mu(X_i)\bigr)
\right\|_2
\le a_p
\right)
\ge1-\delta_{\mu,p},
$$
$$
\mathbb P\!\left(
\max_{1\le i\le n+1}
\left\|
\Sigma(X_i)^{-1/2}\widehat\Sigma(X_i)\Sigma(X_i)^{-1/2}
-I_d
\right\|_{\mathrm{op}}
\le b_p
\right)
\ge1-\delta_{\Sigma,p}.
$$
with \(\Sigma(x),\widehat\Sigma(x)\succ0,\;\forall x\in\mathcal X\). Then there exists $p_0\ge 0$, such that $\forall p\ge p_0,$ the prediction set of Algorithm \ref{alg:MI_FCMP} satisfies:
$$
 \mathbb P\!\left(
Y_{n+1}\in
\mathcal C_\alpha^{\mathrm{B\text{-}FMCP}}(X_{n+1};\widehat{\mathcal{P}}^\star(X_{n+1}))
\right)
\ge
1-\alpha-\delta_{\mathrm{est}}-\Delta_p,
$$
where, 
$$
\Delta_p
:=
\frac{2m(a_p+b_p)}{1+a_p+b_p}
+m a_p(1+a_p+b_p)
, \quad\delta_{\mathrm{est}}
:=\delta_{\mu,p}+\delta_{\Sigma,p}.
$$
Additionally, we have with probability at least \(1-\delta_{\mathrm{est}}\),
\[
1\le
\frac{\operatorname{Vol}\bigl(
\mathcal C_\alpha^{\star\mathrm{B\text{-}FMCP}}
(X_{n+1};\widehat{\mathcal P}^\star(X_{n+1})\bigr)}
{\operatorname{Vol}\bigl(
\mathcal C_\alpha^{\star\mathrm{B\text{-}FMCP}}
(X_{n+1};\mathcal P^\star(X_{n+1})\bigr)}
\le
\left(\frac{1+b_p}{1-b_p}\right)^m.
\]
\label{thm:coverage_gap_hat_mu_sigma}
\end{theorem}



Theorem~\ref{thm:coverage_gap_hat_mu_sigma} provides a modular coverage guarantee: any mean and covariance estimators satisfying the stated uniform error bounds can be employed, with the resulting coverage penalty determined by their estimation errors and associated failure probabilities. Similar estimation assumptions appear in \citet{chen2016dynamic}. Although explicit values for the constants $a_p$, $b_p$, $\delta_{\mu,p}$, and $\delta_{\Sigma,p}$ are not provided therein, this connection suggests that our assumptions are reasonable for suitably chosen conditional mean and covariance estimators.\\

Finally, we study how the conformal calibration affects the output-partition selection.
Because the TMI criterion is valid for the oracle prediction set,  in practice one only has access to the volume of the FMCP set computed with empirical quantiles from a JCS. While TMI maximization and volume minimization are equivalent in the oracle case, the FMCP prediction set of Algorithm \ref{alg:MI_FCMP} depends on $\hat q_\alpha^1, \dots, \hat q^m_\alpha$, and hence depends on the calibration size $n$. Specifically, for a fixed test input $x$, we consider the
empirical volume-minimizing partition
\begin{equation}
\label{P_empirical_minimizer}
\widehat{\mathcal P}_n(x)
\in
\arg\min_{\mathcal P\in\mathfrak J_d(2,\dots,2)}
\operatorname{Vol}\left(
\mathcal C_\alpha^{\mathrm{B\text{-}FMCP}}(x;\mathcal P)
\right),
\end{equation}
where the prediction set is constructed using empirical quantiles
of the oracle Mahalanobis scores. We investigate how
$\widehat{\mathcal P}_n(x)$ compares with the TMI-maximizing
partition characterized in Theorem~\ref{theorem: gaussian Bonf-FCP partition MI}
under Assumption~\ref{ass:elliptical}:
\begin{equation}
\label{P_CMI_maximizer}
\mathcal P^\star(x)
\in
\arg\max_{\mathcal P\in\mathfrak J_d(2,\dots,2)}
\operatorname{TMI}(\mathcal P\mid X=x).
\end{equation}
In particular, we establish conditions under which these two
partitions coincide with high probability for a finite
calibration sample size $n$.


 
\begin{proposition}

\label{prop:partition_selection_finite_sample}
Let \(m\ge2\) and \(\delta\in(0,1)\). Suppose $d=2m$ and that Assumption \ref{ass:gaussian} holds.
Assume $\mathcal{P}^\star(x)$ in \eqref{P_CMI_maximizer} is unique. Define the MI gap
$$
\Delta_{\mathrm{MI}}(x)
:=
\min_{\mathcal P\neq \mathcal P^\star(x)}
\left[
\mathrm{TMI}(\mathcal P^\star(x)|X=x)
-
\mathrm{TMI}(\mathcal P|X=x)
\right].
$$ 
Let
$$
N_0(x,\delta)
=
1+\left\lfloor
\frac{
2m^2\log\left(2\binom{d}{2}/\delta\right)
}{
\alpha^2
\left[
1-\left(\frac{\alpha}{m}\right)^{
\tanh\left(\frac{\Delta_{\mathrm{MI}}(x)}{2}\right)
}
\right]^2
}
\right\rfloor.
$$
Then, for every fixed calibration size $n\geq N_0(x,\delta)$, we have
$$\mathbb{P}\left(\widehat{\mathcal P}_n(x)=\mathcal P^\star(x)\right)\ge 1-\delta.$$
\end{proposition}

This result establishes a finite-sample guarantee for recovering
the TMI-maximizing partition through empirical volume minimization.

\subsection{Distribution-free volume-minimizing output-partition}
\label{subsec:df-volume-partition-selection}

In the distribution-free setting, output-partition selection becomes more challenging. Unlike the setting of  Algorithm~\ref{alg:MI_FCMP} where $\mathcal{P}^\star(x)$ depends on the test input, we search for \textit{a single data-driven output-partition} that, once learned, remains fixed across test points\footnote{Nevertheless, we still propose in Appendix \ref{app:mondrian_alg} a procedure (Algorithm \ref{alg:loo-fmcp-mondrian}) that constructs an FMCP prediction set with a learned input-dependent  $\pi: \mathcal{X}\to \Pi(d)$ based on Mondrian calibration yielding a guarantee of the form: $\mathbb P\left\{
Y_{n+1}\in
\mathcal C_\alpha^{\mathrm{FMCP}}(X_{n+1};\mathcal G)
\,\middle|\,
\pi(X_{n+1})=\mathcal G\right\}\ge 1-\alpha.$}.\\

This choice is motivated by two considerations. First, allowing the partition to vary with the input can invalidate exchangeability of the sub-scores, so the standard FMCP calibration argument does not directly apply as explained before. Second, without additional distributional assumptions, the relationship between the output-partition, the choice of nonconformity sub-scores, and the resulting prediction-set volume is generally difficult to characterize analytically, making the learning of a volume-minimizing input-dependent partition particularly challenging. 
We highlight in Table \ref{tab:alg_comparison} the main differences between Algorithm 1 and Algorithm 2.

\begin{table}[h]

    \centering
     \caption{Comparison of Algorithms}
     \label{tab:alg_comparison}
\begin{small}
\begin{tabular}{p{0.23\textwidth} p{0.33\textwidth} p{0.33\textwidth}}
\toprule
 & \textbf{Algorithm 1} & \textbf{Algorithm 2} \\
\midrule
\textbf{Assumption}
& Elliptical (Assumption \ref{ass:elliptical})
& Distribution-free
\\
\addlinespace
\textbf{Criterion}
& Mutual-information 
& Empirical volume minimization
\\
\addlinespace
\textbf{Partition}
& Input-specific
& Fixed after selection
\\
\addlinespace
\textbf{Split}
& No calibration split
& Split $\mathcal{D}_{\mathrm{cal}}$ into two subsets
\\
\addlinespace
\textbf{Coverage}
& Assumption \ref{ass:elliptical}* 
& Always holds \\
\bottomrule
\end{tabular}
\end{small}

{\scriptsize * and using oracle Mahalanobis scores computed with the true $\mu,\Sigma$ parameters of the dataset}
   
\end{table}

To address these challenges, we pursue an optimization approach with the goal of learning a data-dependent output-partition that minimizes a specific criterion—namely, the expected volume of the resulting prediction set:
$$\mathcal{G}^{\mathrm{best}}\in \arg\min_{\mathcal{G}\in\Pi(d)} \mathbb{E}_{X\sim P_X}[\operatorname{Vol}  (\mathcal{C}_\alpha(X;\mathcal{G}))]$$

Searching over all possible output-partitions quickly becomes computationally infeasible and is not fundamentally of interest. We therefore restrict the search space to the set \(\mathfrak J_d(d_1,\dots,d_m)\), the set of partitions whose groups have fixed cardinalities \(d_1,\dots,d_m\). This restriction makes the comparison between candidate output-partitions fair, since all have the same group-size structure. A special case is the pairwise output-partitions considered in Section \ref{sec:gaussian}, i.e., the set \(\mathfrak J_d(2,\dots,2)\). In contrast, it would not be meaningful to compare partitions with very different group sizes; for example, a prediction set composed of two five-dimensional sub-prediction sets should not be directly compared with a ten-dimensional hyperrectangle, since the geometry of the two constructions is fundamentally different.\\

We implement this approach  as follows:  divide the calibration data into two subsets $\mathcal D_{\mathrm{cal}}=\mathcal D_{\mathrm{cal}}^{\mathrm{learn}}\sqcup
\mathcal D_{\mathrm{cal}}^{\mathrm{final}}$, where we learn the output-partition minimizing the (empirical) expected volume, which is then independent of $\mathcal D_{\mathrm{cal}}^{\mathrm{final}}$ which is used for the conformal calibration. Therefore our objective becomes:
$$\hat{\mathcal{G}}^{best}= \arg\min_{\mathcal{G}\in\mathfrak{J}_d(d_1,\dots,d_m)} \frac{1}{|\mathcal D_{\mathrm{cal}}^{\mathrm{learn}}|}\sum_{(X_i,Y_i)\in \mathcal D_{\mathrm{cal}}^{\mathrm{learn}}}\operatorname{Vol} (\mathcal{C}_\alpha(X_i;\mathcal{G}))$$

To compute $\operatorname{Vol} (\mathcal{C}_\alpha(X_i;\mathcal{G}))$, we proceed with a leave-one-out approach: for any nonconformity sub-score functions, we treat $X_i$ as a pseudo test point and calculate its volume using the empirical quantile of the sub-scores computed on $\mathcal D_{\mathrm{cal}}^{\mathrm{learn}}\setminus\{(X_i,Y_i)\}$.

We implement our approach in Algorithm \ref{alg:volume_minimizing_FMCP}.

\begin{algorithm}
\small
\caption{LOO Empirical Volume-Minimizing Partition Selection} %
\label{alg:volume_minimizing_FMCP}
\begin{algorithmic}[1]
\Require Training data \(\mathcal D_{\rm train}\), calibration data
\(\mathcal D_{\rm cal}=\{(X_i,Y_i)\}_{i=1}^{n}\), test input \(x\), nonconformity sub-score functions $s^1,\dots,s^m$,
group sizes $d_1,\dots,d_m$, a JCS, miscoverage $\alpha\in(0,1)$
\Ensure Prediction set \(\mathcal C_\alpha^{\rm FMCP}(x)\)

\State Fit the predictive model $\hat h$ on \(\mathcal D_{\rm train}\).

\State Split \(\mathcal D_{\rm cal}\) into two disjoint subsets \(\mathcal D_{\mathrm{cal}}^{\mathrm{learn}}
    = \{(X_i,Y_i)\}_{i=1}^{n_{\mathrm{learn}}}\) and $
\mathcal D_{\mathrm{cal}}^{\mathrm{final}}.$


\For{each \(\mathcal G=\{G_1,\ldots,G_m\}
    \in\mathfrak J_d(d_1,\ldots,d_m)\)}

    \State Compute the calibration sub-scores
    \(s^{j}_i\) using $\hat h$, for
    \(i=1,\ldots,n_{\mathrm{learn}}\), \(j=1,\ldots,m\).

    \For{\(i=1,\ldots,n_{\mathrm{learn}}\)}

        \State Compute the JCS thresholds
        \(\widehat{\boldsymbol q}_{\alpha,-i}(\mathcal G)
        = (\widehat q_{\alpha,-i}^{1}(\mathcal G),
           \ldots,\widehat q_{\alpha,-i}^{m}(\mathcal G))\)
        using the score vectors
        \[
        \left\{
            \bigl(s^{1}_k,\ldots,
                  s^{m}_k\bigr)
            : k\in[n_{\mathrm{learn}}] \setminus \{i\}
        \right\}.\]
        
        \State Compute the leave-one-out volume
        $\displaystyle \widehat V_i(\mathcal G)
        =
        \prod_{j=1}^{m}
        \operatorname{Vol}
        \left(
            \left\{
                y^{G_j}\in\mathbb R^{d_j} :
                s^{j}(X_i,y^{G_j};\mathcal{G})
                \le \widehat q_{\alpha,-i}^{j}(\mathcal G)
            \right\}
        \right).$

    \EndFor

    \State Compute the average leave-one-out volume
    $\widehat R_{\mathrm{LOO}}(\mathcal G)
    =
    \frac{1}{n_{\mathrm{learn}}}
    \sum_{i=1}^{n_{\mathrm{learn}}}
    \widehat V_i(\mathcal G).$

\EndFor

\State Select the average volume-minimizing output-partition
\[
\widehat{\mathcal G}^{\mathrm{best}}
\in
\arg\min_{
    \mathcal G\in\mathfrak J_d(d_1,\ldots,d_m)}
\widehat R_{\mathrm{LOO}}(\mathcal G),
\]
\State Compute $s^j(X_i,Y_i^{\hat {G}^{\mathrm{best}}_j};\widehat{\mathcal{G}}^{\mathrm{best}}),\;(X_i,Y_i)\in\mathcal D_{\text{cal}}^{\text{final}}$, and associated JCS quantiles $\widehat q_\alpha^j,$ $j=1,\ldots,m$. \State \Return $\mathcal C_\alpha^\text{FMCP}(x;\widehat{\mathcal G}^{\mathrm{best}})=\bigtimes_{j=1}^m\{y^{\hat{G}_j^{\mathrm{best}}}:s^j(x,y^{\hat {G}^{\mathrm{best}}_j};\widehat{\mathcal{G}}^{\mathrm{best}})\le \widehat q_\alpha^j\}$. \end{algorithmic} \end{algorithm}

The following proposition ensures the finite-sample coverage  of  Algorithm \ref{alg:volume_minimizing_FMCP}, which is a direct consequence of the fact that the learned output-partition $\widehat{\mathcal G}^{\mathrm{best}}
$  in step 11 is independent of $\mathcal D_{\text{cal}}^{\text{final}}$, conditionally on the training set:

\begin{proposition}
\label{prop:Algo2_coverage}

    Assuming $\mathcal{D}_{\mathrm{cal}}\cup (X_{n+1},Y_{n+1})$ are exchangeable, the prediction set produced by Algorithm \ref{alg:volume_minimizing_FMCP} satisfies the finite-sample coverage guarantee \eqref{Split-CP_coverage}. 
\end{proposition}

\begin{figure}
    \centering
    \includegraphics[width=1\linewidth]{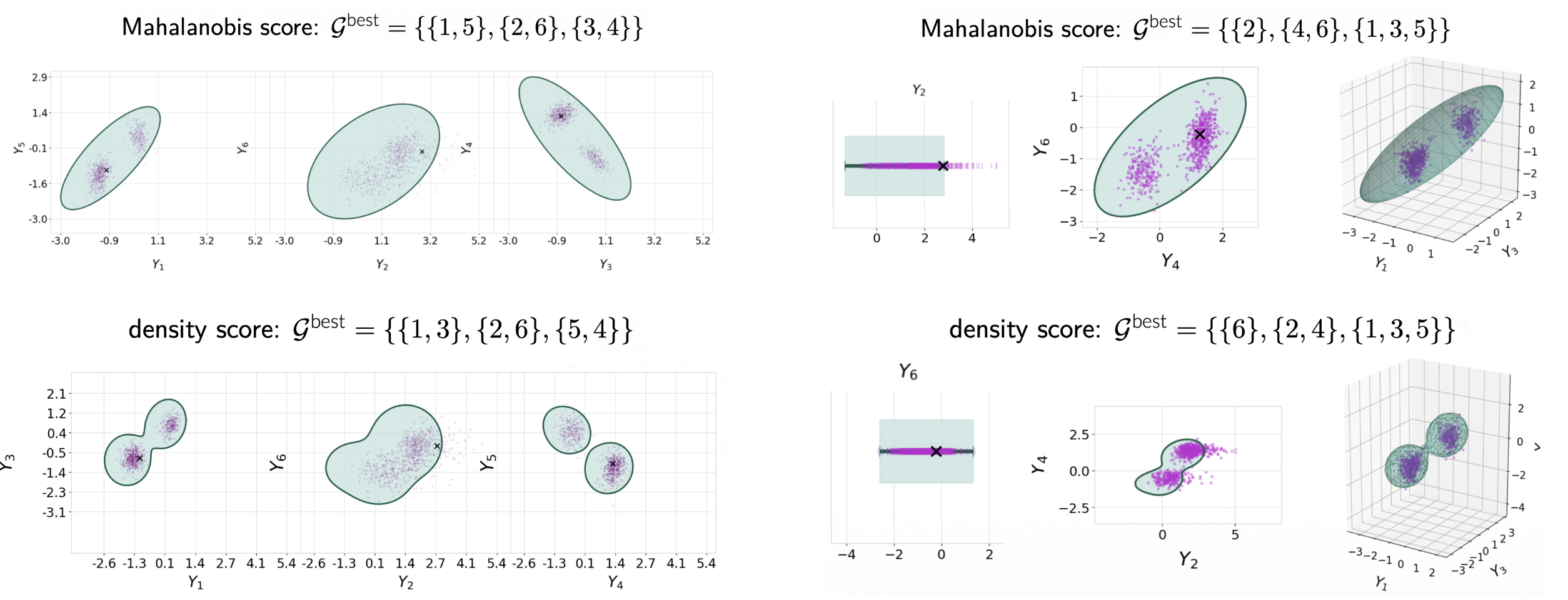}

\caption{Illustration of the empirical average volume-minimizing
partitions for a simulated dataset with $d=6$, considering
$\mathfrak J_6(2,2,2)$ and $\mathfrak J_6(1,2,3)$ with two
different nonconformity sub-scores. Each prediction set is
a Cartesian product of regions of dimension at most three,
whose geometries depend on the chosen sub-score.}

    \label{fig:alg2_illustration}
\end{figure}

Figure \ref{fig:alg2_illustration} provides some plots of the sub-prediction sets with the volume minimizing partition considered in Algorithm \ref{alg:volume_minimizing_FMCP}, for two nonconformity sub-scores (Mahalanobis and $-\log$ density) and for two output-partition space classes.

\section{Heteroscedastic Simulated Data Experiments}

\label{sec:simu_experiments}

We empirically study our proposed Algorithm \ref{alg:MI_FCMP} in a controlled  heteroscedastic Gaussian regression setting\footnote{The code implementing both algorithms for our experiments is available at \url{https://github.com/Nabil-Ala/Factorized-Multivariate-CP}.}, a specific case of the setup we consider in Section \ref{sec:gaussian}.

\paragraph{Data-generating process (DGP).} We consider a heteroscedastic Gaussian model with covariates
\(X=(X^1,X^2,X^3)\in\mathbb{R}^3\) and response
\(Y=(Y^1,\ldots,Y^4)\in\mathbb{R}^4\). Thus $d=4$ and $\mathfrak{J}_4(2,2)$ is composed of three output-partitions: $\mathcal P_1=\{\{1,2\},\{3,4\}\},\;
\mathcal P_2=\{\{1,3\},\{2,4\}\},\;$ and $
\mathcal P_3=\{\{1,4\},\{2,3\}\}$. The covariates are generated as $X^1\sim \mathcal N(0,1),
X^2\sim \mathrm{Unif}(-1,1),
$ $X^3\sim \mathcal N(0,1),$
independently. Conditional on \(X=x\), we generate
\[
Y\mid X=x \sim \mathcal N(\mu(x),\Sigma(x)),
\]
where $\mu(x)=\gamma + Bx,$ for $\gamma\in \mathbb{R}^4$, $B\in\mathbb{R}^{4\times 3}$, whose values are provided in Appendix \ref{app:experiments}.
For the covariance matrix, we generate three random correlation matrices
using \texttt{make\_spd\_matrix} from sklearn, and choose \(R_1,R_2,R_3\)  such that each $R_i$ has its  TMI across its pairs maximized by $\mathcal{P}_i$, for $i=1,2,3.$ 
We then build the conditional correlation matrix as follows:
\[
R(x)=\sum_{k=1}^3 w_k(x)R_k,
\]
where the weights are defined by a softmax model.
Finally, we set
\[
\Sigma(x)=D R(x)D, \qquad 
D=\mathrm{diag}(0.6,0.2,0.3,0.9).
\]
The details of the DGP are provided in Appendix \ref{app:experiments}.

\begin{figure}[h]
\centering
\begin{minipage}{0.42\linewidth}
    \vspace{0pt}
    \centering
{\small
\setlength{\tabcolsep}{3pt}
\renewcommand{\arraystretch}{1.4}
\resizebox{\linewidth}{!}{%
\begin{tabular}{c cc cc}
\toprule
& \multicolumn{2}{c}{\textbf{Alg.~1}}
& \multicolumn{2}{c}{\textbf{Alg.~1 (random)}} \\
\cmidrule(lr){2-3}\cmidrule(lr){4-5}
$\Sigma$ & Coverage & Volume & Coverage & Volume \\
\midrule
$\Sigma_1$ & $0.91 \pm 0.01$ & $\mathbf{6.66 \pm 0.20}$ & $0.91 \pm 0.01$ & $8.16 \pm 0.97$ \\
$\Sigma_2$ & $0.91 \pm 0.01$ & $\mathbf{7.21 \pm 0.21}$ & $0.91 \pm 0.01$ & $8.75 \pm 1.00$ \\
$\Sigma_3$ & $0.91 \pm 0.01$ & $\mathbf{8.88 \pm 0.26}$ & $0.91 \pm 0.01$ & $9.40 \pm 0.35$ \\
$\Sigma_4$ & $0.91 \pm 0.01$ & $\mathbf{7.65 \pm 0.23}$ & $0.91 \pm 0.01$ & $8.40 \pm 0.59$ \\
$\Sigma_5$ & $0.91 \pm 0.01$ & $\mathbf{7.47 \pm 0.20}$ & $0.91 \pm 0.01$ & $8.54 \pm 0.35$ \\
$\Sigma_6$ & $0.91 \pm 0.01$ & $\mathbf{7.62 \pm 0.21}$ & $0.91 \pm 0.01$ & $8.10 \pm 0.28$ \\
\bottomrule
\end{tabular}
}
}
    \captionsetup{font=small}
    \captionof{table}{Mean empirical coverage and   volume over
        100 random seeds.}
    \label{tab:heteroscedastic_main_metrics}
\end{minipage}
\hfill
\begin{minipage}{0.55\linewidth}
    \vspace{0pt}
    \centering
    \includegraphics[width=\linewidth]{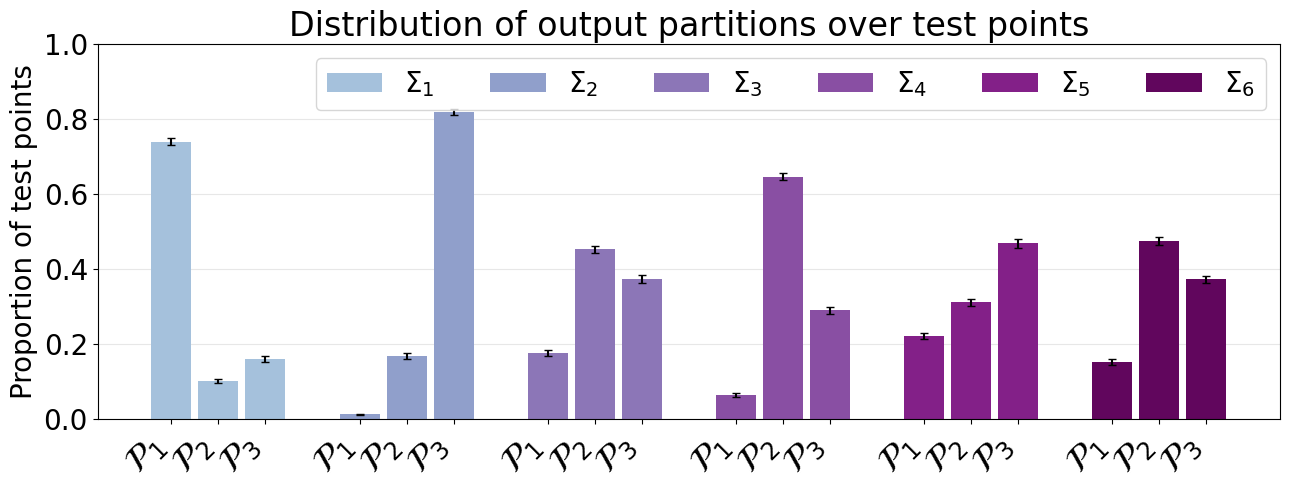}
    \captionsetup{font=small}
\caption{Distribution of test points across their volume-minimizing  partitions over 100 random seeds. For some DGPs (e.g., $\Sigma_1,\Sigma_2$), the partition is nearly constant, whereas for others, test points are more evenly distributed across partitions.}

    \label{fig:heteroscedastic_partition_distribution}
\end{minipage}
\end{figure}

For each generated dataset, we use \(N=7000\) observations, and split the data into two disjoint subsets,  \(70\%\)  for calibration and \(30\%\) for testing. We fix the miscoverage level $\alpha=10\%$.  

\paragraph{Results with oracle scores.} We run our FMCP method from Algorithm~\ref{alg:MI_FCMP} using the oracle values of \(\mu(x)\) and \(\Sigma(x)\), known from the DGP, so both the Mahalanobis scores and the TMI are oracle.  We repeat the experiment over \(100\) random seeds and over \(6\)
independently generated collections of correlation matrices
\((R_1,R_2,R_3)\) yielding six covariance  functions $\Sigma_1,\dots,\Sigma_6$. We report the results in Table \ref{tab:heteroscedastic_main_metrics}. The empirical coverage is slightly above $90\%$, confirming the finite-sample coverage guarantee of Proposition \ref{prop:Algo1_coverage} even when the output-partition is test-dependent. Additionally, we include a baseline that runs Algorithm~1 using a randomly selected output-partition in the second block of Table \ref{tab:heteroscedastic_main_metrics}, which remains fixed across all test points. This baseline produces  sets with greater volume, highlighting the benefit of learning a volume-minimizing partition rather than relying on an arbitrary fixed partition. \\

\begin{table}
\small

\centering

\begin{tabular}{@{}c|ccc@{}}
\hline
 & &Output-partition&  \\
\hline
DGP & $\mathcal P_1$ & $\mathcal P_2$ & $\mathcal P_3$ \\
\hline
$\Sigma_1$ & $3.5\pm2.7$   & $7.1\pm5.9$ & $6.7\pm4.8$ \\
$\Sigma_2$ & $21.5\pm19.5$ & $6.3\pm5.1$ & $3.5\pm2.6$ \\
$\Sigma_3$ & $6.5\pm5.2$   & $3.8\pm3.2$ & $4.2\pm3.3$ \\
$\Sigma_4$ & $8.5\pm7.2$   & $3.6\pm2.9$ & $5.3\pm4.1$ \\
$\Sigma_5$ & $5.8\pm4.5$   & $4.7\pm3.6$ & $3.5\pm2.9$ \\
$\Sigma_6$ & $6.8\pm6.0$   & $4.1\pm3.3$ & $4.4\pm3.2$ \\
\hline
\end{tabular}%
\captionsetup{font=small,skip=3pt}
\caption{ Conditional balance of each output-partition (mean $\pm$ SD, in units of $10^{-3}$), for all DGPs. The balance metric is close to zero for all cases, consistent with Algorithm 1's guarantee.}
\label{tab:heteroscedastic_balance}
\end{table}

We also compute the conditional balance metric
(Definition~\ref{def:cond_balance}) by grouping test points
according to their selected output-partition.
Table~\ref{tab:heteroscedastic_balance} reports results over
100 random seeds. The small balance values are consistent
with the conditional balance guarantee of
Proposition~\ref{prop:Algo1_coverage}. We also visualize the FMCP prediction set for all output-partitions at one representative test point in Figure~\ref{fig:heteros_sub_pred_plots}. These plots illustrate the efficiency gains obtained by selecting an appropriate pairwise output-partition. \\

Figure~\ref{fig:heteroscedastic_partition_distribution} illustrates how the distribution of TMI-maximizing output-partitions across test points depends on the conditional covariance structure. For $\Sigma_1$ and $\Sigma_2$, a single partition is selected for the vast majority of test points, whereas other covariance scenarios yield a more balanced distribution across candidate partitions. This illustrates our discussion in Section \ref{subsec:discussion X->G(X)}, emphasizing the fact that the map $x\to \mathcal{P}^\star(x)$ depends on the conditional dependence structure of the data.

\paragraph{Coverage with estimated parameters.}
We now examine the coverage of Algorithm~1 when the conditional mean
and covariance are estimated from training data. We use OLS to estimate
$\mu$ and $k$-nearest-neighbor regression to estimate $\Sigma$,
as detailed in Appendix~\ref{app:experiments}.
Although the resulting sub-scores need not be exchangeable,
Theorem~\ref{thm:coverage_gap_hat_mu_sigma} bounds the coverage gap
in terms of the estimation errors.

To illustrate this result, we train the same model using ten different training sample sizes, ranging from $50$ to $30{,}000$
observations, to investigate how estimation accuracy affects
the empirical coverage of Algorithm \ref{alg:MI_FCMP}.

\begin{figure}
    \centering
    \includegraphics[width=0.65\linewidth]{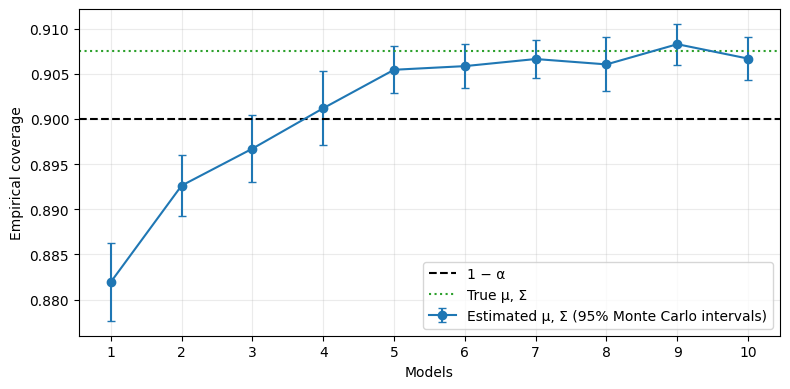}
    \caption{Empirical coverage of Algorithm~1 using estimated
    Mahalanobis scores for increasing training sample sizes,
    compared with oracle coverage. More accurate estimation of the conditional mean and
covariance leads to empirical coverage approaching oracle
coverage. }
    \label{fig:cov_gap_models}
\end{figure}

Figure~\ref{fig:cov_gap_models} shows that empirical coverage
approaches oracle coverage as the training sample size increases,
consistent with the estimation-error bound of
Theorem~\ref{thm:coverage_gap_hat_mu_sigma}.

\section{Real-world Experiments}

We  evaluate the performance of our distribution-free Algorithm \ref{alg:volume_minimizing_FMCP} by considering several real-world datasets of the literature \citep{Dheur2025-unified}, see Appendix \ref{app:experiments}. Each dataset is normalized and split into 50\% for training, 35\% for calibration, and 15\% for the test set.

\paragraph{Baselines.} We consider several baselines of the literature. \begin{itemize}
    \item \textbf{Hyperrectangular methods:} Max-Rank \citep{2025maxrank} (\textbf{MR})  and \citet{hyperectangle_CP} method (\textbf{CHR}) with absolute residuals scores, and \textbf{M-CP} \citep{MCP_zhou2024conformalized}.
    \item \textbf{Flexible methods:} \textbf{DR-CP} method \citep{Dheur2025-unified,sadinle2019least} which is a density-based method using  $-\log \hat p(y|x)$ as a nonconformity score, and has shown experimentally to achieve small volume prediction sets, as well as \textbf{MAHA} which uses the multivariate Mahalanobis score, and finally \textbf{PCP} methods of \citep{wang2022probabilistic}.  

\item \textbf{Our methods:} We run our FMCP method of Algorithm \ref{alg:volume_minimizing_FMCP} using Mahalanobis sub-scores, with all the JCSs, which we refer to as \textbf{B-FMCP}, \textbf{M-FMCP}, and \textbf{MR-FMCP} corresponding to Bonferroni, Max-Aggregation and Max-Rank JCSs, respectively. For some datasets, we illustrate the flexibility of our methods by choosing different candidate partition spaces. For example, for the Air dataset, composed of six-dimensional output, we consider both $\mathfrak J_6(2,2,2)$ and $\mathfrak J_6(1,2,3)$ search spaces.  
\end{itemize}

\paragraph{Model.} Since the proposed methods and the competing baselines rely on scores of different nature, we use a common conditional density estimator for all methods to ensure a fair comparison. Specifically, we use a Distributional Random Forest \citep{cevid2022distributional} and use its estimated weights to estimate the conditional density as a Gaussian mixture, as done by \citet{Dheur2025-unified}. More details about the experimental setup are provided in Appendix \ref{app:experiments}.

\paragraph*{Coverage and balance.}
 Because all methods achieve empirical coverage close to the nominal level, including our FMCP variants, we report it in Table~\ref{tab:_app_realworld-coverage-all} of Appendix \ref{app:experiments}. 
 Figure~\ref{fig:balance_plot} reports empirical balance. We observe that methods calibrated using Max-Rank or Bonferroni JCS exhibit small balance values, consistent with our theoretical analysis (Proposition~\ref{prop:maxrank_assymptoticbalance}), whereas those using Max-Aggregation (M-FMCP, CHR, and M-CP) exhibit larger values of balance.  

 \begin{figure}
    \centering
    \includegraphics[width=0.8\linewidth]{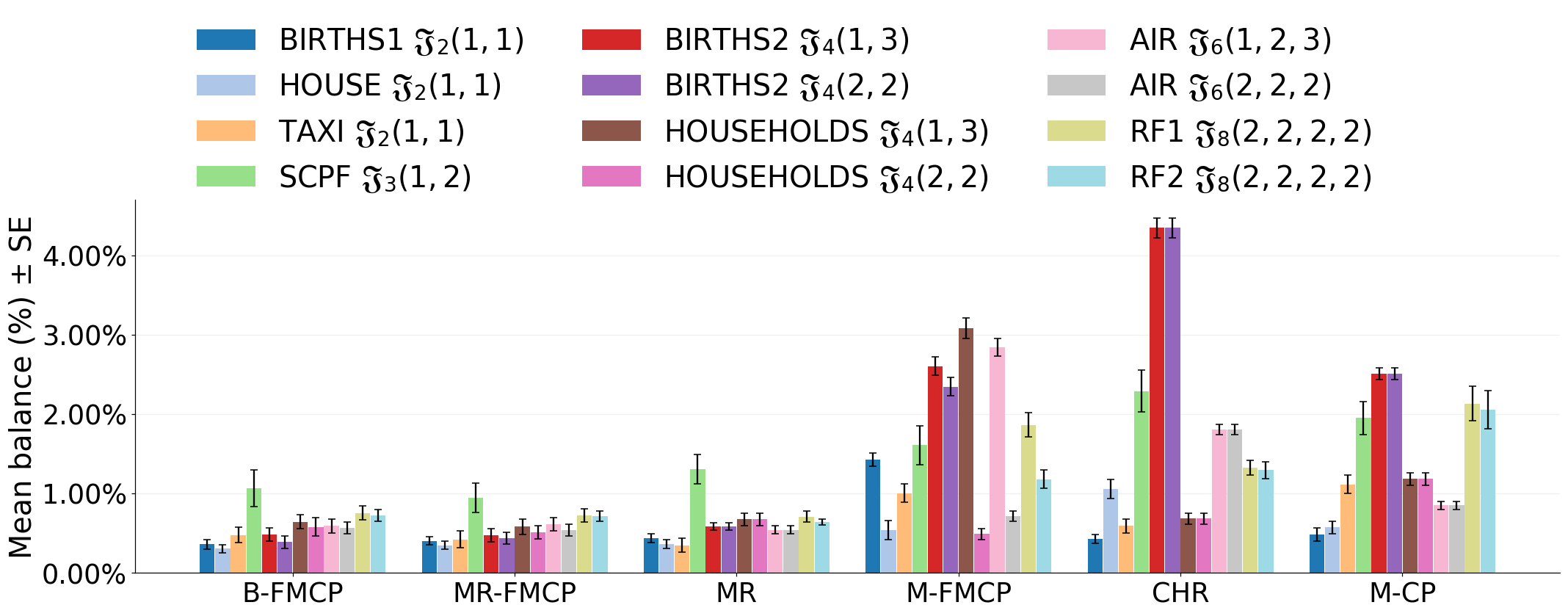}
    \caption{Mean empirical balance across  datasets for the hyperrectangular and FMCP methods, grouped by JCS. Methods based on Max-Rank and Bonferroni exhibit consistently smaller balance values than those based on Max-Aggregation, indicating more even allocation of miscoverage across output groups.
}
    \label{fig:balance_plot}
\end{figure}

\begin{figure}
    \centering
    \includegraphics[width=1\linewidth]{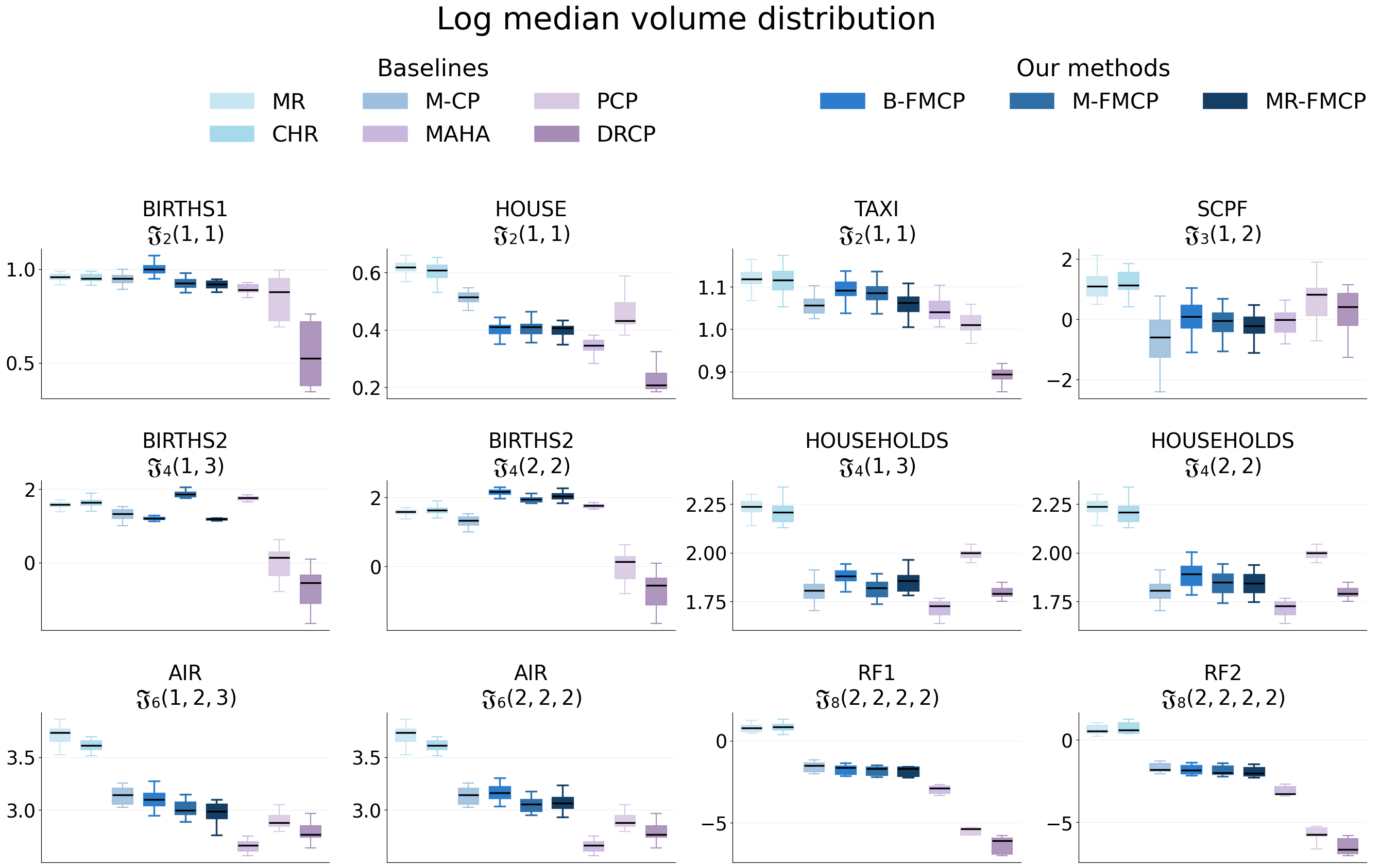}
    \caption{Distribution of log median prediction-set volume over 20 random seeds across datasets of increasing output dimension. Flexible methods generally produce the smallest (but least interpretable) prediction sets, FMCP methods occupy an intermediate range, and hyperrectangular methods tend to produce larger sets; these differences become more pronounced as the output dimension increases.
}
    \label{fig:log_vol_distributino}
\end{figure}

\paragraph{Efficiency.}
Figure~\ref{fig:log_vol_distributino} displays the distribution of log-median prediction-set volume across runs for each method and dataset. Overall, we  observe the expected trade-off between efficiency and interpretability: more flexible methods tend to produce smaller prediction sets, while FMCP methods generally occupy an intermediate position between flexible and hyperrectangular approaches. These results are also consistent with those of \citet{alami2026generalized}. The separation among these three classes appears more pronounced for higher-dimensional outputs. For example, log-median volumes range approximately from $0.8$ to $1.2$ for Taxi ($d=2$), compared with $-7$ to $1$ for RF1 ($d=8$). These within-dataset differences illustrate the substantial volume reductions attainable with flexible methods especially in higher dimensions, but at the cost of less interpretable prediction sets. Among the FMCP variants, M-FMCP and MR-FMCP generally yield smaller volumes than B-FMCP, which is also expected.

\begin{figure}[h]
    \centering
    \includegraphics[width=1\linewidth]{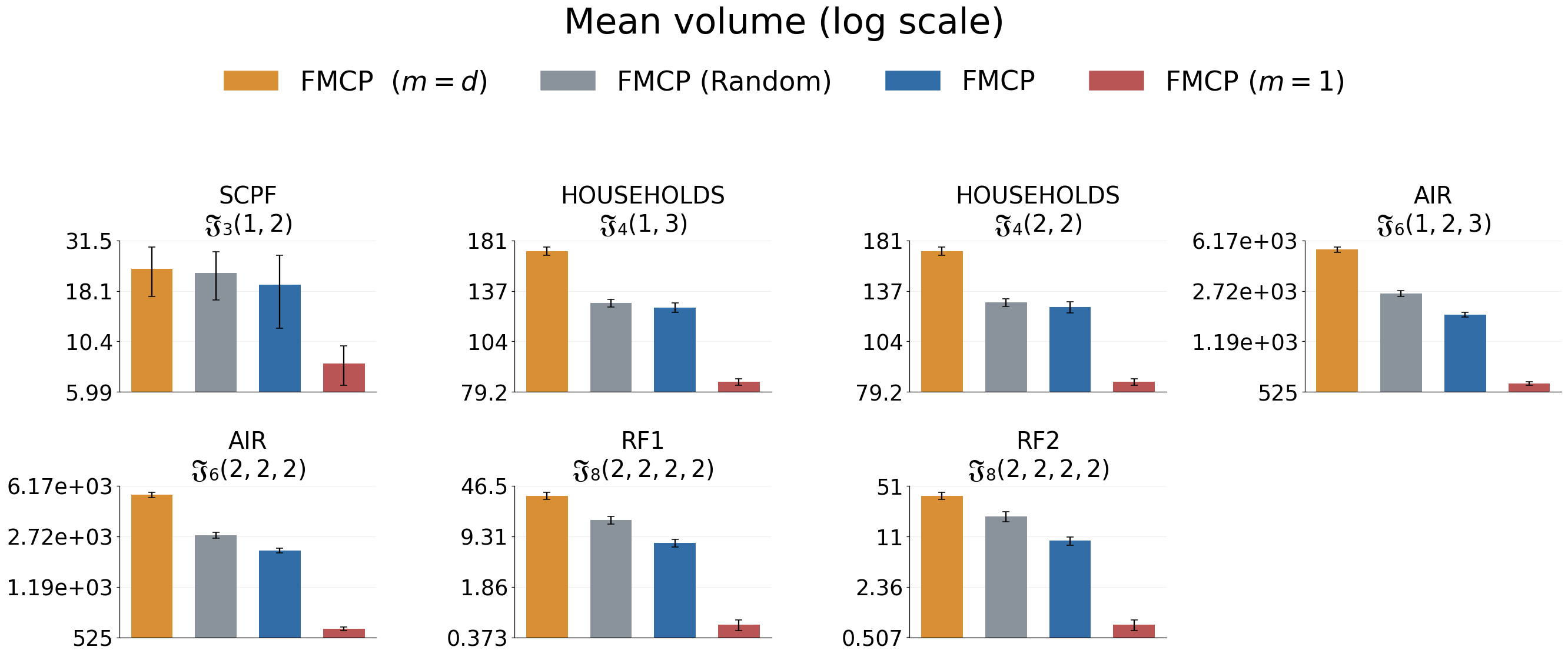}
    \caption{Prediction set volume comparison of FMCP methods for different $m\in[d]$. Learning the output-partition reduces prediction-set
volume relative to random partition selection within the same
candidate family. 
Higher-dimensional groups generally yield smaller prediction
sets, whereas finer partitions increase volume but offer more interpretable
low-dimensional components.}
    \label{fig:FMCP(m=1 to m=d)}
\end{figure}

\paragraph{FMCP Efficiency \& Interpretability.} Figure~\ref{fig:FMCP(m=1 to m=d)} compares FMCP with Mahalanobis sub-scores under two fixed output-partitions:
$\{\{1\},\ldots,\{d\}\}$ and
$\{\{1,\ldots,d\}\}$.
These yield a hyperrectangular prediction set ($m=d$) and an ellipsoidal prediction set ($m=1$), respectively. We also include a random-partition baseline, which draws a random output-partition from the same candidate family $(\mathfrak J_d(d_1,\dots,d_m))$ and holds it fixed across test inputs. All variants use Bonferroni JCS. 
Again, the results  illustrate an efficiency--interpretability trade-off: partitions with fewer, higher-dimensional groups produce smaller prediction volumes, whereas finer partitions yield component regions that are easier to interpret. From an interpretability perspective, FMCP preserves an explicit Cartesian product representation whose low-dimensional factors can be inspected and visualized separately. Unlike hyperrectangular methods, these factors can capture dependencies between outputs belonging to the same group, while avoiding the complexity of interpreting a single high-dimensional prediction region.  

For the configurations shown in Figure 11, the learned partition consistently achieves lower mean prediction-set volume than random partition selection within the same candidate family. For example, on RF1, FMCP reduces the mean volume by approximately $52\%$ relative to random partition selection. This  comparison further supports the practical value of learning the output-partition which minimizes the average prediction set volume using the proposed leave-one-out criterion.

\paragraph{Runtime.}

\begin{figure}
    \centering
    \includegraphics[width=0.75\linewidth]{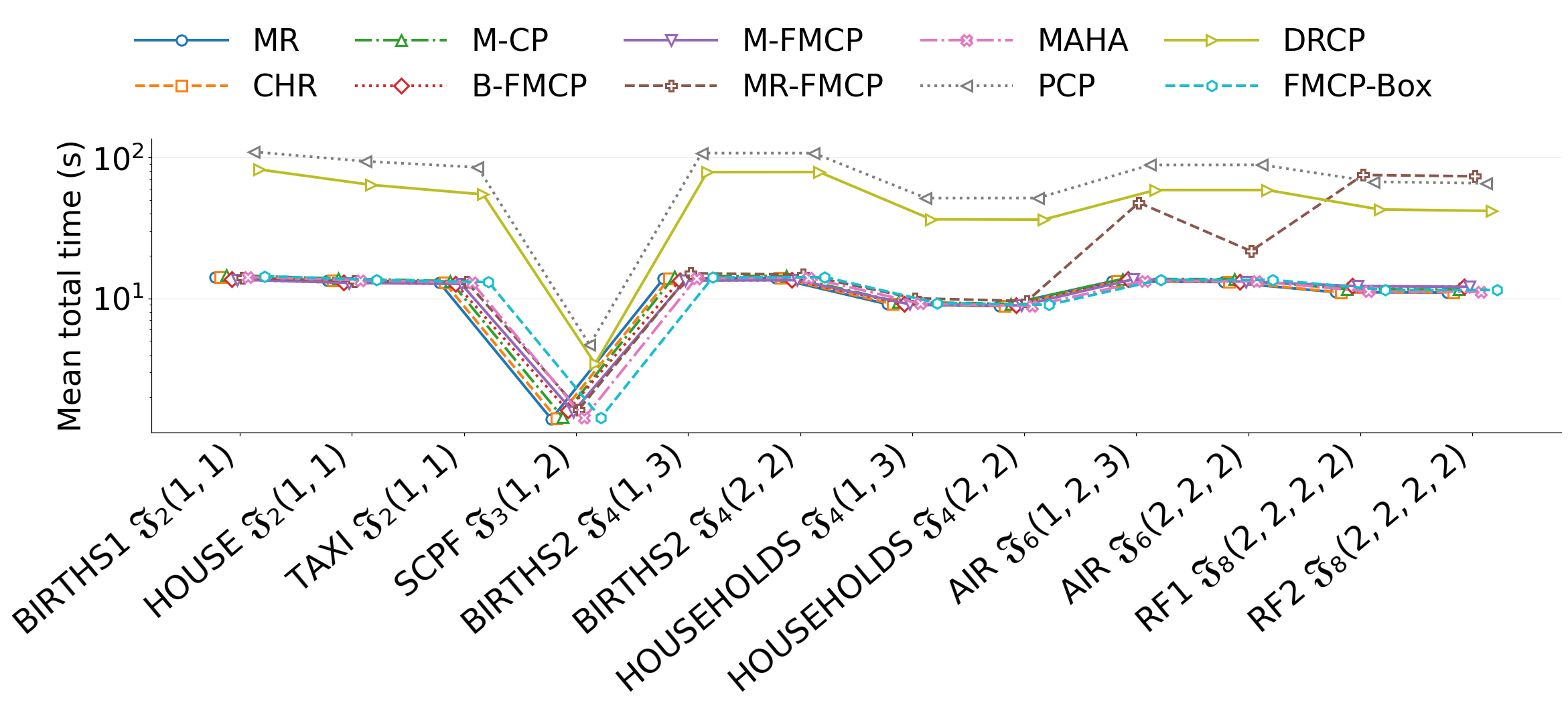}
    \caption{Runtime comparison of all methods across the datasets}
    \label{fig:runtime}
\end{figure}

Finally, we also report the runtime of all methods across the datasets in Figure \ref{fig:runtime}. We observe that all methods have similar mean total runtime except for the flexible methods DR-CP and PCP, which require Monte Carlo sampling to estimate the volume of their prediction sets. The results also suggest that learning the partition does not introduce substantial additional runtime for B-FMCP and M-FMCP in the experiments considered. The higher runtime of Max-Rank FMCP arises primarily from
Leave-one-out partition selection: our implementation recomputes ranks
for each omitted observation, whereas Bonferroni and
Max-Aggregation reuse sorted scores.

\paragraph{Takeaway.}
Overall, our simulated and real-world experiments highlight the importance of output-partition selection for interpretable multivariate conformal prediction. In the Gaussian setting, selecting the partition that maximizes conditional mutual information can substantially reduce prediction-set volume, while preserving finite-sample coverage when using oracle Mahalanobis scores. Our simulations further illustrate how the optimal partition depends on the conditional dependence structure: it may remain nearly constant across test inputs or vary considerably. In the distribution-free setting, our real-world experiments demonstrate that learning the average volume-minimizing output-partition can significantly improve efficiency, while retaining standard finite-sample coverage.

More generally, our results illustrate the efficiency--interpretability trade-off underlying FMCP. By constructing prediction sets as Cartesian products of lower-dimensional regions, FMCP can capture within-group dependencies while preserving a representation whose individual components can be visualized and interpreted directly. Although more flexible  methods (which are not interpretable) often achieve smaller volumes, FMCP generally improves upon hyperrectangular baselines while maintaining a simpler geometric structure. Finally, our experiments highlight the role of the joint calibration strategy, which affects not only prediction-set volume but also the balance of miscoverage across output groups.

\section{Conclusion}

We introduced FMCP, a framework for multivariate conformal prediction
based on Cartesian products of lower-dimensional regions. Our theoretical
and empirical findings illustrate how FMCP allows efficiency,
interpretability, and groupwise balance to be considered jointly.
The core novelty of our work lies in treating the output-partition
not merely as a means of constructing interpretable prediction sets,
but as a statistical object of study. Our framework also unifies
existing multivariate CP methods through different choices of the
number of groups $m$ and the nonconformity sub-scores.
Overall, we believe FMCP represents a step toward interpretable
uncertainty quantification in multivariate prediction problems.

Future work could explore alternative implementations of FMCP tailored to specific applications, including higher-dimensional settings such as image and weather forecasting problems. A unified theoretical study of joint calibration strategies, particularly their relative efficiency and balance properties, would also be of interest. Finally, an interesting direction would be to extend our volume-minimization results and their connection to conditional mutual information beyond the elliptical setting, potentially through nonparametric conditional distribution estimation or generative models, while retaining distribution-free coverage guarantees.

\acks{ The authors gratefully acknowledge Professor Johanna Ziegel for her valuable contributions throughout this research, including her insightful ideas, constructive suggestions, and thoughtful discussions, which helped shape and improve the manuscript. R.I. was supported by the Brazilian National Council for Scientific and Technological Development
(CNPq) [grant numbers 305065/2023-8 and 403458/2025-0] and the S\~{a}o Paulo Research Foundation
(FAPESP) [grant number 2025/24620-5].} 

\paragraph{Declaration of AI use.} The authors used generative AI tools to assist with
checking mathematical arguments, proofreading the manuscript,
and developing code and figures. The research questions
and proposed methods were developed by the authors,
who take full responsibility for the content of the paper,
including all results, proofs, and references.

\appendix
\section{FMCP properties}
\subsection{Joint Calibration Strategies}
All the joint calibration strategies rely fundamentally on the exchangeability of the calibration sub-scores and the test sub-score, together with the standard split conformal prediction guarantee of Theorem~\ref{theorem:split-CPgaurantee}.

Indeed, fix a data-independent output-partition $\mathcal G=\{G_1,\dots,G_m\}$. For each $j\in[m]$, conditionally on the training data used to construct $\hat h_j$, the calibration sub-scores which we denote by $s_i^j:=s^j(X_i,Y_i^{G_j};\hat h_j;\mathcal G), i=1,\dots,n,
$ are exchangeable with the test sub-score $
s_{n+1}^j:=s^j(X_{n+1},Y_{n+1}^{G_j};\hat h_j;\mathcal G).
$

Therefore, the validity of the different joint calibration strategies follows as a direct consequence of split conformal prediction.

\begin{itemize}
\item \textbf{Bonferroni:}
For each group $G_j$, the threshold is defined as $
\hat q_\alpha^j
:=
\operatorname{Quantile}_{1-\alpha/m}
\left(\{s_i^j\}_{i=1}^n\right).
$
By exchangeability and Theorem~\ref{theorem:split-CPgaurantee}, each sub-prediction set
$$
\mathcal C_\alpha^j(x)
:=
\left\{
y^{G_j}\in\mathbb R^{|G_j|}
:
s^j(x,y^{G_j};\hat h_j;\mathcal G)
\leq
\hat q_\alpha^j
\right\}
$$ satisfies the finite-sample marginal coverage guarantee $
\mathbb P
\left(
Y_{n+1}^{G_j}\notin
\mathcal C_\alpha^j(X_{n+1})
\right)
\leq
\frac{\alpha}{m}.
$

Since $
\mathcal C_\alpha^{\mathrm{B\text{-}FMCP}}(x;\mathcal G)
=
\bigtimes_{j=1}^m
\mathcal C_\alpha^j(x),
$ we have

$$
\begin{aligned}
\mathbb P
\left(
Y_{n+1}\notin
\mathcal C_\alpha^{\mathrm{B\text{-}FMCP}}(X_{n+1};\mathcal G)
\right)
&=
\mathbb P
\left(
\exists j\in[m]:
Y_{n+1}^{G_j}\notin
\mathcal C_\alpha^j(X_{n+1})
\right) \\
&\leq
\sum_{j=1}^m
\mathbb P
\left(
Y_{n+1}^{G_j}\notin
\mathcal C_\alpha^j(X_{n+1})
\right) \\
&\leq
\sum_{j=1}^m
\frac{\alpha}{m}
=
\alpha,
\end{aligned}
$$

where the first inequality follows from the union bound. Hence

$$
\mathbb P
\left(
Y_{n+1}\in
\mathcal C_\alpha^{\mathrm{B\text{-}FMCP}}(X_{n+1};\mathcal G)
\right)
\geq
1-\alpha.
$$

\item \textbf{Max-Aggregation.}
The Max-Aggregation strategy is also a direct consequence of Theorem~\ref{theorem:split-CPgaurantee}. Indeed, it amounts to applying split conformal prediction to the aggregated nonconformity scores $
S_i^{\max}
:=
\max_{j\in[m]} s_i^j,
\qquad i=1,\dots,n.
$ The corresponding test score is
$
S_{n+1}^{\max}
:=
\max_{j\in[m]} s^j(X_{n+1},Y_{n+1}^{G_j};\hat h_j;\mathcal{G}).$
Let
$$
\hat Q_\alpha
:=
\operatorname{Quantile}_{1-\alpha}
\left(
\{S_i^{\max}\}_{i=1}^n
\right).
$$

Then the Max-Aggregation FMCP set can be written as

$$
\begin{aligned}
\mathcal C_\alpha^{\mathrm{M\text{-}FMCP}}(x;\mathcal G)
&=
\left\{
y\in\mathbb R^d:
\max_{j\in[m]}
s^j(x,y^{G_j};\hat h_j;\mathcal G)
\leq
\hat Q_\alpha
\right\} \\
&=
\bigtimes_{j=1}^m
\left\{
y^{G_j}\in\mathbb R^{|G_j|}:
s^j(x,y^{G_j};\hat h_j;\mathcal G)
\leq
\hat Q_\alpha
\right\}.
\end{aligned}
$$

Hence, by Theorem~\ref{theorem:split-CPgaurantee}, we have the $1-\alpha$ finite-sample coverage guarantee.

\item \textbf{Max-Rank.}
The Max-Rank strategy follows the same principle, but instead of aggregating the raw sub-scores, it aggregates their ranks, by considering 
$$
R_i^{\max}
:=
\max_{j\in[m]}
\operatorname{Rank}(s_i^j),
\qquad i=1,\dots,n.
$$
and the coverage guarantee can be found in \citep{2025maxrank}.
Note that \citet{schlembach2026corrected} propose a correction 
of this JCS by adding $1$ to the rank threshold. Throughout, we use the corrected version and denote
$R_{\max}:=\mathrm{Quantile}_{1-\alpha}(\{R_i^{\max}\}_{i=1}^n)+1$.
\end{itemize}

For each of the three joint calibration strategies, the resulting FMCP prediction set satisfies the finite-sample joint coverage guarantee
$$
\mathbb P
\left(
Y_{n+1}\in
\mathcal C_\alpha^{\mathrm{FMCP}}(X_{n+1};\mathcal G)
\right)
\geq
1-\alpha,
$$
which also proves  Proposition \ref{prop:FCP_cov}.

\paragraph{Proposition \ref{prop:maxrank_assymptoticbalance}}
\label{App: proof of balance}
\begin{proof}
    
Denote the calibration sub-scores by
$s^j_1,\dots,s^j_n, j=1,\dots,m$ and the test sub-score by $s^j_{n+1}$. By exchangeability of the sub-scores, and continuity of the associated distributions, a standard univariate split-CP result \citep{vovk2005algorithmic} gives for the B-FMCP set:  
  \begin{equation}
      \alpha/m-\frac{1}{n+1}\le\mathbb P (Y_{n+1}^{G_j}\notin \mathcal{C}^j_\alpha(X_{n+1})) \le \alpha/m
  \end{equation}
  which implies asymptotic balance of B-FMCP.

 For MR-FMCP, the prediction set writes \begin{equation}
\mathcal{C}^{\text{MR-FMCP}}_\alpha(x;\mathcal{G})
:=
\bigtimes_{j=1}^m \left\{
y^{G_j}\in\mathbb{R}^{|G_j|} :
s^j(x,y^{G_j};\hat h_j;\mathcal{G}) \le s^j_{(R_{\max})}
\right\} ,
\end{equation}
where $s^j_{(k)}$ denotes the $k$-th order statistic of $s^j_1,\dots,s^j_n$. Note that the rank $R_{\max}$ is random and depends on the calibration set $\mathcal{D}_{\text{cal}}$. So conditioning on the calibration set yields:
$$\mathbb P(Y_{n+1}^{G_j}\in \mathcal{C}_\alpha^j(X_{n+1})| \mathcal{D}_{\text{cal}})=\mathbb P(s^j(X_{n+1},Y_{n+1}^{G_j};\hat h_j;\mathcal{G}) \le s^j_{(R_{\max})}|\mathcal{D}_{\text{cal}})=F^j(s^j_{(R_{\max})})$$
where $F^j$ denotes the CDF of the i.i.d. nonconformity sub-scores $s^j_1,\dots,s^j_n$. Thus, 
$$c_j:=\mathbb P(Y_{n+1}^{G_j}\in \mathcal{C}_\alpha^j(X_{n+1}))=\mathbb E [F^j(s^j_{(R_{\max})})].$$ 
We then show that all $\mathbb E [F^j(s^j_{(R_{\max})})], j=1,\dots,m$ converge to the same quantity. For each $i \in [n]$ and $j \in [m]$, define $U_i^j := F^j(s_i^j)$. Because $F^j$ is continuous, each $U_i^j$ is uniformly distributed on $[0,1]$. Furthermore, because any valid CDF $F^j$ is monotonically non-decreasing, applying it to an ordered sequence preserves the order. Therefore, $$F^j(s^j_{(R_{\max})}) = U^j_{(R_{\max})}.$$

Let $T_n^j(t) = \frac{1}{n} \sum_{i=1}^n \mathbb{I}(U_i^j \le t)$ define the empirical CDF of $\{U_i^j\}_{i=1}^n$. Then$$\left| U^j_{(r)} - \frac{r}{n} \right| =  \left| U^j_{(r)} - T_n^j(U^j_{(r)}) \right|\le \sup_{t \in [0,1]} \left| t - T_n^j(t) \right|$$ Hence it also holds for $R_{\max}$:$$\left| U^j_{(R_{\max})} - \frac{R_{\max}}{n} \right| \le \sup_{t \in [0,1]} \left| t - T_n^j(t) \right|$$
And thus by taking expectation 
$$\left|\mathbb E[ U^j_{(R_{\max})}] - \mathbb E\left[\frac{R_{\max}}{n}\right]  \right|\le \mathbb E\left[\left| U^j_{(R_{\max})} - \frac{R_{\max}}{n} \right|\right] \le \mathbb E\left[ \sup_{t \in [0,1]} \left| t - T_n^j(t) \right|\right].$$

Finally, by the Glivenko-Cantelli theorem, $\sup_{t \in [0,1]} \left| t - T_n^j(t) \right| \xrightarrow[]{a.s.} 0$. This quantity is also bounded between 0 and $1$ which implies, by dominated convergence, that $\mathbb E\left[\sup_{t \in [0,1]} \left| t - T_n^j(t) \right|\right] \xrightarrow[]{} 0$. Thus all the coverage levels $c_j- \mathbb E\left[\frac{R_{\max}}{n}\right] \to 0$ (equivalently, all miscoverage levels), which implies asymptotic balance for MR-FMCP. 
\end{proof}

\paragraph{Proposition \ref{prop:BFCP_joint_cond}}
\begin{proof}
    
This is straightforward from the union bound inequality of the Bonferroni JCS. \end{proof}

\paragraph{Proposition \ref{prop:bonf_hpd_minvol}}

\begin{proof}
Fix $x$ such that the assumptions hold, and denote by
$\mathcal C_{j,\beta}^{\rm HPD}(x)$ the oracle HPD region
with conditional coverage $1-\beta$. By the volume
optimality of highest-density regions, for any measurable
$A_j(x)$ satisfying
$\mathbb P(Y^{G_j}\in A_j(x)\mid X=x)\ge 1-\beta$,
\begin{equation}
\label{eq:hpd_group_opt}
\operatorname{Vol}(A_j(x))
\ge
\operatorname{Vol}(\mathcal C_{j,\beta}^{\rm HPD}(x)).
\end{equation}

For any $A(x)=\bigtimes_{j=1}^m A_j(x)\in\mathfrak A(x)$,
applying \eqref{eq:hpd_group_opt} at the prescribed
groupwise levels $\alpha_j$ yields
\[
\begin{aligned}
\operatorname{Vol}(A(x))
&=\prod_{j=1}^m\operatorname{Vol}(A_j(x))\\
&\ge
\prod_{j=1}^m
\operatorname{Vol}(\mathcal C_{j,\alpha_j}^{\rm HPD}(x))\\
&=\operatorname{Vol}
(\mathcal C_\alpha^{\star\rm B\text{-}FMCP}(x)).
\end{aligned}
\]
Since the HPD product belongs to $\mathfrak A(x)$,
it attains the minimum, which proves the first statement of the proposition.

For the second claim, we assume now that $Y^{G_1},\ldots,Y^{G_m}$ are
conditionally independent given $X=x$.
Define
\[
v_j(x,\beta)
:=
\operatorname{Vol}(\mathcal C_{j,\beta}^{\rm HPD}(x))
\]
and consider
\[
\boldsymbol\alpha^\star(x)\in
\arg\min_{\substack{\boldsymbol\beta\in[0,\alpha]^m\\
\prod_{j=1}^m(1-\beta_j)\ge 1-\alpha}}
\prod_{j=1}^m v_j(x,\beta_j).
\]
The feasible domain is compact and nonempty.
Under the no-plateau assumption, each $v_j(x,\cdot)$
is continuous on $(0,\alpha]$ and admits a
lower-semicontinuous extension at zero.
Hence the minimum is attained.

Now let $A(x)=\bigtimes_{j=1}^m A_j(x)\in\mathfrak B(x)$
be arbitrary, and define
\[
\beta_j
:=1-\mathbb P(Y^{G_j}\in A_j(x)\mid X=x).
\]
By conditional independence,
\[
\prod_{j=1}^m(1-\beta_j)
=\mathbb P(Y\in A(x)\mid X=x)
\ge 1-\alpha.
\]
Thus, $\boldsymbol\beta$ is feasible. Applying
\eqref{eq:hpd_group_opt} and the definition of
$\boldsymbol\alpha^\star(x)$ gives
\[
\begin{aligned}
\operatorname{Vol}(A(x))
&=\prod_{j=1}^m\operatorname{Vol}(A_j(x))\\
&\ge\prod_{j=1}^m v_j(x,\beta_j)\\
&\ge\prod_{j=1}^m v_j(x,\alpha_j^\star(x))\\
&=\operatorname{Vol}
(\mathcal C_\alpha^{\star\rm FMCP}(x)).
\end{aligned}
\]
Moreover, conditional independence ensures
\[
\begin{aligned}
\mathbb P\left(
Y\in\mathcal C_\alpha^{\star\rm FMCP}(x)
\mid X=x\right)=\prod_{j=1}^m(1-\alpha_j^\star(x))
\ge 1-\alpha.
\end{aligned}
\]
Therefore, $\mathcal C_\alpha^{\star\rm FMCP}(x)$
belongs to $\mathfrak B(x)$ and attains its
minimum volume.
\end{proof}

\subsection{Volume minimization}
\label{app:volum_minimization}
We will use the lemma below in the following proofs.
\begin{lemma}
\label{lem:conditional_ind_partition}
We assume the training, calibration sets and the test point to be i.i.d from the same joint distribution $(X,Y)$ and $Y|X=x$ follow Assumption \ref{ass:elliptical} with mean $\mu$ and covariance $\Sigma$ and generator $g$.  Let $\mathcal{P}(\mathcal{D}_{train},X_{n+1})$ be a data-dependent measurable pairwise output-partition. Denote its j-th pair $P_j = P_j(D_{\mathrm{train}},X_{n+1}).$
Then the pairwise Mahalanobis sub-scores computed with the oracle $\mu,\Sigma$
\[
\left\{
s(X_i,Y_i^{P_j},\mathcal P(\mathcal D_{\mathrm{train}},X_{n+1}))
\right\}_{i=1}^{n+1}
\]
are exchangeable.
\end{lemma}

\begin{proof}
Let $\mathcal F
:=
\sigma(D_{\mathrm{train}},X_1,\dots,X_{n+1}).
$ Since $(X_i,Y_i),i=1,\dots,n+1,$ are i.i.d, and \(D_{\mathrm{train}}\) is independent of all \(\{(X_i,Y_i)\}_{i=1}^{n+1}\), then
$$
Y_1,\dots,Y_{n+1}
\quad\text{are conditionally independent given }\mathcal F,
$$
Let us prove this formally.
Since $(X_1,Y_1),\ldots,(X_{n+1},Y_{n+1})
$ are independent, for any bounded measurable functions
\(f_1,\ldots,f_{n+1}\) and \(g_1,\ldots,g_{n+1}\), we have
\begin{align*}
\mathbb E\left[
\prod_{i=1}^{n+1} f_i(X_i)g_i(Y_i)
\right] =
\prod_{i=1}^{n+1}
\mathbb E\left[f_i(X_i)g_i(Y_i)\right]
=\prod_{i=1}^{n+1}
\mathbb E\left[f_i(X_i)[\mathbb E[g_i(Y_i)\mid X_i]\right].\end{align*}

For each \(i\), define $h_i(X_i)
:=
\mathbb E[g_i(Y_i)\mid X_i].
$
Therefore
\begin{align*}
\mathbb E\left[
\prod_{i=1}^{n+1} f_i(X_i)g_i(Y_i)
\right]
&=
\prod_{i=1}^{n+1}
\mathbb E\left[f_i(X_i)h_i(X_i)\right].
\end{align*}

Moreover, since independence of the pairs implies that
\(X_1,\ldots,X_{n+1}\) are independent,
\begin{align*}
\mathbb E\left[
\prod_{i=1}^{n+1} f_i(X_i)g_i(Y_i)
\right]=\prod_{i=1}^{n+1}
\mathbb E\left[f_i(X_i)h_i(X_i)\right]
&=
\mathbb E\left[
\prod_{i=1}^{n+1}
f_i(X_i)h_i(X_i)
\right].
\end{align*}

Since this holds for all bounded measurable
\(f_1,\ldots,f_{n+1}\), the defining property of conditional
expectation yields
$$
\mathbb E\left[
\prod_{i=1}^{n+1}g_i(Y_i)
\;\middle|\;
\mathcal \sigma(X_1,\dots,X_{n+1})
\right]
=
\prod_{i=1}^{n+1}h_i(X_i)
=
\prod_{i=1}^{n+1}
\mathbb E[g_i(Y_i)\mid X_i].
$$

Furthermore,
$$
\mathbb E[g_i(Y_i)\mid X_i]=\mathbb E[g_i(Y_i)\mid \mathcal{F}], \quad \text{and} \quad \mathbb E\left[
\prod_{i=1}^{n+1}g_i(Y_i)
\;\middle|\;
\mathcal \sigma(X_1,\dots,X_{n+1})
\right]=\mathbb E\left[
\prod_{i=1}^{n+1}g_i(Y_i)
\;\middle|\;
\mathcal{F}
\right]
$$
because \(X_i\) is independent of
\((X_k)_{k\neq i}\) and the training set is independent of the calibration set. Consequently,
$$
\mathbb E\left[
\prod_{i=1}^{n+1}g_i(Y_i)
\;\middle|\;
\mathcal F
\right]
=
\prod_{i=1}^{n+1}
\mathbb E[g_i(Y_i)\mid\mathcal F].
$$
Thus $
Y_1,\ldots,Y_{n+1}
\text{ are conditionally independent given }
\mathcal{F}.$

Now we have that
$
Y_i^{P_j}\mid\mathcal F
\sim
EC_2\bigl(\mu_{P_j}(X_i),\Sigma_{P_j}(X_i);g_2\bigr),
$ where $P_j=P_j(D_{\mathrm{train}},X_{n+1})$, so each pair of outputs conditionally on $\mathcal{F}$ are whitened, and the corresponding squared Mahalanobis scores satisfy
$$
S_i^j\mid\mathcal F\sim H_{g_2,2},
$$
independently across \(i\). Thus
$$
(S_1^j,\dots,S_{n+1}^j)\mid\mathcal F
\sim
(H_{g_2,2})^{\otimes n+1}, 
$$
where $H_{g_2,2}$ is the common radial distribution.
Crucially, this conditional joint law does not depend on the realized value of \(\mathcal F\). Therefore, for any Borel sets \(B_1,\dots,B_{n+1}\),
$$
\begin{aligned}
&\mathbb P(S_1^j\in B_1,\dots,S_{n+1}^j\in B_{n+1})
\\
&\qquad=
\mathbb E\!\left[
\mathbb P(S_1^j\in B_1,\dots,S_{n+1}^j\in B_{n+1}\mid\mathcal F)
\right]
\\
&\qquad=
\mathbb E\!\left[
\prod_{i=1}^{n+1} H_{g_2,2}(B_i)
\right]
\\
&\qquad=
\prod_{i=1}^{n+1}
H_{g_2,2}(B_i).
\end{aligned}
$$
Hence $
S_1^j,\dots,S_{n+1}^j
\overset{\mathrm{i.i.d.}}{\sim}H_{g_2,2}.$
\end{proof}


\begin{lemma}[Squared Mahalanobis distance]
\label{lem:distrbibution_of_Maha_EDC}
Let $W\sim EC_p(\mu,\Omega,g_p)$ have density
\[
f_W(w)
=
c_p|\Omega|^{-1/2}
g_p\!\left(
(w-\mu)^\top\Omega^{-1}(w-\mu)
\right),
\]
where $\Omega$ is positive definite and $c_p$ is
the normalizing constant. Then the squared
Mahalanobis distance
\[
U=(W-\mu)^\top\Omega^{-1}(W-\mu)
\]
has density
\[
h_{g_p,p}(u)
=
\frac{\pi^{p/2}}{\Gamma(p/2)}
c_p u^{p/2-1}g_p(u),
\qquad u>0.
\]
In particular, its distribution depends only
on $p$ and $g_p$, not on $\mu$ or $\Omega$.
\end{lemma}

\begin{proof}
Let $Z=\Omega^{-1/2}(W-\mu)$. Then $Z$ has
spherical density $f_Z(z)=c_p g_p(\|z\|_2^2)$.

Since $U=\|Z\|_2^2$, the change to polar
coordinates gives
\[
h_{g_p,p}(u)
=
\frac{|\mathbb S^{p-1}|}{2}
c_p u^{p/2-1}g_p(u).
\]
The conclusion follows from
$|\mathbb S^{p-1}|=2\pi^{p/2}/\Gamma(p/2)$.
\end{proof}


\begin{lemma}
\label{app:MI_elliptical}

Under Assumption~\ref{ass:elliptical}, let
$g_2$ denote the common induced bivariate
density generator. Whenever the relevant
mutual informations are finite, for every
$a\neq b$ and almost every $x$, we have

\[
\mathrm{MI}(Y^a;Y^b\mid X=x)
=
-\frac12\log\!\left(1-\rho_{ab}^2(x)\right)
+\Delta_{2,g_2},
\]
where
\[
\rho_{ab}(x)
=
\operatorname{Corr}(Y^a,Y^b\mid X=x)
\]
and
\[
\Delta_{2,g_2}
:=
\mathrm{MI}(Z^1;Z^2)\geq 0,
\qquad
Z\sim EC_2(0,I_2,g_2).
\]
The constant $\Delta_{2,g_2}$ is independent
of $x$ and of the pair $(a,b)$.
\end{lemma}

This identity follows from Equation (5) of
\citet{arellano2013shannon}.


\paragraph{Theorem
\ref{theorem: gaussian Bonf-FCP partition MI}.} \begin{proof}
Let $d=2m$ and consider any pairwise
partition
\[
\mathcal P=\{P_1,\ldots,P_m\},
\qquad
P_j=\{a_j,b_j\}.
\]

Under Assumption~\ref{ass:elliptical}, each
conditional pair satisfies
\[
Y^{P_j}\mid X=x
\sim
EC_2\bigl(
\mu_{P_j}(x),\Sigma_{P_j}(x),g_2
\bigr),
\]
where
\[
\Sigma_{P_j}(x)
=
\begin{pmatrix}
\sigma_{a_j}^2(x)
&
\rho_j(x)\sigma_{a_j}(x)\sigma_{b_j}(x)
\\
\rho_j(x)\sigma_{a_j}(x)\sigma_{b_j}(x)
&
\sigma_{b_j}^2(x)
\end{pmatrix},
\]
where $\rho_j(x)=\rho_{a_jb_j}(x)$, and \(\sigma_a(x)\) is the conditional standard deviation of \(Y^a\).

For every calibration observation $(X_i,Y_i)$
and each pair $P_j$, define the oracle
Mahalanobis sub-score
\begin{equation}
\label{App:Maha_sub_scores}
S_{i}^j
=
\bigl(Y_i^{P_j}-\mu_{P_j}(X_i)\bigr)^\top
\Sigma_{P_j}(X_i)^{-1}
\bigl(Y_i^{P_j}-\mu_{P_j}(X_i)\bigr).
\end{equation}

By Lemma~\ref{lem:distrbibution_of_Maha_EDC},
all sub-scores have the same distribution,
independently of the pair $P_j$ and the
covariate value $x$. Denote its cumulative distribution function
by $H_{g_2,2}$. The population Bonferroni
quantile is therefore
\[
q_{\alpha/m}^{(g_2)}
=
H_{g_2,2}^{-1}(1-\alpha/m),
\]
which is independent of the partition
$\mathcal P$.\\

For any new covariate value $x$, the oracle
sub-prediction set for pair $P_j$ is the ellipse
\[
\mathcal C_\alpha^{j}(x)
=
\left\{
y^{P_j}\in\mathbb R^2:
\bigl(y^{P_j}-\mu_{P_j}(x)\bigr)^\top
\Sigma_{P_j}(x)^{-1}
\bigl(y^{P_j}-\mu_{P_j}(x)\bigr)
\leq q_{\alpha/m}^{(g_2)}
\right\}.
\]

Its area is
\[
\begin{aligned}
\operatorname{Vol}
\bigl(\mathcal C_\alpha^{j}(x)\bigr)
&=
\pi q_{\alpha/m}^{(g_2)}
\sqrt{\det\Sigma_{P_j}(x)}
\\
&=
\pi q_{\alpha/m}^{(g_2)}
\sigma_{a_j}(x)\sigma_{b_j}(x)
\sqrt{1-\rho_j^2(x)}.
\end{aligned}
\]

Thus the B-FMCP prediction set volume is 
\[
\begin{aligned}
\operatorname{Vol}
\bigl(\mathcal C_\alpha^{\star\text{B-FMCP}}(x;\mathcal P)\bigl)=
\left(\pi q_{\alpha/m}^{(g_2)}\right)^m
\left(\prod_{k=1}^d\sigma_k(x)\right)
\prod_{j=1}^m
\sqrt{1-\rho_j^2(x)}.
\end{aligned}
\]

Taking logarithms yields
\begin{equation}
\label{eq:log_volume_pairwise_elliptical}
\begin{aligned}
\log\operatorname{Vol}
\bigl(\mathcal C_\alpha^{\star\text{B-FMCP}}(x;\mathcal P)\bigl)={}&
m\log\left(\pi q_{\alpha/m}^{(g_2)}\right)
+
\sum_{k=1}^d\log\sigma_k(x)
\\
&+
\frac12\sum_{j=1}^m
\log\left(1-\rho_j^2(x)\right).
\end{aligned}
\end{equation}

\medskip

By Lemma~\ref{app:MI_elliptical},
\[
\frac12\log\left(1-\rho_j^2(x)\right)
=
\Delta_{2,g_2}
-
\mathrm{MI}(Y^{a_j};Y^{b_j}\mid X=x).
\]

Substituting into
\eqref{eq:log_volume_pairwise_elliptical},
we obtain
\begin{equation*}
\label{eq:log_volume_MI_identity}
\boxed{
\log\operatorname{Vol}
\bigl(\mathcal C_\alpha^{\star \mathrm{B-FMCP}}(x;\mathcal{P})\bigr)
=
\underbrace{m\log\left(\pi q_{\alpha/m}^{(g_2)}\right)
+
\sum_{k=1}^d\log\sigma_k(x)
+
m\Delta_{2,g_2}}_{\text{independent of } \mathcal{P}}
-
\sum_{j=1}^m
\mathrm{MI}(Y^{a_j};Y^{b_j}\mid X=x).
}
\end{equation*}
The volume-minimizing pairwise output-partition maximizes TMI$(\mathcal{P}|X=x)$.
\end{proof}

\paragraph{Corollary \ref{corr:conditional_indep}}
\begin{proof}
We know by Theorem \ref{theorem: gaussian Bonf-FCP partition MI} that the output-partition $\mathcal{P}^\star$ minimizing the volume of the oracle B-FMCP set maximizes TMI$(\mathcal{P}|X=x)$. 

Suppose 
$\mathcal P_{\mathrm{ind}}
=\{P_1^{\mathrm{ind}},\ldots,P_m^{\mathrm{ind}}\}$
makes the output pairs conditionally independent given $X=x$.
Then $\Sigma(x)$ is block diagonal (up to a
permutation) with blocks $\Sigma_{P_j^{\mathrm{ind}}}(x)$.
Consequently, $\det\Sigma(x)
=
\prod_{j=1}^m\det\Sigma_{P_j^{\mathrm{ind}}}(x).$ On the other hand, for any pairwise partition
$\mathcal P=\{P_1,\ldots,P_m\}$, the
Hadamard--Fischer determinant inequality gives
\[
\det\Sigma(x)
\leq
\prod_{j=1}^m\det\Sigma_{P_j}(x).
\]

By Lemma~\ref{app:MI_elliptical}, for each
pair $P_j=\{a_j,b_j\}$,
\[
\mathrm{MI}(Y^{a_j};Y^{b_j}\mid X=x)
=
\frac12\log
\left(
\frac{\sigma_{a_j}^2(x)\sigma_{b_j}^2(x)}
{\det\Sigma_{P_j}(x)}
\right)
+\Delta_{2,g_2}.
\]

Summing over all pairs yields
\[
m\mathrm{TMI}(\mathcal P\mid X=x)
=
\frac12\log
\left(
\frac{\prod_{k=1}^d\sigma_k^2(x)}
{\prod_{j=1}^m\det\Sigma_{P_j}(x)}
\right)
+m\Delta_{2,g_2}.
\]

Since the numerator and $\Delta_{2,g_2}$
do not depend on the partition, we obtain
\[
\begin{aligned}
&\mathrm{TMI}(\mathcal P_{\mathrm{ind}}\mid X=x)
-\mathrm{TMI}(\mathcal P\mid X=x)
\\
&\quad=
\frac1{2m}\log
\left(
\frac{\prod_{j=1}^m\det\Sigma_{P_j}(x)}
{\det\Sigma(x)}
\right)
\geq 0,
\end{aligned}
\]
Therefore, $\mathrm{TMI}(\mathcal P\mid X=x)
\leq
\mathrm{TMI}(\mathcal P_{\mathrm{ind}}\mid X=x),
\forall\mathcal P\in\mathfrak J_d(2,\dots,2),$ which concludes the proof.
\end{proof}

\paragraph*{Proof of Theorem \ref{thm:mi_criterion_maxrank_max}}
We first establish the equivalence of Max-Rank and Max-Aggregation in the asymptotic case.

\begin{lemma}
\label{lem:maxrank-maxscore}
Under Assumption \ref{ass:gaussian}, fix a data-independent pairwise output-partition $\mathcal{P}=\{P_1,\dots,P_m\}$ and consider  the associated Mahalanobis nonconformity sub-scores $s^j_i, j=1\dots,m$. Then  the quantile of Max-Rank converges to
$Q_{1-\alpha}\!\left(\max_{1\le j\le m} s_1^j\right).$
\end{lemma}

\begin{proof}
Let $U_{i,j}:=F(s_{i}^{j})$, so that $U_{i,j}$ are marginally uniform and, by monotonicity of $F$,
\[
\max_{1\le j\le m} U_{i,j}
=
F\!\left(\max_{1\le j\le m} s_i^j\right).
\]

By the Glivenko--Cantelli theorem, the empirical CDFs
of the sub-scores converge uniformly almost surely to
their common CDF $F$. Consequently,
\[
\max_{1\le i\le n}
\left|
\max_{1\le j\le m}\frac{R_{i,j}}{n}
-
\max_{1\le j\le m}U_{i,j}
\right|
\xrightarrow{\mathrm{a.s.}}0.
\]
Moreover, under Assumption~2, the nonsingular Gaussian
distribution ensures that the CDF of
$\max_j U_{1,j}$ is continuous and strictly increasing
on $(0,1)$. Hence, 
\[
\frac{r_{\max}}{n}
\xrightarrow{\mathrm{a.s.}}
Q_{1-\alpha}\left(\max_{1\le j\le m}U_{1,j}\right).
\]
Since $F$ is continuous and strictly increasing,
the corrected Max-Rank score threshold satisfies
\[
s^j_{(r_{\max})}
\xrightarrow{\mathrm{a.s.}}
F^{-1}\left(
Q_{1-\alpha}\left(\max_k U_{1,k}\right)
\right)
=
Q_{1-\alpha}\left(\max_k s_1^k\right).
\]

\end{proof}

\paragraph{Theorem \ref{thm:mi_criterion_maxrank_max}}\begin{proof}
 For any pairwise output-partition $\mathcal{P}\in\mathfrak J_d(2,\dots,2)$, we know by Lemma \ref{lem:distrbibution_of_Maha_EDC} that the Mahalanobis sub-scores \eqref{App:Maha_sub_scores} all follow the same distribution, and thus by Lemma \ref{lem:maxrank-maxscore}, both Max-Rank and Max-Aggregation JCS induce the same oracle quantiles
\[
q_\alpha(\mathcal P)
=
Q_{1-\alpha}\!\left(\max_{1\le j\le m} s^j_{\text{Maha}}\right),
\]
As in the proof of the Theorem \ref{theorem: gaussian Bonf-FCP partition MI}, the prediction set is composed of $m$ ellipses, sharing the same quantile $q_\alpha(\mathcal P)$.

The volume of the oracle prediction set is
\[
\begin{aligned}
V_{\mathcal P}(x)
&:=
\operatorname{Vol}\big(
\mathcal C_\alpha^{\star\mathrm{M-FMCP}}
(x;\mathcal P)\big)
\\
&=
\operatorname{Vol}\big(
\mathcal C_\alpha^{\star\mathrm{MR-FMCP}}
(x;\mathcal P)\big)
\\
&=
\big(\pi q_\alpha(\mathcal P)\big)^m
\left(\prod_{k=1}^d\sigma_k(x)\right)
\prod_{j=1}^m
\sqrt{1-\rho_{a_jb_j}^2(x)}.
\end{aligned}
\]

By Lemma~\ref{app:MI_elliptical},
\[
\operatorname{MI}(Y^{a_j};Y^{b_j}\mid X=x)
=
\Delta_{2,g_2}-\frac12
\log\big(1-\rho_{a_jb_j}^2(x)\big),
\]

Taking logarithms and substituting the
mutual-information identity gives
\begin{equation}
\label{eq:maxagg_volume_mi}
\log V_{\mathcal P}(x)
=
A(x)
+
m\log q_\alpha(\mathcal P)
-
m\operatorname{TMI}(\mathcal P\mid X=x),
\end{equation}
where
\[
A(x)
=
m\log\pi
+
\sum_{k=1}^d\log\sigma_k(x)
+
m \Delta_{2,g_2}
\]
does not depend on the partition.

\medskip

Since all Mahalanobis scores $s^j_{\text{Maha},i}$ have
the same marginal CDF $F$, the
Fr\'echet--Hoeffding bounds imply
\[
\max\{mF(t)-(m-1),0\}
\le
\mathbb P(\max _js^j_{\text{Maha},1}\le t)
\le F(t).
\]

Consequently, for every partition $\mathcal P$,
\[
F^{-1}(1-\alpha)
\le q_\alpha(\mathcal P)
\le F^{-1}(1-\alpha/m).
\]

In particular, for any two partitions
$\mathcal P,\mathcal P'$,
\[
m\log
\frac{q_\alpha(\mathcal P)}
     {q_\alpha(\mathcal P')}
\le c_{\alpha,m},
\]
where
\begin{equation}
\label{eq:constant_maxagg}
c_{\alpha,m}
:=
m\log\left(
\frac{F^{-1}(1-\alpha/m)}
     {F^{-1}(1-\alpha)}
\right).
\end{equation}

To conclude, for any
$\mathcal P,\mathcal P'$, and using \eqref{eq:maxagg_volume_mi} it holds that,
\[
\begin{aligned}
\log\frac{V_{\mathcal P}(x)}
         {V_{\mathcal P'}(x)}
&=
m\log
\frac{q_\alpha(\mathcal P)}
     {q_\alpha(\mathcal P')}-
m\big(
\operatorname{TMI}(\mathcal P\mid X=x)
-
\operatorname{TMI}(\mathcal P'\mid X=x)
\big)
\\
&\le
c_{\alpha,m}
-
m\big(
\operatorname{TMI}(\mathcal P\mid X=x)
-
\operatorname{TMI}(\mathcal P'\mid X=x)
\big).
\end{aligned}
\]

Therefore, if
\[
\operatorname{TMI}(\mathcal P\mid X=x)
>
\operatorname{TMI}(\mathcal P'\mid X=x)
+
c_{\alpha,m}/m,
\]
then
$V_{\mathcal P}(x)<V_{\mathcal P'}(x).$
\end{proof}


\paragraph{Extension.}
\label{CMI_vol_extension_wilks}
We extend Theorem \ref{theorem: gaussian Bonf-FCP partition MI} beyond pairwise output-partitions. We consider groups that are no longer restricted to pairs, so pairwise CMI criterion is not directly applicable. Instead, we use another dependence measure: the conditional Wilks' Lambda statistic associated with $\mathcal G$, defined as
$$
\Lambda_{\mathcal G}(x):=
\frac{\det\Sigma(x)}{\prod_{j=1}^m\det \Sigma_{G_j}(x)}.
$$
This statistic quantifies the degree of conditional dependence among the groups $Y^{G_1},$$\dots,$$Y^{G_m}$ at  $x$. Values close to $0$ indicate strong covariance-based dependence across groups, whereas $\Lambda_{\mathcal G}(x)=1$ holds precisely when $\Sigma(x)$ is block diagonal with respect to the partition $\mathcal G$. 

\begin{theorem}
    
\label{theorem:lambda-wilks}
     Under Assumption \ref{ass:elliptical}, the output-partition $\mathcal{G}^\star$ minimizing $\operatorname{Vol}\mathcal{C}^\mathrm{\star B-FMCP}_\alpha({x;\mathcal{G}})$$,$ for $ \mathcal{G}\in\mathfrak{J}_d(d_1,\dots,d_m)$ maximizes the \textbf{conditional Wilks' Lambda statistics}.
\end{theorem}

\begin{corollary}
\label{corr:cond_indep_generalized}
    Under Assumption \ref{ass:elliptical}, assume $\exists\mathcal{G}_{\text{ind}}\in\mathfrak{J}_d(d_1,\dots,d_m)$, that we denote $\mathcal{G}_{\text{ind}}:=\{G_1,\dots,G_m\}$, making the groups $Y^{G_1},\dots,Y^{G_m}$ conditionally independent given $X=x$. Then $\mathcal{G}_{\text{ind}}$ minimizes the volume of the prediction set $\mathcal{C}^\mathrm{\star B-FMCP}_\alpha({x;\mathcal{G}}),\; \mathcal{G}\in\mathfrak{J}_d(d_1,\dots,d_m)$.
\end{corollary}

\begin{proof}
Let $\mathcal G=\{G_1,\ldots,G_m\}\in
\mathfrak J_d(d_1,\ldots,d_m)$,
where $|G_j|=d_j$.

Under Assumption~1, the oracle Mahalanobis
sub-score for each group $G_j$ has a
distribution depending only on $d_j$.
Hence, its population Bonferroni quantile
$q_{\alpha/m}^{(d_j)}$ is independent of
the partition $\mathcal G$. The volume of the corresponding
$d_j$-dimensional ellipsoid is
\[
\operatorname{Vol}(\mathcal C_\alpha^{j}(x))
=
v_{d_j}
\big(q_{\alpha/m}^{(d_j)}\big)^{d_j/2}
\sqrt{\det\Sigma_{G_j}(x)},
\]
where
$v_{d_j}=\pi^{d_j/2}/\Gamma(d_j/2+1)$
is the volume of the unit ball in
$\mathbb R^{d_j}$. Since the FMCP set is the Cartesian
product of these ellipsoids,
\[
\begin{aligned}\operatorname{Vol}
\big(\mathcal C_\alpha^{\star\mathrm{B-FMCP}}
(x;\mathcal G)\big)
 =
K_{\alpha,\boldsymbol d}
\sqrt{\prod_{j=1}^m\det\Sigma_{G_j}(x)} =
K_{\alpha,\boldsymbol d}
\sqrt{\frac{\det\Sigma(x)}{\Lambda_{\mathcal G}(x)}},
\end{aligned}
\]
where
$K_{\alpha,\boldsymbol d}
=
\prod_{j=1}^m
v_{d_j}\big(q_{\alpha/m}^{(d_j)}\big)^{d_j/2}$
is independent of $\mathcal G$. Therefore,
\[
\underset{\mathcal G \in\mathfrak J_d(d_1,\dots,d_m)}
{\operatorname{argmin}}\;
\operatorname{Vol}
\big(\mathcal C_\alpha^{\star\mathrm{B-FMCP}}
(x;\mathcal G)\big)
=
\underset{\mathcal G\in\mathfrak J_d(d_1,\dots,d_m)}
{\operatorname{argmax}}\;
\Lambda_{\mathcal G}(x).
\]

For the corollary, the Hadamard--Fischer determinant
inequality allows to conclude directly since the output-partition making the groups conditionally independent given $X=x$ has highest conditional Wilks statistics. 
\end{proof}

\section{Algorithms Guarantees}

\paragraph{Proposition \ref{prop:Algo1_coverage}} \begin{proof}
    The finite-sample coverage of Algorithm \ref{alg:MI_FCMP} using the oracle $\mu,\Sigma$ follows from  Lemma \ref{lem:conditional_ind_partition}, since TMI maximizing output-partition depends only on $X_{n+1}$. Because the scores are i.i.d. conditionally on $(X_1,\dots,X_{n+1})$ and continuous, we have that $$\mathbb{P}\left(Y_{n+1}^{P_j} \notin \mathcal{C}_{\alpha}^{j}(X_{n+1}) \;\middle|\; X_{n+1} = x\right) = 1 - \frac{\lceil (1 - \alpha/m)(n+1) \rceil}{n+1} \quad \text{for all } j,$$
    which makes the conditional balance metric zero (and thus conditionally asymptotically balanced). 
\end{proof}

\paragraph{Theorem \ref{thm:coverage_gap_hat_mu_sigma}} 
\begin{proof}
Fix any pairwise output-partition $\mathcal{P}:=\{P_1,\dots,P_m\}$.  Our pairwise Mahalanobis  scores are defined as
\begin{align*}
s(X_i,Y_i^{P_j})
:= (Y_i^{P_j}-\mu_{P_j}(X_i))^\top \Sigma_{P_j}(X_i)^{-1}(Y_i^{P_j}-\mu_{P_j}(X_i)),\\
\widehat s(X_i,Y_i^{P_j})
:= (Y_i^{P_j}-\widehat\mu_{P_j}(X_i))^\top
   \widehat\Sigma_{P_j}(X_i)^{-1}(Y_i^{P_j}-\widehat\mu_{P_j}(X_i)).
\end{align*}
We assume $\Sigma,\widehat\Sigma\succ0$.  We also have
$a_p\ge0$, and $0\le b_p<1$ with \(a_p+b_p<1\). Define
\[
\mathcal E_\mu
:=
\left\{
\max_{1\le i\le n+1}
\left\|
\Sigma(X_i)^{-1/2}
\bigl(\widehat\mu(X_i)-\mu(X_i)\bigr)
\right\|_2
\le a_p
\right\},
\]
\[
\mathcal E_\Sigma
:=
\left\{
\max_{1 \le i \le n+1}
\left\|
\Sigma(X_i)^{-1/2}\widehat\Sigma(X_i)
\Sigma(X_i)^{-1/2}-I_d
\right\|_{\mathrm{op}}
\le b_p
\right\},
\]
where $
 \mathbb P(\mathcal E_\mu)\ge1-\delta_{\mu,p},\;
 \mathbb P(\mathcal E_\Sigma)\ge1-\delta_{\Sigma,p}.$
By the union bound,
\[
\mathbb P(\mathcal E_\mu\cap\mathcal E_\Sigma)
\ge1-\delta_{\mu,p}-\delta_{\Sigma,p}.
\]

For every $P_j$, on $\mathcal E_\mu$ we have
\[
\left\|
\Sigma_{P_j}(X_i)^{-1/2}
\bigl(\widehat\mu_{P_j}(X_i)-\mu_{P_j}(X_i)\bigr)
\right\|_2
\le
\left\|
\Sigma(X_i)^{-1/2}
\bigl(\widehat\mu(X_i)-\mu(X_i)\bigr)
\right\|_2
\le a_p.
\]
Indeed, fix \(x\) and \(P_j\). Construct a full-dimensional vector \(v\) by setting
$
v^{P_j}
=
\Sigma_{P_j}(X_i)^{-1}
\bigl(\widehat\mu_{P_j}(X_i)-\mu_{P_j}(X_i)\bigr),
$ and setting all coordinates outside \(P_j\) to zero. Then
$$
\begin{aligned}
v^\top(\widehat\mu(X_i)-\mu(X_i))
&=
\bigl(\widehat\mu_{P_j}(X_i)-\mu_{P_j}(X_i)\bigr)^\top
\Sigma_{P_j}(X_i)^{-1}
\bigl(\widehat\mu_{P_j}(X_i)-\mu_{P_j}(X_i)\bigr)
\\
&=
\left\|
\Sigma_{P_j}(X_i)^{-1/2}
\bigl(\widehat\mu_{P_j}(X_i)-\mu_{P_j}(X_i)\bigr)
\right\|_2^2.
\end{aligned}
$$
Also, since \(\Sigma_{P_j}(X_i)\) is the principal covariance block,
$$
\begin{aligned}
v^\top\Sigma(X_i)v
&=(v^{P_j})^\top\Sigma_{P_j}(X_i)v^{P_j}
\\
&=
\left\|
\Sigma_{P_j}(X_i)^{-1/2}
\bigl(\widehat\mu_{P_j}(X_i)-\mu_{P_j}(X_i)\bigr)
\right\|_2^2.
\end{aligned}
$$
Now applying Cauchy–Schwarz after inserting the covariance square roots gives:
$$
\begin{aligned}
v^\top(\widehat\mu(X_i)-\mu(X_i))
&=
\left\langle
\Sigma(X_i)^{1/2}v,\,
\Sigma(X_i)^{-1/2}(\widehat\mu(X_i)-\mu(X_i))
\right\rangle
\\
&\le
\sqrt{v^\top\Sigma(X_i)v}\,
\left\|
\Sigma(X_i)^{-1/2}(\widehat\mu(X_i)-\mu(X_i))
\right\|_2.
\end{aligned}
$$
Which yields after substituting 
$$
\begin{aligned}
&\left\|
\Sigma_{P_j}(X_i)^{-1/2}
(\widehat\mu_{P_j}(X_i)-\mu_{P_j}(X_i))
\right\|_2^2
\\
&\quad\le
\left\|
\Sigma_{P_j}(X_i)^{-1/2}
(\widehat\mu_{P_j}(X_i)-\mu_{P_j}(X_i))
\right\|_2
\left\|
\Sigma(X_i)^{-1/2}(\widehat\mu(X_i)-\mu(X_i))
\right\|_2.
\end{aligned}
$$
If the pairwise norm is zero, the desired inequality is immediate. Otherwise, we can divide by the norm and thus:
$$
\left\|
\Sigma_{P_j}(X_i)^{-1/2}
(\widehat\mu_{P_j}(X_i)-\mu_{P_j}(X_i))
\right\|_2
\le
\left\|
\Sigma(X_i)^{-1/2}(\widehat\mu(X_i)-\mu(X_i))
\right\|_2.
$$

The argument holds for every \(i\in[n+1]\) and every pair \(P_j\).

Writing the difference of Mahalanobis scores with norms:
\begin{align*}
s(X_i,Y_i^{P_j})-\widehat s(X_i,Y_i^{P_j}) &=\left\|
\Sigma_{P_j}(X_i)^{-1/2}
(Y_i^{P_j}-\mu_{P_j}(X_i))
\right\|_2^2
-
\left\|
\widehat\Sigma_{P_j}(X_i)^{-1/2}(Y_i^{P_j}-\widehat\mu_{P_j}(X_i))
\right\|_2^2
\\
&=
\left\|
\Sigma_{P_j}(X_i)^{-1/2}
\bigl[(Y_i^{P_j}-\widehat\mu_{P_j}(X_i))+(\widehat\mu_{P_j}(X_i)-\mu_{P_j}(X_i))\bigr]
\right\|_2^2\\
&-
\left\|
\widehat\Sigma_{P_j}(X_i)^{-1/2}(Y_i^{P_j}-\widehat\mu_{P_j}(X_i))
\right\|_2^2
\\
&=
\left\|\Sigma_{P_j}(X_i)^{-1/2}(Y_i^{P_j}-\widehat\mu_{P_j}(X_i))\right\|_2^2
-
\left\|\widehat\Sigma_{P_j}(X_i)^{-1/2}(Y_i^{P_j}-\widehat\mu_{P_j}(X_i))\right\|_2^2
\\
&\quad+
2\left\langle
\Sigma_{P_j}(X_i)^{-1/2}(Y_i^{P_j}-\widehat\mu_{P_j}(X_i)),
\Sigma_{P_j}(X_i)^{-1/2}(\widehat\mu_{P_j}(X_i)-\mu_{P_j}(X_i))
\right\rangle
\\
&\quad+
\left\|\Sigma_{P_j}(X_i)^{-1/2}(\widehat\mu_{P_j}(X_i)-\mu_{P_j}(X_i))\right\|_2^2
\end{align*}
For any $b\in\mathbb R^2,$ we have $\langle Ax,b\rangle=\langle x,Ab\rangle$ if $A$ is a symmetric matrix, and $\|\Sigma_{P_j}^{-1/2}(X_i)b\|^2_2 -\|\widehat\Sigma_{P_j}^{-1/2}(X_i)b\|^2_2=\langle b,\Sigma_{P_j}^{-1}(X_i)b\rangle - \langle b,\widehat\Sigma_{P_j}^{-1}(X_i)b\rangle = \langle b,[\Sigma_{P_j}^{-1}(X_i)-\widehat\Sigma_{P_j}^{-1}(X_i)]b\rangle$, thus,
\begin{align*}
s(X_i,Y_i^{P_j})-\widehat s(X_i,Y_i^{P_j})
&=
\left\langle
Y_i^{P_j}-\widehat\mu_{P_j}(X_i),
\bigl(\Sigma_{P_j}(X_i)^{-1}-\widehat\Sigma_{P_j}(X_i)^{-1}\bigr)
(Y_i^{P_j}-\widehat\mu_{P_j}(X_i))
\right\rangle
\\
&\quad+
2\left\langle
\Sigma_{P_j}(X_i)^{-1/2}(Y_i^{P_j}-\widehat\mu_{P_j}(X_i)),
\Sigma_{P_j}(X_i)^{-1/2}(\widehat\mu_{P_j}(X_i)-\mu_{P_j}(X_i))
\right\rangle
\\
&\quad+
\left\|\Sigma_{P_j}(X_i)^{-1/2}(\widehat\mu_{P_j}(X_i)-\mu_{P_j}(X_i))\right\|_2^2.
\end{align*}

And by Cauchy–Schwarz inequality,
\begin{align*}
|s(X_i,Y_i^{P_j})-\widehat s(X_i,Y_i^{P_j})|
&\le
\left|
\left\langle
Y_i^{P_j}-\widehat\mu_{P_j}(X_i),
\bigl(\Sigma_{P_j}(X_i)^{-1}-\widehat\Sigma_{P_j}(X_i)^{-1}\bigr)
(Y_i^{P_j}-\widehat\mu_{P_j}(X_i))
\right\rangle
\right|
\\
&\quad+
2\left\|\Sigma_{P_j}(X_i)^{-1/2}(Y_i^{P_j}-\widehat\mu_{P_j}(X_i))\right\|_2
 \left\|\Sigma_{P_j}(X_i)^{-1/2}(\widehat\mu_{P_j}(X_i)-\mu_{P_j}(X_i))\right\|_2
\\
&\quad+
\left\|\Sigma_{P_j}(X_i)^{-1/2}(\widehat\mu_{P_j}(X_i)-\mu_{P_j}(X_i))\right\|_2^2
\end{align*}
The second and third term can be bounded on the joint event. To bound the first term we use symmetric matrices properties. On the event $\mathcal{E}_\Sigma$, we have
$$
(1-b_p)I_d
\preceq
\Sigma(X_i)^{-1/2}\widehat\Sigma(X_i)\Sigma(X_i)^{-1/2}
\preceq
(1+b_p)I_d.
$$
Multiplying on both sides by \(\Sigma(X_i)^{1/2}\) gives
$$
(1-b_p)\Sigma(X_i)
\preceq\widehat\Sigma(X_i)
\preceq(1+b_p)\Sigma(X_i).
$$
Taking principal submatrices preserves this order, so for every $P_j$,
$$
(1-b_p)\Sigma_{P_j}(X_i)
\preceq\widehat\Sigma_{P_j}(X_i)
\preceq(1+b_p)\Sigma_{P_j}(X_i).
$$
Inverting, rearranging, and subtracting \(\widehat\Sigma_{P_j}(X_i)^{-1}\) yields
$$
-b_p\widehat\Sigma_{P_j}(X_i)^{-1}
\preceq
\Sigma_{P_j}(X_i)^{-1}-\widehat\Sigma_{P_j}(X_i)^{-1}
\preceq
b_p\widehat\Sigma_{P_j}(X_i)^{-1}.
$$

Therefore, the first term satisfies 
$$
\left|
\left\langle
Y_i^{P_j}-\widehat\mu_{P_j}(X_i),
\bigl(\Sigma_{P_j}(X_i)^{-1}-\widehat\Sigma_{P_j}(X_i)^{-1}\bigr)
(Y_i^{P_j}-\widehat\mu_{P_j}(X_i))
\right\rangle
\right|
\le b_p\widehat s(X_i,Y_i^{P_j}).
$$

Combining the three inequalities yields, with probability at least $1-\delta_{\mu,p}-\delta_{\Sigma,p}$:
$$
|s(X_i,Y_i^{P_j})-\widehat s(X_i,Y_i^{P_j})|
\le
(a_p+b_p)\widehat s(X_i,Y_i^{P_j})
+a_p(1+a_p+b_p).
$$
Because this is valid to our calibration sub-scores
\[
s_i^j:=s(X_i,Y_i^{P_j}),
\qquad
\widehat s_i^j:=\widehat s(X_i,Y_i^{P_j}),
\qquad i=1,\dots,n+1,\quad j=1,\dots,m
\]
yields, on the joint event
$\mathcal E:=\mathcal E_\mu\cap\mathcal E_\Sigma$,
\[
|s_i^j-\widehat s_i^j|
\le
(a_p+b_p)\widehat s_i^j+a_p(1+a_p+b_p),
\quad i=1,\dots,n+1
\implies 
\gamma_p s_i^j-\beta_p
\le \widehat s_i^j
\le \eta_p s_i^j+\beta_p,
\]
$$
\gamma_p=\frac{1}{1+a_p+b_p},
\qquad
\eta_p=\frac{1}{1-a_p-b_p},
\qquad
\beta_p=\frac{a_p(1+a_p+b_p)}{1-a_p-b_p}.
$$
Define the empirical quantiles
\[
q_j:=s^j_{(\lceil(1-\alpha/m)(n+1)\rceil)},
\qquad
\widehat q_j:=\widehat s^j_{(\lceil(1-\alpha/m)(n+1)\rceil)},
\]
Hence, for all $j\in\{1,\dots,m\}$ we have
\[
\gamma_p q_j-\beta_p
\le \widehat q_j
\le \eta_p q_j+\beta_p
\]


We can now establish the final result, i.e., bounding the probability of new test point in the B-FMCP prediction set,
i.e. the event $\displaystyle \bigcap_{j=1}^m\{\hat s^j_{n+1}\le \hat q_j\}$.

On the joint event $\mathcal E=\mathcal E_\mu\cap\mathcal E_\Sigma,$
$$\widehat s_{n+1}^j\le\eta_p s_{n+1}^j+\beta_p, \qquad \widehat q_j\ge\gamma_p q_j-\beta_p.$$
Subtracting gives that $\widehat s_{n+1}^j-\widehat q_j \le \eta_p s_{n+1}^j-\gamma_p q_j+2\beta_p$, thus
$$\bigcup_{j=1}^m\left\{\hat s_{n+1}^j>\hat q_j\right\}\cap \mathcal{E}\subseteq \bigcup_{j=1}^m\left\{ s_{n+1}^j>\frac{\gamma_p}{\eta_p} q_j-\frac{2\beta_p}{\eta_p}\right\} \cap \mathcal{E}.$$
Consequently
$$
\mathbb P\left(\bigcup_{j=1}^m\{\widehat s_{n+1}^j>\widehat q_j\}\right)
\le
\delta_{\mu,p}+\delta_{\Sigma,p}
+
\sum_{j=1}^m
\mathbb P\left(
s_{n+1}^j>\frac{\gamma_p}{\eta_p}q_j-\frac{2\beta_p}{\eta_p}
\right).
$$

By Lemma \ref{lem:conditional_ind_partition}, the oracle test score $s_{n+1}^j$ is
independent of the calibration order statistic $q_j$
and has CDF $F$. We may therefore condition on $q_j$
when applying the following bounds. To bound each term, the \(\chi_2^2\) CDF \(F\) is concave on \([0,\infty)\) and has density bounded by \(1/2\).

To upper bound the RHS, we proceed as follows. For all $q>0$:
$$F(q)-F\!\left(\frac{\gamma_p}{\eta_p}q-\frac{2\beta_p}{\eta_p}\right)=F(q)-F\!\left(\frac{\gamma_p}{\eta_p}q\right)+ F\!\left(\frac{\gamma_p}{\eta_p}q\right) -F\!\left(\frac{\gamma_p}{\eta_p}q-\frac{2\beta_p}{\eta_p}\right)$$
Concavity and $F(0)=0$ give for the first difference:
$F(q)-F\!\left(\frac{\gamma_p}{\eta_p}q\right) \le \left(1-\frac{\gamma_p}{\eta_p}\right)F(q) \le 1-\frac{\gamma_p}{\eta_p}.$ For the second difference, notice that the interval $[\frac{\gamma_p}{\eta_p}q-\frac{2\beta_p}{\eta_p};\frac{\gamma_p}{\eta_p}q]$ has length $2\beta_p/\eta_p$, and the density is at most 1/2. Thus its probability mass is at most
$\frac12\cdot\frac{2\beta_p}{\eta_p} =\frac{\beta_p}{\eta_p}$. Applying these bounds with $q=q_j$ and taking
expectations, we obtain
$$ \mathbb P\!\left(s_{n+1}^j>\frac{\gamma_p}{\eta_p}q_j-\frac{2\beta_p}{\eta_p}\right) \le \mathbb P(s_{n+1}^j>q_j) +\left(1-\frac{\gamma_p}{\eta_p}\right) +\frac{\beta_p}{\eta_p}.$$
Now replacing $s_i^j,\hat s_i^j$ with the
test sub-scores $\hat s^j(X_{n+1},Y_{n+1}^{P_j}):=\hat s^j_{n+1}, s^j(X_{n+1},Y_{n+1}^{P_j}):= s^j_{n+1}$, the oracle scores remain exchangeable by Lemma \ref{lem:conditional_ind_partition}, as the  output-partition is selected from $\hat \Sigma$ to compute the mutual information, and the test input $X_{n+1}.$ Thus, the split-conformal guarantee holds and we have $\mathbb P (s_{n+1}^j>q_j)\le \alpha/m.$

\[
\mathbb P\!\left(
\bigcup_{j=1}^m
\{\widehat s^j_{n+1}>\widehat q_j\}
\right)
\le
\alpha+\delta_{\mu,p}+\delta_{\Sigma,p}
+m\left(1-\frac{\gamma_p}{\eta_p}\right)
+m\frac{\beta_p}{\eta_p}.
\]

Using
\[
1-\frac{\gamma_p}{\eta_p}
=
\frac{2(a_p+b_p)}{1+a_p+b_p},
\qquad
\frac{\beta_p}{\eta_p}
=
a_p(1+a_p+b_p),
\]
we obtain, for $a_p+b_p<1$,
\[
\boxed{
\mathbb P\!\left(
\bigcup_{j=1}^m
\{\hat s^j_{n+1}>\widehat q_j\}
\right)
\le
\alpha+\delta_{\mu,p}+\delta_{\Sigma,p}
+\frac{2m(a_p+b_p)}{1+a_p+b_p}
+m a_p(1+a_p+b_p).
}
\]

Finally, for the volume bound,
on the covariance estimation event,
\[
(1-b_p)\Sigma(x)
\preceq\widehat\Sigma(x)
\preceq(1+b_p)\Sigma(x),
\]
Consequently, for every pair $G$,
\[
1-b_p
\leq
\frac{\sqrt{\det\widehat\Sigma_G(x)}}
{\sqrt{\det\Sigma_G(x)}}
\leq 1+b_p.
\]

Under Assumption~2, the oracle Bonferroni volume
of a pairwise partition $\mathcal P$ is

$(\pi q)^m
\prod_{G\in\mathcal P}
\sqrt{\det\Sigma_G(x)},$ where $
q=F^{-1}_{\chi^2_2}(1-\alpha/m).$ Maximizing estimated TMI is equivalent to
minimizing the product of estimated determinants.
Thus, by optimality of $\widehat{\mathcal P}^\star$
and cancellation of the pairs shared with
$\mathcal P^\star$,
\[
\log\frac{
\operatorname{Vol}\mathcal C_\alpha^{\star\mathrm{B\text{-}FMCP}}
(x;\widehat{\mathcal P}^\star(x))
}{
\operatorname{Vol}\mathcal C_\alpha^{\star\mathrm{B\text{-}FMCP}}
(x;\mathcal P^\star(x))
}
\leq
r(x)\log\frac{1+b_p}{1-b_p},
\]
where
$r(x)=|\widehat{\mathcal P}^\star(x)
\setminus\mathcal P^\star(x)|\leq m$.
The lower bound follows from the oracle
optimality of $\mathcal P^\star(x)$.
The claimed probability follows from the
covariance-estimation assumption.

\end{proof}

\paragraph{Proposition  \ref{prop:partition_selection_finite_sample}} 
\begin{proof}
    As established in the proof of Theorem \ref{theorem: gaussian Bonf-FCP partition MI}, the (empirical) volume  of the B-FMCP can be written for a pairwise partition $\mathcal P\in\mathfrak J_d(2,\dots,2)$:

\[
\operatorname{Vol}(\mathcal{C}_\alpha^{\text{B-FMCP}}(x;\mathcal{P}))
=
\pi^m \left(\prod_{j=1}^m \hat q_{\alpha/m}^j \right) 
\left(\prod_{k=1}^d \sigma_k(x)\right)
\prod_{j=1}^m \sqrt{1-\rho_j^2(x)}\]
\[=\pi^m e^{m \Delta_{2,g_2}}\times\left(\prod_{j=1}^m \hat q^j_{\alpha/m} \right) \times \prod_{k=1}^d \sigma_k(x)\times e^{-m\text{TMI}(\mathcal{P}|X=x)}
\]
where $\hat q_{\alpha/m}^j$ is the $1-\alpha/m$ empirical quantile of the $j$-th sub-score.

For each candidate pair $e\in\binom{[d]}{2}$, let
$\widehat q_{\alpha/m,e}$ denote its empirical
Bonferroni quantile. Recall that the population
quantile $q^\star_{\alpha/m}$ is common to all pairs.

For $\epsilon\in(0,q^\star_{\alpha/m})$, consider
the event
\[
\mathcal E_\epsilon:=
\left\{
\max_{e\in\binom{[d]}{2}}
|\widehat q_{\alpha/m,e}-q^\star_{\alpha/m}|
\le\epsilon
\right\}.
\]

On this event, for every pairwise partition
$\mathcal P$, we have
\[
m\log q^\star_{\alpha/m}-K_-(\epsilon)
\le
\sum_{e\in\mathcal P}\log\widehat q_{\alpha/m,e}
\le
m\log q^\star_{\alpha/m}+K_+(\epsilon),
\]
where
\[
K_\pm(\epsilon)
:=
\pm m\log\left(
1\pm\frac{\epsilon}{q^\star_{\alpha/m}}
\right).
\]

Consequently, on $\mathcal E_\epsilon$,
simultaneously for all
$\mathcal P\in\mathfrak J_d(2,\ldots,2)$,
\[
\begin{aligned}
&\log\operatorname{Vol}
(\mathcal C_\alpha^{\star\mathrm{B-FMCP}}
(x;\mathcal P))-K_-(\epsilon)\\
&\quad\le
\log\operatorname{Vol}
(\mathcal C_\alpha^{\mathrm{B-FMCP}}
(x;\mathcal P))\\
&\quad\le
\log\operatorname{Vol}
(\mathcal C_\alpha^{\star\mathrm{B-FMCP}}
(x;\mathcal P))+K_+(\epsilon).
\end{aligned}
\]

Now consider the oracle volume-minimizing pairwise output-partition
$$
\mathcal P^\star\in\arg\min_{\mathcal P\in\mathfrak J_d(2,\dots,2)}
\operatorname{Vol}(\mathcal{C}_\alpha^{\star\text{B-FMCP}}(x;\mathcal P)).
$$
Since the logarithm is strictly increasing, this is equivalent to
$$
\mathcal P^\star
\in
\arg\min_{\mathcal P\in\mathfrak J_d(2,\dots,2)}
\log\operatorname{Vol}(\mathcal{C}_\alpha^{\star\text{B-FMCP}}(x;\mathcal P)).
$$

Assume that this minimizer is unique. Define the oracle log-volume gap
$$
\Delta_{\mathrm{Vol}}(x)
:=
\min_{\mathcal P\neq \mathcal P^\star}
\left|
\log\operatorname{Vol}(\mathcal{C}_\alpha^{\star\text{B-FMCP}}(x;\mathcal P))
-
\log\operatorname{Vol}(\mathcal{C}_\alpha^{\star\text{B-FMCP}}(x;\mathcal P^\star))
\right|.
$$

Then if
$$
K_+(\epsilon)+K_{-}(\epsilon)<\Delta_{\mathrm{Vol}}(x),
$$
both minimizer partitions coincide.

Indeed,
$$
\log\operatorname{Vol}(\mathcal{C}_\alpha^{\star\text{B-FMCP}}(x;\mathcal P))
=
m\log \pi
+
m\Delta_{2,g_2}
+
\sum_{k=1}^d \log\sigma_k(x)
+
m\log(q^\star_{\alpha/m})
-
 m\mathrm{TMI}(\mathcal{P}|X=x).
$$

Hence 
$$
\Delta_{\mathrm{Vol}}(x)
=
m\min_{\mathcal P\neq \mathcal P^\star}
\left|
\mathrm{TMI}(\mathcal P|X=x)
-
\mathrm{TMI}(\mathcal P^\star|X=x)
\right| = m\Delta_{\mathrm{MI}}(x).
$$

So the condition becomes
\begin{equation}
    \label{app:Delta_condition}
K_+(\epsilon)+K_{-}(\epsilon)
< m\Delta_{\mathrm{MI}}(x),
\end{equation}
thus,  we impose on $\epsilon$ to be small enough so that 
$$ m\log\left(\frac{q^\star_{\alpha/m}+\epsilon}{q^\star_{\alpha/m}-\epsilon}\right)
<
m\Delta_{\mathrm{MI}}(x) \implies \epsilon <q^\star_{\alpha/m}
\tanh\left(
\frac{\Delta_{\mathrm{MI}}(x)}{2}
\right).$$

We now derive a sufficient calibration sample size $N_0(x,\delta)$
ensuring that
\[
\epsilon_n(\delta)
<
\epsilon^\star
:=
q^\star_{\alpha/m}
\tanh\left(\frac{\Delta_{\mathrm{MI}}(x)}{2}\right).
\]

Write $\beta:=\alpha/m$ and let
$N_e:=\binom{d}{2}$ denote the number of candidate pairs.
For each pair $e=\{a,b\}$, let $\widehat F_{n,e}$ be the
empirical CDF of its $n$ oracle calibration scores, and
denote the corresponding conformal quantile by
\[
\widehat q_{\beta,e}:=s_{(k),e},
\qquad
k:=\left\lceil(n+1)(1-\beta)\right\rceil.
\]

By the DKW inequality
and a union bound over the $N_e$ pairs, with probability
at least $1-\delta$,
\[
\max_{e}\sup_{t\in\mathbb R}
|\widehat F_{n,e}(t)-F(t)|
\le
\eta_n(\delta),
\qquad
\eta_n(\delta)
:=
\sqrt{\frac{\log(2N_e/\delta)}{2n}}.
\]

Assume $k\le n$. Since the oracle scores have a
continuous distribution, almost surely,
\[
\widehat F_{n,e}(\widehat q_{\beta,e})
=\frac{k}{n},
\qquad
0\le
\frac{k}{n}-(1-\beta)
<
\frac{2}{n}.
\]
Consequently, on the DKW event,
\[
\left|
F(\widehat q_{\beta,e})-(1-\beta)
\right|
\le
h_n(\delta),
\qquad
h_n(\delta):=\eta_n(\delta)+\frac{2}{n}.
\]

Whenever $h_n(\delta)<\beta$, this implies,
simultaneously for all candidate pairs,
\[
F^{-1}(1-\beta-h_n(\delta))
\le \widehat q_{\beta,e}
\le F^{-1}(1-\beta+h_n(\delta)).
\]

Under Assumption~2, the oracle pairwise Mahalanobis
scores follow a $\chi_2^2$ distribution, so that
$F^{-1}(1-u)=-2\log u$.
Therefore, recalling that
$q^\star_\beta=-2\log\beta$, we obtain
\[
\max_e
|\widehat q_{\beta,e}-q^\star_\beta|
\le
\epsilon_n(\delta)
:=
2\log\left(
\frac{\beta}{\beta-h_n(\delta)}
\right).
\]

To guarantee $\epsilon_n(\delta)<\epsilon^\star$,
it suffices that
\[
2\log\left(
\frac{\beta}{\beta-h_n(\delta)}
\right)
<
-2\log(\beta)
\tanh\left(\frac{\Delta_{\mathrm{MI}}(x)}{2}\right).
\]
Rearranging, this is equivalent to
\[
h_n(\delta)<B(x),
\]
where
\[
B(x):=
\beta\left[
1-\exp\left\{
\log(\beta)
\tanh\left(\frac{\Delta_{\mathrm{MI}}(x)}{2}\right)
\right\}
\right]>0.
\]

Recall that
\[
h_n(\delta)=
\sqrt{\frac{\log(2\binom{d}{2}/\delta)}{2n}}
+\frac{2}{n}.
\]
A sufficient condition for
$h_n(\delta)<B(x)$ is
\[
n>
\frac{2\log(2\binom{d}{2}/\delta)}{B(x)^2},
\]
since $d\geq4$ implies
$\log(2\binom{d}{2}/\delta)>2B(x)$.

Substituting the expression of $B(x)$,
we obtain the explicit sufficient sample size
\[
N_0(x,\delta)
=
1+\left\lfloor
\frac{
2m^2\log\left(\frac{2\binom{d}{2}}{\delta}\right)
}{
\alpha^2
\left[
1-\left(\frac{\alpha}{m}\right)^{
\tanh\left(\frac{\Delta_{\mathrm{MI}}(x)}{2}\right)
}
\right]^2
}
\right\rfloor.
\]
For every $n\geq N_0(x,\delta)$,
the condition $\epsilon_n(\delta)<\epsilon^\star$
holds, implying
\[
\mathbb P\left(
\widehat{\mathcal P}_n(x)=\mathcal P^\star(x)
\right)\geq1-\delta.
\]

\end{proof}

\subsection{A distribution-free Algorithm with input-dependent partition}
\label{app:mondrian_alg}
We propose a procedure to construct a data-adaptive partition that selects, for each new test input, an output-partition  that aims to minimize the volume of the resulting prediction set. To this end, we split the calibration data into two disjoint subsets: a tuning split and a final calibration split. Using the tuning split, we learn a data-dependent mapping \({\pi}:\mathcal X\to\Pi(d)\). For each input feature \(x\), the learned map \({\pi}(x)\) selects the partition expected to yield a smaller prediction set at that point. Crucially, sample splitting ensures that the learned map is independent of the final calibration split. This separation allows us to combine adaptive partition selection with a Mondrian-type conformal prediction procedure: we detail this procedure in  the Algorithm below.

\begin{algorithm}[H]
\caption{LOO data-dependent partition with Mondrian Calibration}
\label{alg:loo-fmcp-mondrian}
\begin{algorithmic}[1]
\Require Training data $\mathcal D_{\mathrm{train}}$,
calibration data $\mathcal D_{\mathrm{cal}}$, test input \(x\) and the chosen JCS,
candidate partitions $\mathfrak M\subseteq \Pi(d)$, and
miscoverage level $\alpha\in(0,1)$.
\Ensure Prediction set $ \mathcal C_\alpha^{\mathrm{FMCP}}(x)$.

\State Fit the predictive model on $\mathcal D_{\mathrm{train}}$
to obtain $\widehat\mu(\cdot)$ and $\widehat\Sigma(\cdot)$.

\State Split $\mathcal D_{\mathrm{cal}}$ into two disjoint subsets
$\mathcal D_{\mathrm{cal}}^{\mathrm{sel}}$ and
$\mathcal D_{\mathrm{cal}}^{\mathrm{final}}$.

\For{each $(X_i,Y_i)\in\mathcal D_{\mathrm{cal}}^{\mathrm{sel}}$}

    \For{each $\mathcal G\in\mathfrak M$}
        \State Compute  sub-scores $s_{Maha}^j(X_\ell,Y_\ell^{G_j};\mathcal G),$ with $\hat h$, $ \forall (X_\ell,Y_\ell)\in\mathcal D_{\mathrm{cal}}^{\mathrm{sel}}\setminus\{(X_i,Y_i)\}$  
        \State Compute the leave-one-out conformal thresholds
        $\widehat q_{\alpha}^{1}\dots,\widehat q_{\alpha}^{m}$ using the LOO sub-scores
        \State Compute
        $\widehat V_i(\mathcal G)
        =\prod_j^m v_{d_j}
\left(\widehat q_{\alpha}^j\right)^{d_j/2}
\sqrt{
\det\widehat\Sigma_{G_j}(X_i)
}$ where $m$ is the number of groups of $\mathcal{G}$
    \EndFor
    \State Assign the pseudo-label
    $\widehat{\mathcal G}_i
    \in\arg\min_{\mathcal G\in\mathfrak M}
    \widehat V_i(\mathcal G).$\EndFor

\State Train a classifier
$\pi:\mathcal X\to\mathfrak M$
on
$\{(X_i,\widehat{\mathcal G}_i)\}_{i=1}^{|\mathcal{D}_{cal}^{sel}|}$.

\State Compute $\widehat{\mathcal G}\gets\pi(X_{n+1})$.
\State Compute Mahalanobis sub-scores only on $(X_\ell,Y_\ell)\in \mathcal{D}_{cal}^\mathrm{final}$ s.t. $\pi(X_\ell) = \widehat{\mathcal G}$ and compute from them empirical quantiles $\hat q_\alpha^1,\dots,\hat q_\alpha^m$ using the JCS
\State Return
$\bigtimes_{j=1}^m\{y^{\hat G_j}:s_{\mathrm{Maha}}^j(x,y^{\hat G_j};\widehat{\mathcal G})\le \widehat q_\alpha^j\}$
\end{algorithmic}
\end{algorithm}


This Mondrian calibration in Algorithm \ref{alg:loo-fmcp-mondrian} yields a prediction set with the following guarantee: for every $\mathcal G\in\mathfrak M$ such that
$\mathbb P\{\pi(X_{n+1})=\mathcal G\}>0$, we have
\begin{equation}
\mathbb P\left\{
Y_{n+1}\in
\mathcal C_\alpha^{\mathrm{FMCP}}(X_{n+1};\hat{\mathcal G})
\,\middle|\,
\pi(X_{n+1})=\mathcal G\right\}\ge 1-\alpha.
\end{equation}

In practice, this approach has several limitations. First, Mondrian calibration requires a sufficient number of observations within each partition-defined class to produce informative prediction sets. Second, as the output dimension $d$ increases, the number of candidate partitions can grow rapidly, leading to substantial computational costs. Moreover, assigning different partitions to many inputs may result in a large number of classes with few calibration observations, reducing the efficiency of Mondrian calibration. Finally, our empirical results suggest that a single partition often minimizes the prediction-set volume for the majority of inputs, potentially limiting the practical benefit of learning an input-dependent partitioning rule.

\section{Experimental details}
\label{app:experiments}


\subsection{Simulation experiments}
\label{sec:simulation_setup}

The covariates are generated independently according to
\[
X^1\sim\mathcal{N}(0,1),
\qquad
X^2\sim\operatorname{Unif}(-1,1),
\qquad
X^3\sim\mathcal{N}(0,1).
\]
For covariance scenario $s\in\{1,\ldots,6\}$, the conditional
response distribution is
\begin{equation}
Y\mid X=x
\sim
\mathcal{N}_{4}\bigl(\mu(x),\Sigma_s(x)\bigr).
\label{eq:simulation_conditional_distribution}
\end{equation}

The conditional mean is linear:
$\mu(x)=\gamma+Bx,$
where
\[
\gamma=
\begin{pmatrix}
0\\
0.3\\
-0.2\\
0.5
\end{pmatrix},
\qquad
B=
\begin{pmatrix}
 0.8 &  0.2 &  0.0\\
 0.5 & -0.3 &  0.2\\
-0.4 &  0.6 &  0.1\\
 0.2 &  0.1 & -0.5
\end{pmatrix}.
\]
\paragraph{Base correlation matrices.}
For each scenario $s$, we generate three positive-definite
correlation matrices
\[
R_{s,1},\quad R_{s,2},\quad R_{s,3}.
\]
A candidate correlation matrix is obtained by first generating
a random positive-definite matrix $A$ using
\texttt{sklearn.datasets.make\_spd\_matrix}, and then normalizing:
\[
R_{ab}=\frac{A_{ab}}{\sqrt{A_{aa}A_{bb}}}.
\]

For each $k\in\{1,2,3\}$, candidates are generated until
$\mathcal{P}_k$ maximizes
\[
J(\mathcal{P};R)
=
\sum_{\{a,b\}\in\mathcal{P}}
-\log(1-R_{ab}^{2})
\]
over all candidate output-partitions. The idea here is to make each $R_{s,k}$ favor $\mathcal{P}_k$, so that the distribution of the data structures varies depending on the input $x$.
The accepted matrix is stored as $R_{s,k}$. This procedure is repeated to obtain six triples of matrices.

Now define
$D=\operatorname{diag}(0.60,\,0.20,\,0.30,\,0.90)$
and
\[
C=
\begin{pmatrix}
 1.2 & -0.5 &  0.4\\
 0.4 &  1.2 & -0.5\\
-0.5 &  0.4 &  1.2
\end{pmatrix}.
\]
Writing $c_k^\top$ for row $k$ of $C$, the mixing weights are
\[
w_k(x)
=
\frac{\exp(2c_k^\top x)}
{\sum_{\ell=1}^{3}\exp(2c_\ell^\top x)},
\qquad k=1,2,3.
\]
The conditional covariance is
\begin{equation}
\Sigma_s(x)
=
D\left\{
\sum_{k=1}^{3}w_k(x)R_{s,k}
\right\}D.
\label{eq:simulation_covariance}
\end{equation}
Since the weights are positive and sum to one,
$\Sigma_s(x)$ is positive definite.

The conditional marginal variances are constant:
\[
\operatorname{diag}\{\Sigma_s(x)\}
=
(0.36,\,0.04,\,0.09,\,0.81).
\]
The conditional correlations and off-diagonal covariances
vary with $x$.

Responses are generated through
\[
Y_i=\mu(X_i)+L_s(X_i)Z_i,
\qquad
Z_i\sim\mathcal{N}_4(0,I_4),
\]
where $L_s(x)L_s(x)^\top=\Sigma_s(x)$ is a Cholesky
factorization and $Z_i$ is independent of $X_i$.
Thus the conditional distribution is a single Gaussian
with a covariate-dependent covariance, rather than a
mixture of Gaussian response distributions.

\paragraph{Conditional mean and covariance estimators.}
To evaluate the coverage gap result (Theorem \ref{thm:coverage_gap_hat_mu_sigma}) of Algorithm \ref{alg:MI_FCMP} using estimated parameters instead of using the oracle, we consider a fitted model that combines a parametric conditional-mean
estimator with a nonparametric conditional-covariance
estimator.

For a training sample
$\{(X_i,Y_i)\}_{i=1}^{N}$, we fit multivariate ordinary
least squares with an intercept:
\[
(\widehat a_N,\widehat B_N)
\in
\operatorname*{arg\,min}_{a,B}
\sum_{i=1}^{N}\|Y_i-a-BX_i\|_2^2.
\]
The fitted mean is
\[
\widehat\mu_N(x)=\widehat a_N+\widehat B_Nx.
\]
Using the fitted mean, we compute training residuals
$\widehat e_i=Y_i-\widehat\mu_N(X_i)$
and matrix-valued targets $T_i=\widehat e_i\widehat e_i^\top.$
We then fit a multi-output
regression model to these matrices.
 Then the
covariates are standardized using training-sample
statistics. For each covariate $j=1,\ldots,3$, define
\[
\bar X_{N,j}=\frac{1}{N}\sum_{i=1}^{N}X_{i}^j,
\qquad
s_{N,j}^{2}=\frac{1}{N}\sum_{i=1}^{N}
(X_{i}^j-\bar X_{N,j})^{2}.
\]
The standardized covariate vector is
\[
z_N(x)=
\left(\frac{x^j-\bar X_{N,j}}{s_{N,j}}\right)_{j=1}^{3},
\]
with $s_{N,j}$ replaced by $1$ whenever it is zero.
 Let $\mathcal{N}_{k_N}(x)$ denote the indices of the
$k_N$ training observations nearest to $z_N(x)$
under Euclidean distance, where $k_N=\max\{5,\lfloor\sqrt N\rfloor\}.$
The neighbors receive uniform weights.

The fitted covariance is
\begin{equation}
\widehat\Sigma_N(x)
=
\frac1{k_N}
\sum_{i\in\mathcal{N}_{k_N}(x)}
\widehat e_i\widehat e_i^\top
+
10^{-6}I_4.
\label{eq:simulation_knn_covariance}
\end{equation}
The ridge term makes the matrix positive definite.
The nonparametric component is therefore a
$k$-nearest-neighbor regression of residual outer products
on standardized covariates.

\subsection{Real-world experiments}
\label{app:rw_experiments}

For the real-world experiments, we use the same datasets as in~\citet{Dheur2025-unified}\footnote{Parts of our implementation adapt open-source code from the \url{https://github.com/Vekteur/multi-output-conformal-regression} repository, 
which is distributed under the MIT License.}. Table~\ref{tab:datasets} summarizes the number of instances, input features, and output targets for each dataset.

\begin{table}[H]
\centering
\caption{Summary of the real datasets used in the experiments.}
\label{tab:datasets}
\begin{tabular}{llcccc}
\toprule
Source & Dataset & Nb samples & $M$ & $d$ & $(d_1,\dots,d_m)$ \\
\midrule
Cevid   & air        & 10000 & 15   & 6 & (2,2,2) and (1,2,3)\\
Camehl  & households & 7207  & 4   & 4 & (2,2) and (1,3)\\
Mulan   & rf1        & 9005  & 64  & 8 & (2,2,2,2)\\
Mulan   & rf2        & 9005  & 64  & 8&  (2,2,2,2)\\

Cevid   & births1    & 10000 & 23 & 2& (1,1)\\
Cevid   & births2    & 10000 & 24 & 4 &(2,2) and (1,3)\\
Mulan   & scpf       & 1137  & 8  & 3 & (1,2)\\
Wang    & taxi       & 61286 & 4  & 2 &(1,1)\\
Feldman & house      & 21613 & 17 & 2 &(1,1)\\
\bottomrule
\end{tabular}
\label{tab:datasets}
\end{table}

\label{app:realworld-experiments}

\paragraph{Datasets, preprocessing, and repeated splits.}

We evaluate the methods on nine real-world multi-output regression datasets,
with response dimension $d\in\{2,3,4,6,8\}$.  Each configuration is evaluated over
$R=20$ random splits at nominal miscoverage level $\alpha=0.10$.

 We first reserve $15\%$ for testing and then allocate $35/85$ of the
remaining observations to calibration, giving approximately $50\%$ training,
$35\%$ calibration, and $15\%$ testing.

\paragraph{Model.}

All methods use a distributional random forest to construct a conditional
distribution for the standardized response. Let $w_\ell(x)$ denote the forest
weight assigned to training response $Y_\ell$, with nonnegative weights
summing to one. The conditional density is the Gaussian mixture
\begin{equation}
\widehat p(y\mid x)
=\sum_{\ell=1}^{n_{\mathrm{tr}}}w_\ell(x)
  \varphi_d(y;Y_\ell,\sigma^2 I_d),
\label{eq:rw-density}
\end{equation}
where $\varphi_d(\cdot;\mu,V)$ is the $d$-variate Gaussian density.
This implementation is inspired by \citet{Dheur2025-unified}.
The mean and covariance used to compute Mahalanobis
score are
\begin{align*}
\widehat\mu(x)&=\sum_\ell w_\ell(x)Y_\ell,\quad
\widehat\Sigma(x)
\sum_\ell w_\ell(x)(Y_\ell-\widehat\mu(x)) (Y_\ell-\widehat\mu(x))^\top
+(\sigma^2+10^{-10}+10^{-8})I_d.
\label{eq:rw-covariance}
\end{align*}

For DRCP and PCP, volumes are estimated by importance sampling with $M_C=300$
additional conditional draws per test input:
\begin{equation}
\widehat V(x)=\frac{1}{M_C}\sum_{b=1}^{M_C}
\frac{\mathbf 1\{Z_b\in C(x)\}}{\widehat p(Z_b\mid x)},
\qquad Z_b\sim\widehat p(\cdot\mid x).
\label{eq:rw-mc-volume}
\end{equation}
Our FMCP and hyperrectangular methods have explicit volume so they are calculated analytically.

\textbf{Coverage.} We report the empirical coverage over the test set for all methods in Table \ref{tab:_app_realworld-coverage-all}, where we observe that all methods have coverage close to the nominal level $1-\alpha=0.9$. These results
complement the volume and balance comparisons presented in Section~7.


\begin{table*}
\centering
\small
\setlength{\tabcolsep}{3pt}
\renewcommand{\arraystretch}{1.15}
\caption{Empirical joint coverage (\%), reported as mean $\pm$ standard
deviation across 20 random seeds, $\alpha=0.1$.
Block sizes identify the candidate partition family for learned and
random-partition FMCP. }
\label{tab:_app_realworld-coverage-all}

\begin{tabular}{lc*{6}{c}}
\toprule
\multicolumn{8}{l}{\textit{(a) Hyperrectangular baselines and learned FMCP}}\\
\midrule
Dataset & Group sizes & MR & CHR & M-CP
& B-FMCP & M-FMCP & MR-FMCP\\
\midrule
Births1 & $(1,1)$
& $89.98\pm1.05$ & $89.80\pm1.01$ & $89.80\pm0.93$
& $92.49\pm0.68$ & $89.77\pm0.95$ & $89.95\pm1.02$\\

House & $(1,1)$
& $90.14\pm0.93$ & $90.15\pm0.95$ & $90.06\pm0.98$
& $90.40\pm1.05$ & $90.17\pm1.16$ & $90.11\pm1.08$\\

Taxi & $(1,1)$
& $90.07\pm1.04$ & $90.11\pm1.02$ & $90.23\pm0.87$
& $90.90\pm0.95$ & $90.16\pm1.05$ & $90.02\pm0.99$\\

SCPF & $(1,2)$
& $91.23\pm2.14$ & $90.96\pm2.60$ & $90.67\pm2.18$
& $91.78\pm2.75$ & $90.41\pm2.42$ & $90.00\pm2.68$\\

Births2 & $(1,3)$
& $90.08\pm0.93$ & $90.17\pm1.17$ & $90.13\pm1.14$
& $90.25\pm1.16$ & $90.38\pm1.06$ & $89.99\pm1.15$\\

Births2 & $(2,2)$
& $90.08\pm0.93$ & $90.17\pm1.17$ & $90.13\pm1.14$
& $91.44\pm1.01$ & $90.40\pm1.03$ & $90.32\pm1.12$\\

Households & $(1,3)$
& $89.70\pm1.18$ & $89.49\pm1.29$ & $90.06\pm1.02$
& $90.33\pm1.12$ & $89.82\pm1.31$ & $89.91\pm1.36$\\

Households & $(2,2)$
& $89.70\pm1.18$ & $89.49\pm1.29$ & $90.06\pm1.02$
& $90.58\pm1.26$ & $89.95\pm1.18$ & $89.86\pm1.32$\\

Air & $(1,2,3)$
& $89.98\pm0.92$ & $90.22\pm1.09$ & $90.20\pm0.96$
& $91.32\pm0.94$ & $90.20\pm1.26$ & $90.09\pm1.17$\\

Air & $(2,2,2)$
& $89.98\pm0.92$ & $90.22\pm1.09$ & $90.20\pm0.96$
& $91.37\pm0.99$ & $90.14\pm1.19$ & $90.12\pm1.20$\\

RF1 & $(2,2,2,2)$
& $89.75\pm0.84$ & $89.76\pm1.03$ & $89.58\pm1.01$
& $91.77\pm0.96$ & $89.97\pm0.83$ & $89.89\pm0.80$\\

RF2 & $(2,2,2,2)$
& $89.63\pm0.99$ & $89.89\pm1.16$ & $90.09\pm0.75$
& $91.72\pm0.84$ & $89.98\pm0.85$ & $89.94\pm0.96$\\

\midrule
\multicolumn{8}{l}{\textit{(b) Joint-region baselines and additional FMCP variants}}\\
\midrule
Dataset & Group sizes & MAHA & PCP & DRCP
& \shortstack{FMCP\\(Random)}
& \shortstack{FMCP\\($m=d$)}
& \shortstack{FMCP\\($m=1$)}\\
\midrule

Births1 & $(1,1)$
& $89.97\pm0.93$ & $90.03\pm1.10$ & $90.12\pm0.87$
& $92.62\pm0.80$ & $92.62\pm0.80$ & $89.97\pm0.93$\\

House & $(1,1)$
& $90.03\pm1.12$ & $90.01\pm1.14$ & $90.13\pm1.07$
& $90.38\pm1.00$ & $90.38\pm1.00$ & $90.03\pm1.12$\\

Taxi & $(1,1)$
& $90.10\pm1.07$ & $90.01\pm1.18$ & $90.07\pm1.04$
& $90.74\pm0.94$ & $90.74\pm0.94$ & $90.10\pm1.07$\\

SCPF & $(1,2)$
& $90.70\pm2.19$ & $91.23\pm2.56$ & $90.70\pm2.20$
& $92.66\pm2.72$ & $93.45\pm2.29$ & $90.70\pm2.19$\\

Births2 & $(1,3)$
& $90.20\pm0.99$ & $90.21\pm1.06$ & $90.23\pm0.98$
& $91.05\pm0.96$ & $90.94\pm0.90$ & $90.20\pm0.99$\\

Births2 & $(2,2)$
& $90.20\pm0.99$ & $90.21\pm1.06$ & $90.23\pm0.98$
& $91.20\pm0.92$ & $90.94\pm0.90$ & $90.20\pm0.99$\\

Households & $(1,3)$
& $89.96\pm0.99$ & $90.10\pm1.34$ & $89.92\pm1.08$
& $90.50\pm1.25$ & $90.91\pm1.12$ & $89.96\pm0.99$\\

Households & $(2,2)$
& $89.96\pm0.99$ & $90.10\pm1.34$ & $89.92\pm1.08$
& $90.62\pm1.05$ & $90.91\pm1.12$ & $89.96\pm0.99$\\

Air & $(1,2,3)$
& $90.22\pm0.85$ & $90.04\pm0.97$ & $90.18\pm0.87$
& $91.37\pm1.05$ & $92.01\pm0.71$ & $90.22\pm0.85$\\

Air & $(2,2,2)$
& $90.22\pm0.85$ & $90.04\pm0.97$ & $90.18\pm0.87$
& $91.73\pm0.95$ & $92.01\pm0.71$ & $90.22\pm0.85$\\

RF1 & $(2,2,2,2)$
& $89.80\pm0.94$ & $90.03\pm0.81$ & $89.77\pm1.01$
& $91.94\pm0.87$ & $92.77\pm0.79$ & $89.80\pm0.94$\\

RF2 & $(2,2,2,2)$
& $89.81\pm1.12$ & $89.97\pm1.12$ & $89.81\pm0.99$
& $92.21\pm0.81$ & $92.61\pm0.66$ & $89.81\pm1.12$\\
\bottomrule
\end{tabular}
\end{table*}

\bibliography{sample}

@article{cabezas2025regression,
  title={Regression trees for fast and adaptive prediction intervals},
  author={Cabezas, Luben MC and Otto, Mateus P and Izbicki, Rafael and Stern, Rafael B},
  journal={Information Sciences},
  volume={686},
  pages={121369},
  year={2025},
  publisher={Elsevier}
}

@article{schlembach2026corrected,
  title={Corrected Max-Rank for Finite-Sample Conformal Prediction},
  author={Schlembach, Filip and Smirnov, Evgueni and Winands, Mark HM},
  journal={Proceedings of Machine Learning Research},
  volume={329},
  pages={199–221},
  year={2026}
}

@article{hyperectangle_CP,
  title={Conformal Multi-Target Hyperrectangles},
  author={Sampson, Max and Chan, Kung-Sik},
  journal={Statistical Analysis and Data Mining: The ASA Data Science Journal},
  volume={17},
  number={5},
  pages={e11710},
  year={2024},
  publisher={Wiley Online Library}
}

@inproceedings{hyperrectangle_budget2025,
  title={Dynamic Conformal Prediction for Multi-Target Regression: Optimising Informational Efficiency under Joint Validity},
  author={Schlembach, Filip and Smirnov, Evgueni and Winands, Mark HM},
  booktitle={Fourteenth Symposium on Conformal and Probabilistic Prediction with Applications (COPA 2025)},
  pages={193--213},
  year={2025},
  organization={PMLR}
}

@inproceedings{2025maxrank,
  title={Max-rank: Efficient multiple testing for conformal prediction},
  author={Timans, Alexander and Straehle, Christoph-Nikolas and Sakmann, Kaspar and Naesseth, Christian A and Nalisnick, Eric},
  booktitle={The 28th International Conference on Artificial Intelligence and Statistics},
  year={2025}
}

@inproceedings{Dheur2025-unified,
  title = {A unified comparative study with generalized conformity scores for multi-output conformal regression},
  author = {Dheur, Victor and Fontana, Matteo and Estievenart, Yorick and Desobry, Naomi and Ben Taieb, Souhaib},
  booktitle = {The 42nd International Conference on Machine Learning},
  year = {2025},
}

@article{messoudi2021copula,
  title={Copula-based conformal prediction for multi-target regression},
  author={Messoudi, Soundouss and Destercke, S{\'e}bastien and Rousseau, Sylvain},
  journal={Pattern Recognition},
  volume={120},
  pages={108101},
  year={2021},
  publisher={Elsevier}
}

@inproceedings{alami2026symmetric,
  title={Symmetric aggregation of conformity scores for efficient uncertainty sets},
  author={Alami, Nabil and Zakharia, Jad and Taieb, Souhaib Ben},
  booktitle={Proceedings of the AAAI Conference on Artificial Intelligence},
  volume={40},
  pages={19607--19614},
  year={2026}
}

@inproceedings{vovk2013transductive,
  title={Transductive conformal predictors},
  author={Vovk, Vladimir},
  booktitle={IFIP International Conference on Artificial Intelligence Applications and Innovations},
  pages={348--360},
  year={2013},
  organization={Springer}
}

@article{MCP_zhou2024conformalized,
  title={Conformalized adaptive forecasting of heterogeneous trajectories},
  author={Zhou, Yanfei and Lindemann, Lars and Sesia, Matteo},
  journal={arXiv preprint arXiv:2402.09623},
  year={2024}
}

@misc{fan2025interpretablemultivariateconformalprediction,
      title={Interpretable Multivariate Conformal Prediction with Fast Transductive Standardization}, 
      author={Yunjie Fan and Matteo Sesia},
      year={2025},
      eprint={2512.15383},
      archivePrefix={arXiv},
      primaryClass={stat.ME},
      url={https://arxiv.org/abs/2512.15383}, 
}

@inproceedings{izbicki2020cd,
  title={Flexible distribution-free conditional predictive bands using density estimators},
  author={Izbicki, Rafael and Shimizu, Gilson and Stern, Rafael},
  booktitle={International Conference on Artificial Intelligence and Statistics},
  pages={3068--3077},
  year={2020},
  organization={PMLR}
}

@article{izbicki2022cd,
  title={Cd-split and hpd-split: Efficient conformal regions in high dimensions},
  author={Izbicki, Rafael and Shimizu, Gilson and Stern, Rafael B},
  journal={Journal of Machine Learning Research},
  volume={23},
  number={87},
  pages={1--32},
  year={2022}
}

@article{wang2022probabilistic,
  title={Probabilistic conformal prediction using conditional random samples},
  author={Wang, Zhendong and Gao, Ruijiang and Yin, Mingzhang and Zhou, Mingyuan and Blei, David M},
  journal={arXiv preprint arXiv:2206.06584},
  year={2022}
}

@inproceedings{ellipse1,
  title={Conformal uncertainty sets for robust optimization},
  author={Johnstone, Chancellor and Cox, Bruce},
  booktitle={Conformal and Probabilistic Prediction and Applications},
  pages={72--90},
  year={2021},
  organization={PMLR}
}

@inproceedings{messoudi2022ellipsoidal,
  title={Ellipsoidal conformal inference for multi-target regression},
  author={Messoudi, Soundouss and Destercke, S{\'e}bastien and Rousseau, Sylvain},
  booktitle={Conformal and Probabilistic Prediction with Applications},
  pages={294--306},
  year={2022},
  organization={PMLR}
}

@article{ellipse3,
  title={Adaptive inference with random ellipsoids through conformal conditional linear expectation},
  author={Henderson, Iain and Mazoyer, Adrien and Gamboa, Fabrice},
  journal={arXiv preprint arXiv:2409.18508},
  year={2024}
}

@article{sedgwick2012,
  title={Multiple significance tests: the Bonferroni correction},
  author={Sedgwick, Philip},
  journal={Bmj},
  volume={344},
  year={2012},
  publisher={British Medical Journal Publishing Group}
}

@inproceedings{neeven2018conformal,
  title={Conformal stacked weather forecasting},
  author={Neeven, Jelmer and Smirnov, Evgueni},
  booktitle={Conformal and Probabilistic Prediction and Applications},
  pages={220--233},
  year={2018},
  organization={PMLR}
}

@article{feldman2023calibrated,
  title={Calibrated multiple-output quantile regression with representation learning},
  author={Feldman, Shai and Bates, Stephen and Romano, Yaniv},
  journal={Journal of Machine Learning Research},
  volume={24},
  number={24},
  pages={1--48},
  year={2023}
}

@article{plassier2024probabilistic,
  title={Probabilistic conformal prediction with approximate conditional validity},
  author={Plassier, Vincent and Fishkov, Alexander and Guizani, Mohsen and Panov, Maxim and Moulines, Eric},
  journal={arXiv preprint arXiv:2407.01794},
  year={2024}
}

@inproceedings{tumu2024multi,
  title={Multi-modal conformal prediction regions by optimizing convex shape templates},
  author={Tumu, Renukanandan and Cleaveland, Matthew and Mangharam, Rahul and Pappas, George and Lindemann, Lars},
  booktitle={6th Annual Learning for Dynamics \& Control Conference},
  pages={1343--1356},
  year={2024},
  organization={PMLR}
}

@article{CQR,
  title={Conformalized quantile regression},
  author={Romano, Yaniv and Patterson, Evan and Candes, Emmanuel},
  journal={Advances in neural information processing systems},
  volume={32},
  year={2019}
}

@article{sadinle2019least,
  title={Least ambiguous set-valued classifiers with bounded error levels},
  author={Sadinle, Mauricio and Lei, Jing and Wasserman, Larry},
  journal={Journal of the American Statistical Association},
  volume={114},
  number={525},
  pages={223--234},
  year={2019},
  publisher={Taylor \& Francis}
}

@article{kelker1970distribution,
  title={Distribution theory of spherical distributions and a location-scale parameter generalization},
  author={Kelker, Douglas},
  journal={Sankhy{\=a}: The Indian Journal of Statistics, Series A},
  pages={419--430},
  year={1970},
  publisher={JSTOR}
}

@book{fang2018symmetric,
  title={Symmetric multivariate and related distributions},
  author={Fang, Kai-Tai and Kotz, Samuel and Ng, Kai W},
  year={2018},
  publisher={Chapman and Hall/CRC}
}

@article{foygel2021limits,
  title={The limits of distribution-free conditional predictive inference},
  author={Foygel Barber, Rina and Candes, Emmanuel J and Ramdas, Aaditya and Tibshirani, Ryan J},
  journal={Information and Inference: A Journal of the IMA},
  volume={10},
  number={2},
  pages={455--482},
  year={2021},
  publisher={Oxford University Press}
}

@book{vovk2005algorithmic,
  title={Algorithmic learning in a random world},
  author={Vovk, Vladimir and Gammerman, Alexander and Shafer, Glenn},
  year={2005},
  publisher={Springer}
}

@article{shafer2008tutorial,
  title={A tutorial on conformal prediction.},
  author={Shafer, Glenn and Vovk, Vladimir},
  journal={Journal of Machine Learning Research},
  volume={9},
  number={3},
  year={2008}
}

@article{angelopoulos2023conformal,
  title={Conformal prediction: A gentle introduction},
  author={Angelopoulos, Anastasios N and Bates, Stephen and others},
  journal={Foundations and trends{\textregistered} in machine learning},
  volume={16},
  number={4},
  pages={494--591},
  year={2023},
  publisher={Now Publishers, Inc.}
}

@inproceedings{papadopoulos2002inductive,
  title={Inductive confidence machines for regression},
  author={Papadopoulos, Harris and Proedrou, Kostas and Vovk, Volodya and Gammerman, Alex},
  booktitle={European conference on machine learning},
  pages={345--356},
  year={2002},
  organization={Springer}
}

@article{lei2018distribution,
  title={Distribution-free predictive inference for regression},
  author={Lei, Jing and G’Sell, Max and Rinaldo, Alessandro and Tibshirani, Ryan J and Wasserman, Larry},
  journal={Journal of the American Statistical Association},
  volume={113},
  number={523},
  pages={1094--1111},
  year={2018},
  publisher={Taylor \& Francis}
}

@article{Fontana_2023,
   title={Conformal prediction: A unified review of theory and new challenges},
   volume={29},
   ISSN={1350-7265},
   url={http://dx.doi.org/10.3150/21-BEJ1447},
   DOI={10.3150/21-bej1447},
   number={1},
   journal={Bernoulli},
   publisher={Bernoulli Society for Mathematical Statistics and Probability},
   author={Fontana, Matteo and Zeni, Gianluca and Vantini, Simone},
   year={2023},
   month=feb }

@misc{yang2024selectionaggregationconformalprediction,
      title={Selection and Aggregation of Conformal Prediction Sets}, 
      author={Yachong Yang and Arun Kumar Kuchibhotla},
      year={2024},
      eprint={2104.13871},
      archivePrefix={arXiv},
      primaryClass={stat.ME},
      url={https://arxiv.org/abs/2104.13871}, 
}

@misc{luo2025weightedaggregationconformityscores,
      title={Weighted Aggregation of Conformity Scores for Classification}, 
      author={Rui Luo and Zhixin Zhou},
      year={2025},
      eprint={2407.10230},
      archivePrefix={arXiv},
      primaryClass={stat.ML},
      url={https://arxiv.org/abs/2407.10230}, 
}

@article{vovk2003mondrian,
  title={Mondrian confidence machine},
  author={Vovk, Vladimir and Lindsay, David and Nouretdinov, Ilia and Gammerman, Alex and others},
  journal={Technical Report},
  year={2003}
}

@misc{rivera2025conformalpredictionensemblesimproving,
      title={Conformal Prediction for Ensembles: Improving Efficiency via Score-Based Aggregation}, 
      author={Eduardo Ochoa Rivera and Yash Patel and Ambuj Tewari},
      year={2025},
      eprint={2405.16246},
      archivePrefix={arXiv},
      primaryClass={stat.ME},
      url={https://arxiv.org/abs/2405.16246}, 
}

@article{braun2026minimum,
  title   = {Minimum Volume Conformal Sets for Multivariate Regression},
  author  = {Braun, Sacha and Aolaritei, Liviu and Jordan, Michael I. and Bach, Francis},
  journal = {Journal of the American Statistical Association},
  year    = {2026},
  doi     = {10.1080/01621459.2026.2692078},
  publisher = {Taylor \& Francis}
}

@article{xu2026aggregating,
  title={Aggregating conformal prediction sets via alpha-allocation},
  author={Xu, Congbin and Yu, Yue and Wang, Zhaojun and Zou, Changliang and Ren, Haojie},
  journal={Biometrika},
  pages={asag048},
  year={2026},
  publisher={Oxford University Press}
}

@article{klein2025multivariate,
  title={Multivariate conformal prediction using optimal transport},
  author={Klein, Michal and Bethune, Louis and Ndiaye, Eugene and Cuturi, Marco},
  journal={arXiv preprint arXiv:2502.03609},
  year={2025}
}

@article{thurin2025optimal,
  title={Optimal transport-based conformal prediction},
  author={Thurin, Gauthier and Nadjahi, Kimia and Boyer, Claire},
  journal={arXiv preprint arXiv:2501.18991},
  year={2025}
}

@article{cevid2022distributional,
  title={Distributional random forests: Heterogeneity adjustment and multivariate distributional regression},
  author={Cevid, Domagoj and Michel, Loris and N{\"a}f, Jeffrey and B{\"u}hlmann, Peter and Meinshausen, Nicolai},
  journal={Journal of Machine Learning Research},
  volume={23},
  number={333},
  pages={1--79},
  year={2022}
}

@article{arellano2013shannon,
  title={Shannon Entropy and Mutual Information for Multivariate Skew-Elliptical Distributions},
  author={ARELLANO-VALLE, REINALDO B and CONTRERAS-REYES, JAVIER E and Genton, Marc G},
  journal={Scandinavian Journal of Statistics},
  volume={40},
  number={1},
  pages={42--62},
  year={2013},
  publisher={Wiley Online Library}
}

@article{alami2026generalized,
  title={Generalized Hyperrectangular Prediction Sets in Multivariate Conformal Prediction},
  author={Alami, Nabil and Taieb, Souhaib Ben},
  journal={arXiv preprint arXiv:2611.05543},
  year={2026}
}

@article{graphs_bacu,
  title={Beyond independent components: trees and clusters},
  author={Bach, Francis R and Jordan, Michael I},
  journal={Journal of Machine Learning Research},
  volume={4},
  number={Dec},
  pages={1205--1233},
  year={2003}
}

@article{graphs_liu,
  title={Approximating discrete probability distributions with dependence trees},
  author={Chow, CKCN and Liu, Cong},
  journal={IEEE transactions on Information Theory},
  volume={14},
  number={3},
  pages={462--467},
  year={1968},
  publisher={IEEE}
}

@article{chen2016dynamic,
  title={Dynamic covariance models},
  author={Chen, Ziqi and Leng, Chenlei},
  journal={Journal of the American Statistical Association},
  volume={111},
  number={515},
  pages={1196--1207},
  year={2016},
  publisher={Taylor \& Francis}
}

\end{document}